%% file: main.tex
\newif\ifarxivtemplate

\arxivtemplatetrue %

\newcommand{\titledonoharm}{The Do-No-Harm Contract: Towards Modular Updating in Machine Learning Pipelines}
\newcommand{\coderepo}{\url{https://github.com/eugeneberta/do-no-harm}}

\ifarxivtemplate

    \documentclass{article}
    \usepackage{arxiv}
    \usepackage[utf8]{inputenc}
    \usepackage[T1]{fontenc}
    \usepackage{amsmath,amssymb,amsthm,mathtools}
    \usepackage{microtype}
    \usepackage{enumitem}
    \usepackage{booktabs}
    \usepackage[colorlinks=true,linkcolor=blue!60!black,citecolor=blue!60!black,urlcolor=blue!60!black]{hyperref}
    \usepackage[capitalize,noabbrev]{cleveref}
    \usepackage{comment}
    \usepackage{natbib}
    \usepackage{graphicx}
    \usepackage{tikz}
    \usetikzlibrary{positioning,arrows.meta,backgrounds,fit}
    \usepackage[font=small,labelfont=bf,skip=4pt]{caption}
    
    \usepackage[colorinlistoftodos,bordercolor=orange,backgroundcolor=orange!20,linecolor=orange]{todonotes}

    \theoremstyle{plain}
    \newtheorem{theorem}{Theorem}[section]
    \newtheorem{proposition}[theorem]{Proposition}
    \newtheorem{lemma}[theorem]{Lemma}
    \newtheorem{corollary}[theorem]{Corollary}
    \theoremstyle{definition}
    \newtheorem{definition}[theorem]{Definition}
    \newtheorem{example}[theorem]{Example}
    \newtheorem{assumptionx}{Assumption}
    \newenvironment{assumption}[1]{\renewcommand{\theassumptionx}{#1}\assumptionx}{\endassumptionx}
    \crefname{assumptionx}{Assumption}{Assumptions}
    \theoremstyle{remark}
    \newtheorem{remark}[theorem]{Remark}

    \AddToHook{env/proposition/begin}{\crefalias{theorem}{proposition}}
    \AddToHook{env/lemma/begin}{\crefalias{theorem}{lemma}}
    \AddToHook{env/corollary/begin}{\crefalias{theorem}{corollary}}
    \AddToHook{env/definition/begin}{\crefalias{theorem}{definition}}
    \AddToHook{env/example/begin}{\crefalias{theorem}{example}}
    \AddToHook{env/remark/begin}{\crefalias{theorem}{remark}}
    
    \newcommand{\R}{\mathbb{R}}
    \newcommand{\E}{\mathbb{E}}
    \renewcommand{\P}{\mathbb{P}}
    \newcommand{\cA}{\mathcal{A}}
    \newcommand{\cB}{\mathcal{B}}
    
    \newcommand{\cG}{\mathcal{G}}
    \newcommand{\cI}{\mathcal{I}}
    
    \newcommand{\fF}{\mathfrak{F}}
    \newcommand{\cP}{\mathcal{P}}
    \newcommand{\cU}{\mathcal{U}}
    \newcommand{\cW}{\mathcal{W}}

    \newcommand{\cY}{\mathcal{Y}}
    \newcommand{\cZ}{\mathcal{Z}}
    
    \newcommand{\Law}{\operatorname{Law}}
    \newcommand{\cR}{\mathcal{R}}
    \newcommand{\cV}{\mathcal{V}}
    
    \newcommand{\cH}{\mathcal{H}}

    \newcommand{\Ber}{\mathrm{Ber}}
    \newcommand{\one}{\mathbf{1}}
    \newcommand{\dd}{\mathrm{d}}
    \newcommand{\indep}{\perp\!\!\!\perp}
    \newcommand{\Sbar}{\bar{S}}
    \newcommand{\bS}{\mathbf{S}} %
    \newcommand{\bSbar}{\bar{\mathbf{S}}}
    \newcommand{\eqd}{\overset{d}{=}}
    \DeclareMathOperator*{\argmin}{arg\,min}
    
    \DeclareMathOperator{\KL}{KL}
    \DeclareMathOperator{\CE}{CE}
    \newcommand{\cx}{\preceq_{\mathrm{cx}}} %

    \title{
    \titledonoharm
    }

\author{%
  Axel Benyamine$^{*,1,2}$
  \hspace{1.2em}
  Eugène Berta$^{*,2}$ \hspace{1.2em}
  Alain Durmus$^{1}$ \hspace{1.2em}
  \textbf{Francis Bach$^{2}$} \hspace{1.2em}
  \textbf{Michael I. Jordan$^{2,3}$} \\[0.6em]
  {\small $^*$Both authors contributed equally to this research.}\\[0.8em]
  $^{1}$CMAP, CNRS, {\'E}cole polytechnique, Institut Polytechnique de Paris \\
  $^{2}$Inria Paris - {\'E}cole Normale Sup{\'e}rieure, PSL Research University \\
  $^{3}$University of California, Berkeley\\
}
    
\begin{document}
    \maketitle

    \vspace{5mm}
    
    \begin{abstract}
    \input{_abstract}
    \end{abstract}

\else
    
\fi

\section{Introduction}\label{sec:intro}

Machine learning models are rarely used in isolation. The outputs of a model are often consumed by other models (``agents''), including automated decision rules, and by people. Often these downstream consumers are unknown to the team that maintains the model: \citet{sculley2015hidden} call them \emph{undeclared consumers}. Even when consumers are known, as in a single organization, they may be separated operationally by an org chart, by software incompatibility, or by time.  Thus, model updates in machine learning systems are often carried out silently, according to a schedule that is independent of downstream users.  The same is true for commercial prediction services and large language models, which often change without notice to their users \citep{chen2024chatgpt}. The general problem raised by such phenomena is that even when an update improves a module by its own metric, the overall result can be a degradation of the performance of downstream consumers. 

Most of the existing work on this problem focuses on a single task that is assumed to be known to all stakeholders, and aims to quantify the harm of an update with respect to this task.  For example, the methodology of \emph{backward incompatibility} is based on counting the examples on which the new model is wrong while the old one was right \citep{bansal2019updates,yan2021positive}, or more generally counting examples on which two models disagree, a metric known as \emph{prediction churn} \citep{milanifard2016launch}.
Our aim is to dispense with the assumption that the overall task is common knowledge and to establish a condition that a team can check \emph{on its own}, from the inputs and outputs of its module, while providing a guarantee that updating the module harms none of its consumers, whatever use they make of its outputs. We refer to this general goal as \emph{modular updating}. Our paper takes a first step towards achieving this goal in the specific setting of a machine learning module whose output is a probabilistic forecast.

\paragraph{A probabilistic forecasting module.}
A team is responsible for making probabilistic forecasts about some outcome $W\in\cW$, say tomorrow's weather. Each day the team announces a probability distribution $F$ over the outcome space~$\cW$ ($F\in\cP(\cW)$), representing its prediction of $W$.
These forecasts are used by downstream agents as a source of information for their own prediction problems or decisions. For example, a bike rental agency uses the weather forecast to predict the number of bikes $Y\in\cY$ it will rent tomorrow. This number depends on the weather $W$, but also on other factors: whether tomorrow is a weekday or a weekend, whether the agency is running a promotional discount, and so on. We model this additional side information with a random variable $Z\in\cZ$ that the agency observes in addition to the forecast $F$.

We are interested in the conditions under which the forecasting team can update its forecasting process, for example by switching to a newer model it has been developing, while ensuring that downstream users will not be harmed. We write $F_1$ for the forecast currently deployed and $F_2$ for its candidate replacement. A central feature of our setting is that the team is blind to the use that is made of its forecasts downstream. It cannot condition the update on the detailed computations performed by the bike rental agency: many other agents use the same forecasts for different purposes (predicting the output of a solar farm, deciding whether to bring an umbrella to work, deciding whether to harvest a crop), and the team has no knowledge of their problems or the side information they hold. The team therefore needs a guarantee that holds for every downstream agent simultaneously. We call such a guarantee a \emph{do-no-harm contract}: a property of the pair (old forecast, new forecast) that the team can check on its own data, and that ensures that nobody downstream is worse off.

\begin{figure}[t]
\centering
\includegraphics[width=0.95\linewidth]{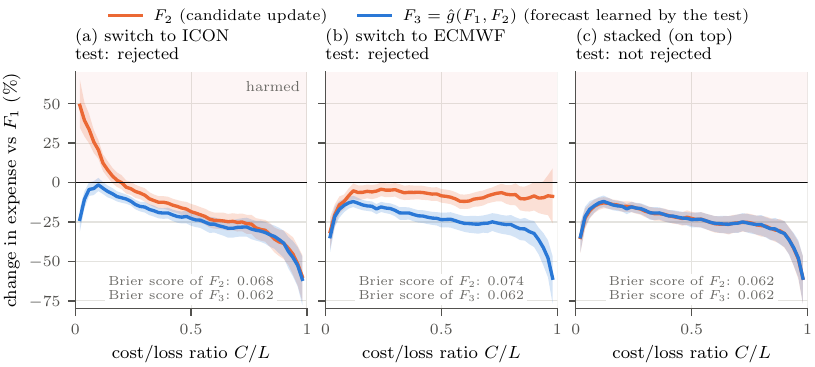}
\caption{Three updates of a probability-of-rain forecast, seen by all of its users (setting described in \cref{sec:exp_real}). The deployed forecast~$F_1$ is the GFS model, and each panel is a candidate update $F_2$. The horizontal axis runs through all possible users: each of them can protect against rain at a cost $C$, or lose $L$ if it rains while they are not protected. They protect when the forecast probability exceeds $C/L$.
The vertical axis is the change of the expected expense when $F_1$ is replaced by $F_2$, in percent of the excess expense of~$F_1$ over a perfect forecast, which protects exactly when it rains.
Negative is better, and the shaded region is harm. $F_3$ is the forecast fitted by our test of the do-no-harm contract, which pools $F_1$ and $F_2$.
The titles give the outcome of the test, with its empirical Bernstein threshold (\cref{sec:test_reject}).
Bands are $95\%$ block-bootstrap intervals. The Brier score of $F_1$ is $0.080$.}
\label{fig:intro}
\end{figure}

Forecast quality is usually measured via \emph{scoring rules}: $S(f,w)$ is the penalty paid when the forecast $f$ is made and the outcome $w$ materializes. $S$ is called \emph{proper} if announcing the true distribution of the outcome minimizes the expected penalty, so that the forecaster has no incentive to misreport \citep{gneiting2007strictly}.
For a binary outcome $w\in\{0,1\}$ and a forecast probability $p$, the most common example is the \emph{Brier score} $(p-w)^2$.
Note however that $F_2$ improving over $F_1$ for one proper score does not guarantee a do-no-harm property.
For example, \cref{fig:intro}(a) presents a weather service that replaces its probability-of-rain forecast by one whose Brier score is $15\%$ better, but ends up hurting some of its users.
We come back to this example at the end of the introduction, once the definitions needed to understand it are in place.

\paragraph{Downstream users and proper scores.}
We make two assumptions about the downstream agents. First, each agent knows the mechanism linking $(W,Z)$ to her own target $Y\in\cY$ (e.g., ``if the day is sunny and it is a Saturday, we rent about a hundred bikes''). Second, each agent treats the forecast $F$ as the true distribution of $W$ and picks the action that minimizes her expected loss under the distribution over $\cY$ induced by trusting $F$. Under these assumptions every downstream problem induces a proper scoring rule on forecasts of $W$, and the agent's expected loss is the expected value of this score (\cref{sec:induced}). The question then becomes one of forecast evaluation, for a score that the forecaster does not know: when is a forecast better than another for every proper score \citep{ehm2016quantiles,kruger2021generic}?

\paragraph{Calibration and refinement.}
By the classical calibration-refinement decomposition~\citep{murphy1973,degroot1983,brocker2009}, the expected loss of each user splits into two terms. A forecast $F$ is \emph{calibrated} if the outcome is distributed as announced: on the days on which it announces a $30\%$ chance of rain, it rains on $30\%$ of them, and likewise for every announced distribution. In general, the actual law of the outcome given the announcement, $\Law(W\mid F)$ (where $\Law(\cdot\mid\cdot)$ denotes a conditional law), is the \emph{recalibrated} forecast. The \emph{calibration error} is the price of announcing $F$ instead of $\Law(W\mid F)$, and the \emph{refinement error}, the loss of the recalibrated forecast, measures how much information the forecast carries about $W$. We deliberately handle the two terms separately (\cref{sec:calref}): the new forecast is required to be calibrated, and the remaining question is whether it is more refined than the old one for every score.
When comparing calibrated forecasts, the answer is known: the new forecast must \emph{Blackwell-dominate} the old one \citep{blackwell1951,blackwell1953,degroot1983}, meaning that the law of its recalibrated forecast must dominate that of the old one in the convex order (\cref{sec:blackwell}).
Blackwell dominance is necessary and sufficient, but it cannot serve as a do-no-harm contract, because the forecasting team has no practical way of checking it on its data.
It is a property of the recalibrated forecasts, which are not observed and must be estimated, and it compares their laws through infinitely many inequalities, which are not stable under estimation errors (\cref{sec:blackwell}).

\paragraph{Using the structure of an update.}
Blackwell dominance compares two forecasts through their separate laws, as if they had been produced by two teams that cannot communicate. 
The setting of updating a module in a pipeline has more structure than this: the team that builds the new forecast $F_2$ has access to the old forecast $F_1$.
By Strassen's theorem \citep{strassen1965}, Blackwell dominance holds if and only if the two recalibrated forecasts can be coupled, on some probability space, so as to satisfy a \emph{martingale condition} which requires that, given $F_1$, the update moves the recalibrated forecast in a direction that cannot be anticipated \citep{degroot1983,brocker2009}.
Since the team observes the two forecasts jointly, it can impose this condition on the deployed pair, making it stronger than Blackwell dominance, and holding on the joint law of $(F_1,F_2,W)$ rather than on two marginal laws (\cref{sec:relax}).
A second coupling theorem leads in the same way to a stronger and simpler condition, the \emph{adding information condition} (AIC), which requires that~$F_2$ carry all the information that $F_1$ has about $W$ (\cref{sec:oneline}).
In other words, AIC requires that $F_2$ is built on top of~$F_1$, whereas Blackwell dominance only requires that such a construction is possible in another probability space \citep{green1978two,brooks2022information}. 
AIC implies the martingale condition, which implies Blackwell dominance, and the converses do not hold.

\paragraph{The contract.}
Calibration of $F_2$ and AIC combine into a single equality (\cref{sec:oneline}):
\[
F_2=\Law(W\mid F_1,F_2,Z).
\]
When satisfied, this equality guarantees that the update does not hurt any user whose side information is included in $Z$, regardless of the calibration of the previous model $F_1$ (\cref{thm:contract}).
The contract can be simplified further when the side information $Z$ provides no information about the outcome $W$ that is not already given by the forecasts $(F_1,F_2)$ (i.e., $Z\indep W \mid (F_1,F_2)$, our \cref{ass:C1}).
In this case, it becomes $F_2=\Law(W\mid F_1,F_2)$, so that the forecaster does not have to deal with the side information of the users.

\paragraph{Testing the contract from within the module.}
Unlike Blackwell dominance, our contract above is a statement about a single conditional law, so it can be tested easily, on the data of the forecasting team (\cref{sec:testing}).
For any strictly proper score $S$, the gap $\E[S(F_2,W)]-\min_g\E[S(g(F_1,F_2,Z),W)]$ is the expected divergence between $F_2$ and $\Law(W\mid F_1,F_2,Z)$, which vanishes if and only if the contract holds.
Given a finite, i.i.d.\ sample of the two forecasts, the side information, and the outcome, we show how to construct a level $\alpha$ test for the null hypothesis that the contract holds.
Split the sample, and fit an estimator $\hat{g}$ of the minimizer above on the first part.
On the second, evaluate a lower bound of the gap, holding with probability $1 - \alpha$, and reject the update if this is positive.
Beyond the outcome of the test, this procedure returns a fitted forecast $\hat{g}(F_1, F_2, Z)$, which is an estimator of a valid update: a forecast that satisfies the contract with respect to both $F_1$ and $F_2$.
It can thus serve as a corrected update for the module when the test rejects, provided that both models $F_1, F_2$ keep running in the future.
Finally, while this first test can only reject an update but not certify that it is safe for any downstream user, restricting the class of test functions still yields an approximate contract (with an explicit slack) that can be certified from samples (\cref{sec:certify}).

\paragraph{A motivating example.}
\Cref{fig:intro} illustrates the contract and its test on real data.
The protocol is described in \cref{sec:exp_real}.
A weather service publishes a probability forecast for rain at noon, every day, for $30$ French cities. We consider probabilities of precipitation issued by three weather models, GFS, ECMWF and ICON, obtained from Open-Meteo \citep{zippenfenig2023openmeteo}. The deployed forecast $F_1$ is the raw probability of the GFS model, and the service considers three updates. Its users are all those who must decide whether to protect against rain: an event organizer who can rent a tent, a commuter who can take the train rather than her bike, a farmer who can postpone a treatment of her fields. Each of them can protect at a cost $C$, or risk a loss $L$ if it rains while she is not protected, and she protects when the forecast probability of rain exceeds her ratio $C/L$. Because the outcome is binary, these \emph{cost--loss} users represent all the possible users (formally, every proper score is a mixture of the scores they induce \citep{schervish1989}).
The horizontal axis of each panel therefore represents all possible downstream users, and the vertical axis shows what the update changes for each of them (above zero, the user is harmed).

In panel (a), the service switches to the ICON model, which has the best Brier score of the three models, $15\%$ lower than that of GFS, yet every user with $C/L<0.2$ is harmed, and our test rejects this update.
In panel (b), the service switches to the ECMWF model. The effect is a gain for every user, but the test rejects this update too. ECMWF was developed independently of GFS: its probabilities are not calibrated, and they do not carry all that GFS knows about the outcome, so the contract fails although no user is harmed.
This is the power that the test gives up in exchange for a condition that can be checked from samples, from within the module.
However, the forecast $F_3$ that was fitted to test the contract, which pools both the old and the new forecast, serves every user better than ECMWF and GFS do. $F_3$ could thus serve as a safe update for every user, provided that the forecaster keeps access to both ECMWF and GFS in the future. 
Finally, in panel (c), the new forecast is built on top of the old one, by stacking GFS with ECMWF. The test does not reject it as the fitted forecast $F_3$ coincides with $F_2$.

\paragraph{Related work.}
Our work sits at the intersection of several literatures, which we review in detail in \cref{sec:related}.
Work on backward compatibility in machine learning measures the harm of an update on one known task, mostly for hard predictions \citep{bansal2019updates,yan2021positive,milanifard2016launch}. We consider probabilistic forecasts and all downstream decision problems at once. The comparison of forecasts for every proper score is a classical topic of forecast evaluation \citep{degroot1983,brocker2009,ehm2016quantiles,kruger2021generic}, and so are the comparison of experiments in decision theory \citep{blackwell1951,blackwell1953,lecam1964,torgersen1991} and that of signals in the economics of information \citep{brooks2022information,brooks2024comparisons}.
Our contract (without side information) recovers a known property of a pair of forecasts, cross-calibration \citep{strahl2017cross,tsyplakov2015guidelines}, to which we give a decision-theoretic role and finite-sample tests.
Finally, several notions of calibration are designed for decision makers who best-respond to a forecast, such as decision calibration \citep{zhao2021calibrating} and omniprediction \citep{gopalan2022omnipredictors,gopalan2023loss}.
Our certificates rest on the loss outcome-indistinguishability argument of the latter. 
We are not aware of work that treats the replacement of a deployed probabilistic forecast as an \emph{update}, i.e., as a property of the joint law of the old forecast, the new forecast and the outcome, to be tested before deployment.

\paragraph{Contributions.}
Denoting by $\cR(F)$ the expected loss of a user with side information $Z$ who trusts the forecast $F$, our contributions are the following.
\begin{itemize}[nosep,leftmargin=15pt]
\item We show that $\cR(F)=\E[S_Z(F,W)]$ for a family $(S_z)_{z\in\cZ}$ of proper scores indexed by the side information, which cannot be averaged out in general (\cref{sec:induced}).
We extend Blackwell's criterion to these users: for a finite outcome space and forecasts that are calibrated given $Z$, $\cR(F_2)\le\cR(F_1)$ for every user if and only if $\E[\phi(F_1)\mid Z]\le\E[\phi(F_2)\mid Z]$ for every convex $\phi$ (\cref{cor:contract}).
\item We show that, for an arbitrary outcome space and with $\Gamma^Z_i:=\Law(W\mid F_i,Z)$,
\[
\underbrace{W\indep F_1\mid(F_2,Z)}_{\text{AIC}}
\quad\Longrightarrow\quad
\underbrace{\E\big[\Gamma^Z_2\mid F_1,Z\big]=\Gamma^Z_1}_{\text{martingale condition}}
\quad\Longrightarrow\quad
\underbrace{\cR(\Gamma^Z_2)\le\cR(\Gamma^Z_1)\ \text{for every user}}_{\text{$F_2$ more refined than $F_1$}},
\]
where the last condition is Blackwell dominance given $Z$ when the outcome space is finite (\cref{prop:mart_refines,prop:ai_mart}).
AIC and the calibration of $F_2$ given $Z$ combine into one equality, the contract $F_2=\Law(W\mid F_1,F_2,Z)$, which involves no recalibrated forecast and protects every downstream user (\cref{thm:contract}).
Without side information, the contract $F_2=\Law(W\mid F_1,F_2)$ still protects every user whose side information adds no information about $W$ beyond the two forecasts, so that the team can check it without knowing its users (\cref{cor:which_users}).
\item We propose a test of the contract whose level $\alpha$ holds in finite samples, for any outcome space (\cref{prop:level_test}), and we show that the forecast estimated by this test, $F_3=\Law(W\mid F_1,F_2,Z)$, satisfies $\cR(F_3)\le\min\{\cR(F_1),\cR(F_2)\}$ for every user (\cref{prop:pooled}). Given a class $\cU$ of users, we also compute a slack $\hat\varepsilon$ such that, with probability at least $1-\alpha$, $\cR_u(F_2)\le\cR_u(F_1)+\hat\varepsilon$ for all $u\in\cU$ at once (\cref{prop:certify}), in closed form for special function classes (\cref{sec:test_classes}). On semi-synthetic and real weather forecasts, the test rejects updates that improve the Brier score but harm some users, and the forecast $F_3$ improves on both models (\cref{sec:experiments}).
\end{itemize}

\paragraph{Outline.}
\Cref{sec:setting} presents the formal setting and \cref{sec:induced} the induced scoring rules. \Cref{sec:contract} derives the contract, and \cref{sec:testing} explains how to test it. \Cref{sec:experiments} illustrates these tools, first on a semi-synthetic weather-to-electricity pipeline in which every quantity is known exactly, and then on the real probability-of-rain forecasts of \cref{fig:intro}. \Cref{sec:related} reviews related work, and \cref{sec:conclusion} concludes. The appendices contain the proofs omitted from the main text (\cref{app:proofs,app:blackwell,app:proofs_testing,app:classes}), a discussion of the necessity of calibration (\cref{app:NecessityCalibration}), a test of the martingale condition (\cref{app:test_mart}), and the details of the experiments (\cref{app:exp}). The code and data of the experiments are available at \coderepo.

\section{Setting}\label{sec:setting}

\subsection{Forecasts, calibration and proper scoring rules}\label{sec:forecasts}

Let $W$ be a random variable taking values in a Polish space $\cW$, representing the outcome that the forecasting module is trying to predict (e.g., tomorrow's weather).
We consider a probabilistic forecaster that makes a prediction about the probability distribution of $W$.
We write $\cB_\cW$ for the Borel $\sigma$-algebra over $\cW$ and $\cP(\cW)$ for the set of probability measures on $(\cW, \cB_\cW)$.
In addition, all random variables are assumed to be defined on a common probability space $(\Omega,\fF,\P)$.
We call a \emph{forecast} of~$W$ any probability measure $f \in \cP(\cW)$. 
A \emph{random forecast} of~$W$ is a random variable~$F$ taking values in $\cP(\cW)$. It is typically designed using information about the outcome (e.g., a satellite image) that is subject to uncertainty\footnote{
Describing a forecaster by a random forecast, together with its joint law with the outcome, is classical in the statistical literature on forecast evaluation, where the underlying probability space is called a \emph{prediction space} \citep{gneiting2013combining}.
In machine learning terms, $F$ is the output of a model on the features of the day, and an update changes the model or the features.
}.

A random forecast $F$ of $W$ is said to be \emph{auto-calibrated} \citep{tsyplakov2013,gneiting2013combining} if it satisfies:
\begin{equation}\label{eq:autocal}
\P( W \in B \mid F) = F(B) \quad \text{for every } B\in\cB_\cW, \text{ a.s. }
\end{equation}
This condition is standard in the calibration literature; see e.g., \citet{gneiting2007calibration,gneiting2023} and \citet{dawid1982,degroot1983} for binary outcome.

A \emph{scoring rule} is a measurable function $S \colon \cP(\cW) \times \cW \to [0,\infty], \ (f, w) \mapsto S(f,w)$, with $S(f,w)$ the loss incurred by the forecast $f$ when the outcome $w$ materializes, with smaller values indicating better forecasts.
We then define the expected score $\bS$ of a forecast $f$ with respect to $\tilde f$:
\begin{equation}
\bS(f,\tilde f):=\int_\cW S(f,w)\,\tilde f(\dd w)\in[0,\infty].
\end{equation}

To every scoring rule $S$, we associate 
an \emph{entropy} $H_S: \cP(\cW) \to [0 , \infty]$ and a \emph{divergence} $d_S: \cP(\cW) \times \cP(\cW) \to [-\infty , \infty]$, given by
\[
H_S(f):=\bS(f,f),\qquad d_S(f,\tilde f):=\bS(f,\tilde f)-H_S(\tilde f), \, \text{ for all } f,\tilde f \in \mathcal{P}(\mathcal{W}),
\]
with $d_S(f,\tilde f):=\infty$ if $\bS(f,\tilde f)=\infty$. 

A scoring rule $S$ is called \emph{proper} \citep{gneiting2007strictly} if it is minimized when the true distribution of the outcome is reported,
\begin{equation}\label{eq:proper}
    \bS(\tilde f,\tilde f) \le \bS(f,\tilde f) \qquad \text{for all } f,\tilde f \in \cP(\cW),
\end{equation}
and \emph{strictly proper} if \eqref{eq:proper} holds with equality if and only if $f = \tilde f$.
For a proper $S$, $H_S(f)$ is the smallest expected score that a forecaster can achieve when $W\sim f$: it measures how uncertain $W$ is under $f$. The divergence $d_S(f,\tilde f)\ge0$ is the excess score paid for announcing $f$ when $W\sim \tilde f$.
\begin{example}[Brier score and logarithmic score]
For a binary outcome, the Brier score $S(f,w)=(f(\{1\})-w)^2$ is strictly proper, with entropy $H_S(f) = f(\{1\}) (1 - f(\{1\}))$.
For a finite $\cW$, the Brier score is $S(f,w) = \frac12\|f - \delta_w \|^2$, taking values in $[0,1]$ (the factor $\frac12$ makes it coincide with the binary Brier score when $\cW=\{0,1\}$).
The logarithmic score $S(f,w)=-\log f(\{w\})$ is also strictly proper, its entropy $H_S$ is the Shannon entropy and its divergence $d_S(f,\tilde f)=\KL(\tilde f\,\|\,f)$ is the Kullback--Leibler divergence (see for example \citet{waghmare2026proper}).
\end{example}

A forecast $F$ is often miscalibrated, meaning that when it takes value $f$, the outcome actually follows another distribution.
Since $\mathcal{W}$ is assumed to be Polish, there exists a stochastic kernel $\gamma$ on $\cP(\cW) \times \mathcal{B}_{\mathcal{W}}$ that is the regular conditional distribution of $W$ given $F$ \citep{kallenberg2002}, i.e., satisfying\footnote{Equivalently, for every bounded measurable $h\colon\cW\to\R$,
$\E\big[h(W)\mid F\big]=\int_\cW h(w)\gamma(\dd w\mid F)$ a.s.}
\[
\P(W \in B \mid F) = \gamma(B|F) \quad \text{a.s., for every } B \in \cB_\cW .
\]
We call $\Gamma_F := \gamma(\cdot | F)$ the \emph{recalibrated forecast}.
Note that it is itself a random forecast of $W$. For a forecast $F_i$, we write $\Gamma_i:=\Gamma_{F_i}$.

With this notation, auto-calibration \eqref{eq:autocal} writes $\gamma(\cdot|f) = f(\cdot)$ for $\Law(F)$-almost every $f$, so $F$ is auto-calibrated if and only if $\Gamma_F = F$ almost surely: recalibration leaves it unchanged.
The recalibrated forecast is always auto-calibrated: the tower property gives $\P(W \in B \mid \Gamma_F) = \E[ \P(W \in B \mid F) \mid \Gamma_F ] = \E[\Gamma_F(B) \mid \Gamma_F] = \Gamma_F(B)$.

Let $S$ be a proper scoring rule.
Given $F$, the outcome follows $\Gamma_F$, so by property of regular conditional distributions \citep{kallenberg2002} and by definition of $\bS$, $\E[S(F,W) \mid F] = \bS(F, \Gamma_F)$ almost surely.
Taking expectations and splitting $\bS(F,\Gamma_F) = d_S(F,\Gamma_F) + H_S(\Gamma_F)$ yields the
\emph{calibration-refinement decomposition} \citep{degroot1983,brocker2009}
\begin{equation}\label{eq:decomp}
\E\big[S(F,W)\big]
= \E\big[\bS(F,\Gamma_F)\big]
= \underbrace{\E\big[d_S(F,\Gamma_F)\big]}_{\text{calibration error}}
+ \underbrace{\E\big[H_S(\Gamma_F)\big]}_{\text{refinement error}} .
\end{equation}
By properness, the calibration error is nonnegative and equals $0$ if $F$ is auto-calibrated: it quantifies the gap between the forecast and the actual distribution of the outcome given the prediction that was made.
The refinement error is the uncertainty about $W$ that remains once $F$ is known. It measures the information that $F$ carries about $W$, and it coincides with the expected loss when $F$ is auto-calibrated.

We say that $F$ is \emph{calibrated} for a proper score $S$ if its calibration error for $S$ vanishes,
$d_S(F,\Gamma_F) = 0$ almost surely, in which case $\E\big[S(F,W)\big] = \E\big[H_S(\Gamma_F)\big]$.
As already observed, auto-calibrated $F$ are calibrated for every proper scores, but the converse may not hold if~$S$ is not strictly proper.

Let $F_1,F_2$ be two random forecasts of $W$ with recalibrated forecasts $\Gamma_1, \Gamma_2$.
We say that $F_2$ is \emph{more refined than $F_1$ for~$S$} if it has smaller refinement error,
\[
\E\big[H_S(\Gamma_2)\big]\le\E\big[H_S(\Gamma_1)\big].
\]

\subsection{The downstream decision problem}\label{sec:downstream}

We now consider a downstream user $u$ (e.g., the bike rental agency).
Her loss depends on a target $Y_u$ (e.g., the number of bikes she will rent tomorrow), a random variable taking values in $\cY_u$.
This target depends on the outcome $W$ (fewer bikes are rented when it rains), but also on other factors (e.g., whether the agency is running a promotional discount).
We gather these factors in a random variable $Z_u$ taking values in $\cZ_u$, which we call the \emph{side information} of the user.
As for $\cW$, $\cY_u$ and $\cZ_u$ are supposed to be Polish spaces equipped with their Borel $\sigma$-algebras $\cB_{\cY_u}$ and 
$\cB_{\cZ_u}$ respectively.

How the target depends on the outcome and the side information is described by the conditional distribution of $Y_u$ given $(W,Z_u)$.
We assume that the user knows this dependence. Formally, she has access to a stochastic kernel $K_u$ such that
\begin{equation}\label{eq:mechanism}
\P(Y_u\in B\mid W,Z_u)=K_u(B\mid W,Z_u)\quad\text{a.s., for every } B\in\cB_{\cY_u}.
\end{equation}
We call $K_u$ the \emph{mechanism} of the user.

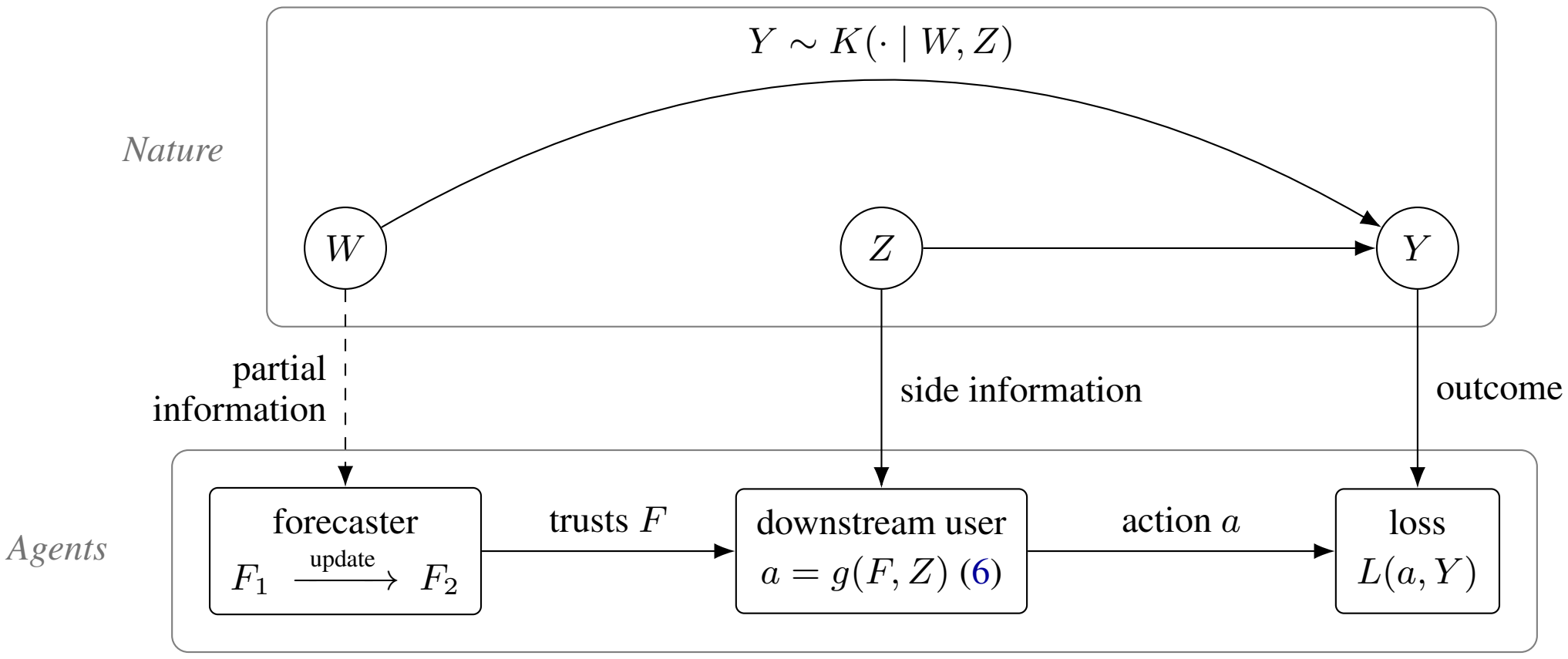
\begin{figure}[ht]
\centering
\begin{tikzpicture}[>={Latex[length=1.8mm]},font=\small,
  var/.style={draw,circle,inner sep=1pt,minimum size=7mm,fill=white},
  box/.style={draw,rounded corners=2pt,inner sep=5pt,align=center,fill=white},
  lbl/.style={font=\footnotesize,inner sep=1.5pt,fill=white},
  role/.style={font=\footnotesize\itshape,text=black!55,inner sep=1pt}]
\node[var] (W) at (0,0) {$W$};
\node[var] (Z) at (4.6,0) {$Z$};
\node[var] (Y) at (9.2,0) {$Y$};
\coordinate (top) at (4.6,1.75);
\draw[->] (W) to[bend left=30] node[lbl,above=0.1cm,pos=0.5] {$Y\sim K(\cdot\mid W,Z)$} (Y);
\draw[->] (Z) -- (Y);
\node[box] (F) at (0,-2.6) {forecaster\\[2pt] $F_1\ \xrightarrow{\ \text{update}\ }\ F_2$};
\node[box] (g) at (4.6,-2.6) {downstream user\\[2pt] %
$a=g(F,Z)$ \eqref{eq:g}};
\node[box] (L) at (9.2,-2.6) {loss\\[2pt] $L(a,Y)$};
\draw[->,dashed] (W) -- node[lbl,left=0.1cm,align=right] {partial\\ information} (F);
\draw[->] (F) -- node[lbl,above=0.1cm] {trusts $F$} (g);
\draw[->] (Z) -- node[lbl,right=0.1cm] {side information} (g);
\draw[->] (g) -- node[lbl,above=0.1cm] {action $a$} (L);
\draw[->] (Y) -- node[lbl,right=0.1cm] {outcome} (L);
\node[role,anchor=east] at (-1,0.85) {Nature};
\node[role,anchor=east] at (-2,-2.6) {Agents};
\begin{scope}[on background layer]
\node[fit=(W)(Z)(Y)(top),draw=gray,inner sep=9pt,rounded corners=4pt,fill=white] {};
\node[fit=(F)(g)(L),draw=gray,inner sep=9pt,rounded corners=4pt,fill=white] {};
\end{scope}
\end{tikzpicture}
\caption{The setting. Nature draws $W$ and the side information $Z$.
The target $Y$ is generated from $(W,Z)$ through~$K$.
The forecaster issues a forecast $F$ of $W$ ($F_1$ before an update, $F_2$ after).
The downstream user knows $K$, $L$ and $Z$ but not $W$.
She trusts the forecast, forms the induced predictive distribution of $Y$ and takes the Bayes action $a=g(F,Z)$, then pays $L(a,Y)$.
We ask when the update $F_1 \to F_2$ lowers her expected loss $\cR(F)$ defined in \eqref{eq:risk}.}
\label{fig:setting}
\end{figure}

The user observes her side information $Z_u$ (she knows whether she runs a discount tomorrow), but she does not observe~$W$ (tomorrow's weather).
For $W$, she relies on the forecast issued by the module (e.g., an $80\%$ chance of rain tomorrow).
With this information, she picks an action $a$ in a set $\cA$ (e.g., the number of bikes to make available) and suffers the loss $L_u(a,Y_u)$, where $L_u\colon\cA\times\cY_u\to[0,\infty)$ is measurable (\cref{fig:setting}).
We call any tuple $(Y_u,Z_u,K_u,L_u)$ a \emph{downstream problem} for some $u$. For ease of notation and if there is no risk of confusion, we drop the index $u$ and simply write $(Y,Z,K,L)$.
The forecasting team does not know who uses its forecasts, so it needs guarantees that hold for every user~$u$.
Note that one can equivalently let all users face a common target with common side information, so that a user is entirely described by her loss (\cref{rem:common_target}).

Given a forecast $f\in\cP(\cW)$ and side information $z\in\cZ$, the user forms the \emph{induced predictive distribution} of $Y$,
\begin{equation*}%
B \mapsto \int_\cW K(B\mid w,z)\,f(\dd w),
\end{equation*}
that is, she plugs $f$ in place of the unknown law of $W$, and she takes a Bayes action against it:
\begin{equation}\label{eq:g}
g(f,z)\in\argmin_{a\in\cA}\int_\cW\!\int_\cY L(a,y)\,K(\dd y\mid w,z)\,f(\dd w).
\end{equation}

We illustrate the previously introduced problem and concepts in \cref{fig:intro}. A very simple instance of this framework is described in what follows. Let $W\in\{0,1\}$ indicate whether it rains, and let the target be $Y=W$. We consider no side information and set $K(\cdot\mid w,z)=\delta_w$.
The user then faces two possible actions: $a_1$ has cost $C$ whatever the weather, and $a_2$ has cost $L>C$ if it rains and $0$ otherwise. If she follows a forecast that gives probability $p=f(\{1\})$ to rain, her expected cost is $C$ if she takes action $a_1$ and $pL$ otherwise, so her Bayes action \eqref{eq:g} is $a_1$ when $p>C/L$.

For any downstream problem, we consider the following assumptions throughout the paper.

\begin{assumption}{A}%
\label{ass:A}
For every $(f,z)\in\cP(\cW)\times\cZ$ the infimum in \eqref{eq:g} is attained, and $g\colon\cP(\cW)\times\cZ\to\cA$ is a measurable selection of minimizers.
\end{assumption}

\begin{assumption}{B}[Non-performative forecasts]\label{ass:NP}
The random forecasts $F_1,\dots,F_k$ under consideration are \emph{jointly non-performative}: $Y\indep(F_1,\dots,F_k)\mid(W,Z)$.
\end{assumption}
By \eqref{eq:mechanism}, \cref{ass:NP} implies that a regular conditional distribution of $Y$ given $W$, $Z$ and the forecasts $F_1,\dots,F_k$ is given by  $K$.
It holds for deterministic forecasts, and it is inherited by every random forecast that is a measurable function of $(F_1,\dots,F_k,Z)$, like the recalibrated forecasts $\Gamma_i$ and $\Gamma^Z_i$ of \cref{sec:forecasts,sec:sideinfo} and the pooled forecast of \cref{sec:test_correct}.
\Cref{ass:A,ass:NP} hold throughout the paper, for every user and every family of forecasts that a statement involves, and we do not repeat them.

Finally, the \emph{downstream risk} of a forecast $F$ is
\begin{equation}\label{eq:risk}
\cR(F):=\E\big[L(g(F,Z),Y)\big]\in[0,\infty] \, .
\end{equation}
It quantifies the expected loss suffered by a downstream user who trusts the forecast.

\subsection{The side information and the forecasts}\label{sec:sideinfo}

As presented above, in our setting the user ``trusts'' the forecast, in the sense that she picks her action as if the outcome~$W$ were distributed according to the distribution predicted.
Whether this is the right thing to do depends on how her side information relates to the forecast.
For example, a farmer who has her own barometer at her farm has access to some information that a regional weather forecast of tomorrow's weather may not contain, and trusting the forecast would mean ignoring that extra information.

We describe this relation with two assumptions, which we state for a family of forecasts $F_1,\dots,F_k$ of $W$.
In \cref{sec:induced} the family is a single forecast $F$, and from \cref{sec:contract} on it is the pair $(F_1,F_2)$ formed by the old and the new forecast.

\begin{assumption}{C1}[Uninformative side information]\label{ass:C1}
The side information provides no information about the outcome that is not already given by the forecasts, $W\indep Z\mid(F_1,\dots,F_k)$, that is,
\[
\P(W\in B\mid F_1,\dots,F_k,Z)=\P(W\in B\mid F_1,\dots,F_k)\quad\text{a.s., for every } B\in\cB_\cW .
\]
\end{assumption}

\begin{assumption}{C2}[Independent side information]\label{ass:C2}
The side information is independent of the outcome and of the forecasts, $Z\indep(W,F_1,\dots,F_k)$.
\end{assumption}

We say that \cref{ass:C1} or \cref{ass:C2} holds \emph{for} $F_1,\dots,F_k$.
\Cref{ass:C2} implies \cref{ass:C1}: if $Z$ is independent of $(W,F_1,\dots,F_k)$, it is also independent of $W$ given $(F_1,\dots,F_k)$.
We write $\nu:=\Law(Z)$ for the law of $Z$.

\paragraph{The recalibrated forecast given $Z$.}
The recalibrated forecast $\Gamma_F$ of \cref{sec:forecasts} is the distribution of the outcome given the announced forecast. A user is interested in the distribution of the outcome given everything she knows: the forecast made by the module but also her side information $Z$.
As for $\gamma$, there exists a stochastic kernel $\gamma^Z$ on $(\cP(\cW)\times\cZ)\times\cB_\cW$ that is the regular conditional distribution of $W$ given $(F,Z)$, i.e., satisfying
\[
\P(W\in B\mid F,Z)=\gamma^Z(B\mid F,Z)\quad\text{a.s., for every } B\in\cB_\cW .
\]
We call $\Gamma^Z_F:=\gamma^Z(\cdot \mid F,Z)$ the \emph{recalibrated forecast given $Z$}, and write $\Gamma^Z_i$ for that of a forecast $F_i$.
We say that $F$ is \emph{calibrated given $Z$} if $\Gamma^Z_F=F$ almost surely.
Like $\Gamma_F$, the recalibrated forecast given $Z$ is itself calibrated given $Z$, as the tower property gives $\P(W\in B\mid\Gamma^Z_F,Z)=\E[\P(W\in B\mid F,Z)\mid\Gamma^Z_F,Z]=\Gamma^Z_F(B)$.

\begin{remark}[$\Gamma^Z_F$ and $\Gamma_F$]\label{rem:GammaZ}
In general, $\Gamma^Z_F$ is not the recalibrated forecast $\Gamma_F$ of \cref{sec:forecasts}. The forecasting team can estimate~$\Gamma_F$ from its own records of forecasts and outcomes, whereas $\Gamma^Z_F$ also depends on the side information of the user.
By definition of conditional independence, the two coincide, $\Gamma^Z_F=\Gamma_F$ a.s., if and only if $W\indep Z\mid F$, that is, if \cref{ass:C1} holds for $F$. %
Similarly, $F$ is calibrated given $Z$ if and only if it is auto-calibrated and $W\indep Z\mid F$. Indeed, if $F=\Gamma^Z_F$, the tower property gives $\P(W\in B\mid F)=\E[F(B)\mid F]=F(B)=\P(W\in B\mid F,Z)$, and the converse is immediate.

\end{remark}

\paragraph{In practice.}
The two assumptions, and their failure, correspond to three kinds of side information.
\begin{itemize}[nosep,leftmargin=15pt]
\item \Cref{ass:C2} holds when $Z$ is about the user, not about Nature or the forecaster, for example the promotional discount of the bike rental agency, a variable generated independently of the weather and of the forecaster's data.
\item \Cref{ass:C1} holds without \cref{ass:C2} when $Z$ is correlated with the forecasts but is not informative about~$W$ once they are known.
For example, the season is correlated with the weather, but uninformative for a weather forecast that already takes it into account.
\item \Cref{ass:C1} fails when $Z$ contains information about $W$ that the forecasts do not, for example the farmer's barometer.
An update that helps every user with uninformative side information can still harm such a user.
\end{itemize}
The results of \cref{sec:induced,sec:contract} do not require \cref{ass:C1} or \cref{ass:C2}. These two assumptions control when~$Z$ can be removed from a statement.
Under \cref{ass:C2}, it can be removed everywhere.
Under \cref{ass:C1}, it can be removed from the contract, which allows the forecasting team to check it without observing the side information of its users.

\subsection{Aim}\label{sec:aim}

Let $F_1$ be the forecast before an update and $F_2$ be the forecast after it. We study when
\[
\cR_u(F_2)\le\cR_u(F_1)\qquad\text{for every user } u,
\]
i.e., when switching from $F_1$ to $F_2$ cannot hurt users who trust the forecast.
Our goal is to find a criterion that the forecasting team can check using its own data.

\section{The scoring rule induced by a downstream problem}\label{sec:induced}

In this section, we reformulate the user's expected loss as a function of the forecast she trusted and of the outcome that materialized (\cref{def:induced}), and identify this function as a scoring rule on forecasts of $W$, which we show is proper (\cref{prop:induced}).
The downstream risk rewrites exactly as the expected induced score (\cref{lem:risk_random}).
The proofs of this section are deferred to \cref{app:proofs_induced}.

\begin{definition}[Induced scoring rules]\label{def:induced}
Define, for $z\in\cZ$, $S_z,\Sbar\colon\cP(\cW)\times\cW\to[0,\infty]$ by
\begin{equation}\label{eq:Sz}
S_z(f,w):=\int_\cY L\big(g(f,z),y\big)\,K(\dd y\mid w,z),
\qquad
\Sbar(f,w):=\int_\cZ S_z(f,w)\,\nu(\dd z).
\end{equation}
\end{definition}
Both $S_z,\Sbar$ are well defined and jointly measurable in $(f,z,w)$, since $g$ is measurable by \cref{ass:A} and $L$ is measurable and nonnegative.%
As for $S$, we extend them to expected scores $\bS_z$ and $\bSbar$.

$S_z(f,w)$ is the expected loss of a user who, holding side information $z$, trusted the forecast $f$, acted accordingly, and then saw the outcome $w$ realize.
$\Sbar$ additionally averages $S_z$ over the distribution of the side information.
$S_z(f,w)$ also reads $\E[L(g(f,Z),Y)\mid W \! = \! w, Z \! = \! z]$ for $\Law(W,Z)$-a.e.\ $(w,z)$.%

Scoring a forecast by the loss of the Bayes action that it recommends is the classical way of building a proper scoring rule from a decision problem \citep{grunwald2004game,dawid2007geometry,brehmer2020properization}. The next proposition states this in our setting.
\begin{proposition}%
\label{prop:induced}
The following hold:
\begin{enumerate}[label=(\roman*)]
\item\label{it:ind_i} for all $f,\tilde f\in\cP(\cW)$ and $z\in\cZ$, the expected score $\bS_z(f,\tilde f)$ is the risk of the action $g(f,z)$ under the predictive distribution induced by $\tilde f$,
\begin{equation}\label{eq:Sz_mumu}
\bS_z(f,\tilde f)%
=\int_\cY L\big(g(f,z),y\big)\int_\cW K(\dd y\mid w,z)\,\tilde f(\dd w);
\end{equation}
\item\label{it:ind_ii} for every $z\in\cZ$, $S_z$ is a proper scoring rule;
\item\label{it:ind_iii} $\Sbar$ is a proper scoring rule, with $\bSbar(f,\tilde f)=\int_\cZ \bS_z(f,\tilde f)\,\nu(\dd z)$.
\end{enumerate}
\end{proposition}

\ref{it:ind_i} is immediate from the definitions above, \ref{it:ind_iii} is a direct implication of \ref{it:ind_ii} and the definition of $\Sbar$, and \ref{it:ind_ii} comes from the definition of a Bayes action. Indeed, when the outcome is distributed according to $\tilde f$, the action $g(\tilde f,z)$ minimizes the expected loss, so the action $g(f,z)$ of a user who trusted another forecast cannot do better.

\begin{remark}[Induced scores are rarely strictly proper]\label{rem:notstrict}
$S_z$ depends on $f$ only through the action $g(f,z)$, hence only through the features of $f$ that matter for the decision. If $\cW=\cY=\{0,1\}$, $\cA = [0,1]$, $K(\cdot\mid w,z)=\delta_w$ and $L(a,y)=(a-y)^2$, then $g(f,z)=f(\{1\})$ and $\Sbar$ is the Brier score. But if $\cW=\{0,1\}^2$ and only the first coordinate of $W$ is relevant to $Y$, $\Sbar$ ignores the second marginal of $f$ entirely.%
\end{remark}

For the cost--loss user of \cref{sec:downstream}, \eqref{eq:Sz} gives $S(f,w)=C$ if $f(\{1\})>C/L$ and $S(f,w)=L\,w$ otherwise. 
This score is proper but not strictly proper, since it only sees on which side of $C/L$ the forecast probability falls. Up to affine transformation, it is also an elementary score $S_\theta(f,w)=\theta\,\one\{f(\{1\})>\theta,\ w=0\}+(1-\theta)\,\one\{f(\{1\})\le\theta,\ w=1\}$ with threshold $\theta = C/L$. It is known that every proper score for a binary outcome is a mixture of such scores \citep{schervish1989,ehm2016quantiles}, which is why the cost--loss users of \cref{fig:intro} indirectly represent all possible users.

\begin{lemma}
\label{lem:risk_random}
Let $F$ be a random forecast of $W$. Then,
\begin{equation}\label{eq:risk_score}
\cR(F)=\E\big[S_Z(F,W)\big].
\end{equation}
If moreover \cref{ass:C2} holds for $F$, then $\cR(F)=\E[\Sbar(F,W)]$.
\end{lemma}

\paragraph{In practice.}
The bike rental agency only evaluates the weather forecast with its own profit and loss, and \eqref{eq:Sz} is this loss (the money lost on a day on which the forecast said $f$, the promotion status was $z$ and the weather turned out to be $w$). \Cref{prop:induced} says that this is always a proper score, so the forecaster
should always aim for a forecast that represents the true distribution of $W$. Following \cref{rem:notstrict}, it also usually ignores whole aspects of the forecast: for example, the agency does not care about the wind direction.

\begin{remark}\label{rem:random_scores}
The risk $\cR(F)=\E[S_Z(F,W)]$ weights the scores $S_z$ by the conditional law of $Z$ given $(F,W)$, which depends on the forecast. When \cref{ass:C2} holds for $F_1$ and for $F_2$, $\cR(F_i)=\int_\cZ\E[S_z(F_i,W)]\,\nu(\dd z)$ for $i=1,2$, so an update with a smaller expected score for every fixed $S_z$ is always beneficial. Without this independence it may harm some users, as the next example shows.
\end{remark}

\begin{example}[Better for every $S_z$, worse downstream]\label{ex:coord}
A biologist receives seeds in pairs, one from each of two plant lines $a$ and $b$. Each seed carries a trait of interest with probability $\frac12$, formally $W=(W^a,W^b)$ with $W^a,W^b$ independent fair coins, where $W^z=1$ if the seed from line $z$ carries the trait. For a forecast $f$ of $W$, denote by $f^z$ the probability it gives to $W^z=1$. Two forecasts are available:
\begin{itemize}[nosep,leftmargin=15pt]
    \item \emph{$F_1$ knows a little about both seeds.} Each seed undergoes a quick non-destructive test. The results $X_a,X_b$ are independent given $W$, and each is correct with probability $p=0.6$. $F_1$ is the conditional distribution of $W$ given $X_a$ and $X_b$, so it gives each seed probability $p$ or $1-p$ depending on its test result.
    \item \emph{$F_2$ knows everything about one seed and nothing about the other.} One seed $J\in\{a,b\}$ is chosen uniformly at random, independently of everything else, and analyzed in the lab. This reveals $W^J$ but destroys the seed. $F_2$ is the conditional distribution of $W$ given $J$ and $W^J$, so it gives probability $0$ or $1$ to seed $J$ and $\frac12$ to the other.
\end{itemize}
Both forecasts are conditional distributions of the outcome, so they are auto-calibrated. The biologist grows the remaining seed $Z\in\{a,b\}\setminus\{J\}$, predicts whether it carries the trait $Y=W^Z$, and is scored with the Brier score. Thus, her induced score is $S_z(f,w)=(f^z-w^z)^2$. 
Note that \cref{ass:C2} holds for $F_1$ since $Z$ is a function of $J$ (independent of $(W,F_1)$), and \cref{ass:C1} holds for $F_2$ as $Z$ is a function of $F_2$ (it is the seed to which $F_2$ gives $\frac12$).

For any $z\in\{a,b\}$, $F_2$ is better. Indeed, $\E[S_z(F_1,W)]=p(1-p)=0.24$, while $\E[S_z(F_2,W)]=\frac12\cdot 0+\frac12\cdot\frac14=\frac18$. However, $F_2$ is worse for the biologist as the seed she grows is never the analyzed one, so $F_2$ always gives it $\frac12$ and $\cR(F_2)=\frac14$, whereas $\cR(F_1)=p(1-p)<\frac14$.
\end{example}

\section{The do-no-harm contract}\label{sec:contract}

We state the results with $\Gamma^Z_i$ the recalibrated forecasts given $Z$ (\cref{sec:sideinfo}), and we show when the dependence on $Z$ can be removed. Explicitly, \cref{ass:C1} for $F_i$ implies $\Gamma^Z_i=\Gamma_i$, and \cref{ass:C2} additionally allows us to replace the random score $S_Z$ by the \emph{deterministic} proper score~$\Sbar$.

\subsection{Calibration, refinement and the downstream risk}\label{sec:calref}

Given everything the user knows ($F$ and $Z$), the outcome is distributed according to the recalibrated forecast given $Z$, $\Gamma^Z_F$. 
Therefore, the calibration-refinement decomposition \eqref{eq:decomp} applies to the random score $S_Z$, with $\Gamma^Z_F$ in place of $\Gamma_F$.
The proofs of this subsection are deferred to \cref{app:proofs_contract}.

\begin{proposition}%
\label{prop:risk_decomp}
For every random forecast $F$,
\begin{equation}\label{eq:risk_decomp}
\cR(F)=\E\big[S_Z(F,W)\big]=\underbrace{\E\big[d_{S_Z}(F,\Gamma^Z_F)\big]}_{\text{calibration error}}+\underbrace{\E\big[H_{S_Z}(\Gamma^Z_F)\big]}_{\text{refinement error}},
\qquad d_{S_Z}(F,\Gamma^Z_F)\ge0\ \text{a.s.}
\end{equation}
\end{proposition}

Since $\Gamma^Z_F$ is calibrated given $Z$ (\cref{sec:sideinfo}), \eqref{eq:risk_decomp} applied to the forecast $\Gamma^Z_F$ has no calibration term, and its refinement error is exactly the downstream risk $\cR(\Gamma^Z_F)$, i.e., the loss the user would still suffer if she were handed $\Gamma^Z_F$ instead of $F$. The calibration error is what she additionally suffers for being given $F$.

\begin{remark}[Calibration is score-relative]\label{rem:Scal}
The downstream risk only involves calibration for the user's own score.
For example, under \cref{ass:C2} for $F$, if $d_{\Sbar}(F,\Gamma_F)=0$ a.s., the user loses nothing by trusting $F$ instead of $\Gamma_F$.
Since $\Sbar$ is rarely strictly proper (\cref{rem:notstrict}), this is weaker than auto-calibration, and it is not related to calibration for another non-strictly proper score.
\end{remark}

\Cref{eq:risk_decomp} rewrites the downstream risk as a sum of a calibration term and a refinement term, so that improving the downstream risk reduces to improving that sum of two terms. 
We make the deliberate choice to control the two terms separately. For calibration we ask that the new forecast be calibrated given the side information (i.e., $F_2=\Gamma^Z_2$), so its calibration error vanishes for every user. When \cref{ass:C1} or \cref{ass:C2} holds for $F_2$, this is auto-calibration as $\Gamma^Z_2=\Gamma_2$ (\cref{rem:GammaZ}).
This loses some generality as an update could worsen the calibration error for some scores and still help every user if its refinement gain compensates. 
We justify this choice in two ways.
First, calibration is desirable in itself (whether or not the forecast is updated) since it makes the forecasts interpretable.
A calibrated forecast can be read literally, which is what downstream users do in our setting: a user who is told that there is a $30\%$ chance of rain acts as if it rains on $30\%$ of such days.
Second, the alternatives do not appear easier. Comparing total scores directly (i.e., asking $\E[S(F_2,W)]\le\E[S(F_1,W)]$ for every proper score) is to our knowledge an open question beyond binary outcomes.
One could also ask only that $F_2$ be better calibrated than $F_1$ for every proper score (instead of being auto-calibrated), but this can be reformulated as a problem of comparing total scores (\cref{app:NecessityCalibration}).

\subsection{Blackwell dominance: the exact condition}\label{sec:blackwell}

Once $F_2$ is calibrated, the update is safe for a given user as soon as $F_2$ is more refined than $F_1$ for her induced score. The forecaster does not know which downstream problems its forecast will be fed into, so the robust requirement is refinement for \emph{every} score that a user could induce. 
Since the refinement error $\E[H_{S_Z}(\Gamma^Z_i)]$ only involves the joint law of $(\Gamma^Z_i,Z)$, this requirement is Blackwell's comparison of experiments \citep{blackwell1951,blackwell1953}.
\emph{$\cW$ is assumed finite in this subsection}, so that $\cP(\cW)$ is the simplex $\Delta:=\{f\in\R^\cW_+:\sum_wf(w)=1\}$ and a random forecast is a random vector in $\Delta$ (we discuss general outcome spaces in \cref{rem:polish}).
The proofs of this subsection are given in \cref{app:blackwell}.

\begin{definition}[Convex order, Blackwell dominance]\label{def:blackwell}
Let $M_1,M_2$ be random forecasts of $W$, i.e., random vectors in $\Delta$. We say that $M_2$ \emph{dominates $M_1$ in the convex order}, and write $M_1\cx M_2$, if
\begin{equation}\label{eq:cx}
\E\big[\phi(M_1)\big]\le\E\big[\phi(M_2)\big]\qquad\text{for every convex }\phi\colon\R^\cW\to\R .
\end{equation}
A random forecast $F_2$ of $W$ \emph{Blackwell-dominates} $F_1$ if $\Gamma_1\cx\Gamma_2$, and \emph{Blackwell-dominates $F_1$ conditionally on $Z$} if $\E[\phi(\Gamma^Z_1)\mid Z]\le\E[\phi(\Gamma^Z_2)\mid Z]$ a.s.\ for every convex $\phi\colon\R^\cW\to\R$.
\end{definition}

This is the usual convex order of random vectors \citep{shaked2007}, which only depends on the marginal laws of $M_1$ and $M_2$ (or their conditional counterparts when conditioning on $Z$).
Because all recalibrated forecasts have the same mean $\E[\Gamma_F]=\Law(W)$, the convex order of $\Gamma_F$ only compares how dispersed they are around the law of $W$. Note that the constant forecast $\Law(W)$ is the smallest recalibrated forecast in the convex order and the perfect forecast $\delta_W$ the largest.
In general, a recalibrated forecast carries more information when its values lie farther from the mean $\Law(W)$ and closer to the vertices of $\Delta$, where the outcome is known with certainty.

To state the exact refinement condition, we need scores that may depend on the side information. A \emph{random proper score} is a family $(S_z)_{z\in\cZ}$ of proper scoring rules with values in $[0,\infty]$ such that $(z,f,w)\mapsto S_z(f,w)$ is jointly measurable.

\begin{proposition}\label{thm:blackwell}
Let $\cW$ be finite, $F_1,F_2$ be random forecasts of $W$ and $Z$ a random variable in $\cZ$. The following are equivalent:
\begin{enumerate}[label=(\roman*)]
\item\label{it:bw_all} $\E[H_{S_Z}(\Gamma^Z_2)]\le\E[H_{S_Z}(\Gamma^Z_1)]$ for every random proper score $(S_z)_{z\in\cZ}$;
\item\label{it:bw_cx} $F_2$ Blackwell-dominates $F_1$ conditionally on $Z$.
\end{enumerate}

\end{proposition}

Note that when $Z$ is constant, or more generally under \cref{ass:C2} for $F_1$ and for $F_2$, $\Gamma^Z_i=\Gamma_i$ is independent of~$Z$, so \ref{it:bw_all} is equivalent to $F_2$ being more refined than $F_1$ for every (deterministic) proper score and \ref{it:bw_cx} rewrites as $F_2$ Blackwell-dominates $F_1$.

For constant $Z$, \cref{thm:blackwell} is Blackwell's comparison of experiments \citep{blackwell1951,blackwell1953}, restated for well-calibrated forecasters by \citet{degroot1983,degroot1986}.
The implication \ref{it:bw_all}$\Rightarrow$\ref{it:bw_cx} follows from the Savage representation, by which every smooth convex function on $\Delta$ is, up to sign and a constant, the entropy of a proper score \citep{savage1971elicitation,gneiting2007strictly}.
Note that \ref{it:bw_cx} holds if and only if $\Law(\Gamma^Z_1\mid Z=z)\cx\Law(\Gamma^Z_2\mid Z=z)$ for $\nu$-a.e.\ $z$ \citep{leskela2017}.
The proof is given in \cref{app:proof_blackwell}.

\begin{corollary}\label{cor:contract}
Let $\cW$ be finite, and let $F_2$ be calibrated given $Z$.
If $F_2$ Blackwell-dominates $F_1$ conditionally on $Z$, then $\cR(F_2)\le\cR(F_1)$ for every downstream problem with side information $Z$, whatever the calibration of~$F_1$.
If $F_1$ is calibrated given $Z$ as well, the converse holds: $\cR(F_2)\le\cR(F_1)$ for every downstream problem with side information~$Z$ only if $F_2$ Blackwell-dominates $F_1$ conditionally on $Z$.
\end{corollary}

In other words, between forecasts that are calibrated given the side information, Blackwell dominance conditionally on the side information is the necessary and sufficient condition that protects every user.

\paragraph{Limits of Blackwell dominance.}
Certifying Blackwell dominance from data raises several difficulties.
First, the recalibrated forecasts given $Z$ are not observed and must be estimated, which requires a non-parametric regression of $W$ on each $(F_i,Z)$, and only after that can the two estimated laws be compared.
Second, the convex order is not stable under estimation errors. When $\Gamma_1$ and $\Gamma_2$ have the same law, arbitrarily small estimation errors make the estimated laws incomparable, so a test needs a tolerance, i.e., a relaxation of the order such as Le Cam's deficiency \citep{lecam1964,torgersen1991}. Statistical tests of the convex order in general dimension are recent \citep{wiesel2023convexorder,kim2024convexorder}, and they assume samples from the two laws, whereas here the recalibrated forecasts are themselves estimated.
Finally, unless $Z$ is independent of the recalibrated forecasts (in particular under \cref{ass:C2}), the comparison must hold for $\nu$-a.e.~$z$.

The binary case is however an exception.
In this case, the convex order compares the laws of the recalibrated probabilities $\Gamma_i(\{1\})=\P(W=1\mid F_i)$, and it reduces to a one-parameter family of inequalities \citep{shaked2007}.
When $Z$ is constant (or more generally under \cref{ass:C2} for $F_1$ and for $F_2$), $F_2$ Blackwell-dominates $F_1$ if and only if $\E\big[(\Gamma_1(\{1\})-t)_+\big]\le\E\big[(\Gamma_2(\{1\})-t)_+\big]$ for every $t\in(0,1)$ (under \cref{ass:C1}, conditionally on $Z$). 
In that setting, \citet{feng2025predictor} go further and quantify the largest advantage that one predictor offers over another across all decision problems, for predictors that need not be calibrated.
Their criterion compares $\E[(W-t)\one\{F_1>t\}]$ and $\E[(W-t)\one\{F_2>t\}]$, so that in this case the risks of all users can be compared directly from data, without recalibration (\cref{app:NecessityCalibration}).
We are not aware of a comparable reduction beyond that case, i.e., for a non-binary outcome or for users whose scores depend on their side information.

\subsection{Relaxing Blackwell dominance: the martingale condition}\label{sec:relax}

Blackwell dominance compares two forecasts through the separate laws of their recalibrated versions, as if they had been produced by two teams that never talked to each other. However, it can be expressed through a joint law instead, stating that the two recalibrated forecasts can be coupled into a martingale.

\begin{proposition}[Blackwell dominance as a martingale coupling]\label{prop:strassen}
Let $\cW$ be finite. The following are equivalent:
\begin{enumerate}[label=(\roman*)]
\item\label{it:c_bw} $F_2$ Blackwell-dominates $F_1$: $\Gamma_1\cx\Gamma_2$;
\item\label{it:c_mart} on some probability space $(\Omega',\fF',\P')$ there are random vectors $M_1,M_2$ in $\Delta$ with
\[
M_1\eqd\Gamma_1,\qquad M_2\eqd\Gamma_2,\qquad \E'[M_2\mid M_1]=M_1\ \ \P'\text{-a.s.}
\]
\end{enumerate}
\end{proposition}

This is Strassen's theorem \citep{strassen1965}, see also \citet{shaked2007}. That \ref{it:c_mart} implies \ref{it:c_bw} is immediate by conditional Jensen's inequality. \citet{kruger2021generic} use it in the same role for auto-calibrated mean forecasts of a real-valued outcome, and \citet{leskela2017} give a conditional version, with conditional Blackwell dominance and couplings that preserve the laws of $(\Gamma^Z_i,Z)$.

Strassen's theorem asserts that \emph{some} pair of random forecasts with the marginal laws of $\Gamma_1$ and $\Gamma_2$ forms a martingale, but it does not concern the actual pair $(\Gamma_1,\Gamma_2)$ that is deployed. In our setting, the team that builds $F_2$ has access to~$F_1$, and is often the team that built it, so it observes the two forecasts jointly together with the outcome. It can therefore require the martingale relation directly on the deployed pair of recalibrated forecasts (on the probability space on which its data live).
Note that this is a condition on the joint law of $(F_1,F_2,Z,W)$ rather than on two marginal laws.%

\begin{figure}[ht]
\centering
\begin{tikzpicture}[x=8cm,y=0.8cm,>={Latex[length=1.8mm]},font=\small]
\draw[->] (-0.03,0) -- (1.06,0) node[right] {$F(\{1\})$};
\foreach \x/\l in {0/0,1/1} \draw (\x,0.07) -- (\x,-0.07) node[below] {$\l$};
\node[fill=black,rectangle,inner sep=1.8pt,label=above:{$F_1=0.3$}] (a) at (0.3,1.5) {};
\node[fill=black,rectangle,inner sep=1.8pt,label=above:{$F_1=0.7$}] (b) at (0.7,1.5) {};
\node[fill=blue!50!black,circle,inner sep=1.7pt,label=below:{$F_2=0.16$}] (a1) at (0.155,0) {};
\node[fill=blue!50!black,circle,inner sep=1.7pt,label=below:{$F_2=0.5$}] (c) at (0.5,0) {};
\node[fill=blue!50!black,circle,inner sep=1.7pt,label=below:{$F_2=0.84$}] (b1) at (0.845,0) {};
\draw[->] (a) -- node[left,pos=.5] {$0.58$} (a1);
\draw[->] (a) -- node[right,pos=.5] {$0.42$} (c);
\draw[->] (b) -- node[left,pos=.5] {$0.42$} (c);
\draw[->] (b) -- node[right,pos=.5] {$0.58$} (b1);
\end{tikzpicture}
\caption{A martingale update (binary outcome, forecasts are identified with the probability $F(\{1\})$ that they give to the outcome $1$, and $Z$ is constant): $W\sim\Ber(\frac12)$, $X_1,X_2$ conditionally independent given $W$ with $\P(X_i=W\mid W)=0.7$, $F_1=\Law(W\mid X_1)$, $F_2=\Law(W\mid X_1,X_2)$. Both forecasts are auto-calibrated, so $\Gamma_i=F_i$. Given $F_1=0.7$ the second observation moves the forecast to $0.84$ (probability $0.58$) or back to $0.5$ (probability $0.42$), and $0.58\times0.84+0.42\times0.5 \simeq 0.7$: the direction of the update is unpredictable from~$F_1$. Here $F_2$ is built on top of $F_1$: it even adds information to it, in the sense of \cref{def:ai}.}
\label{fig:bary}
\end{figure}
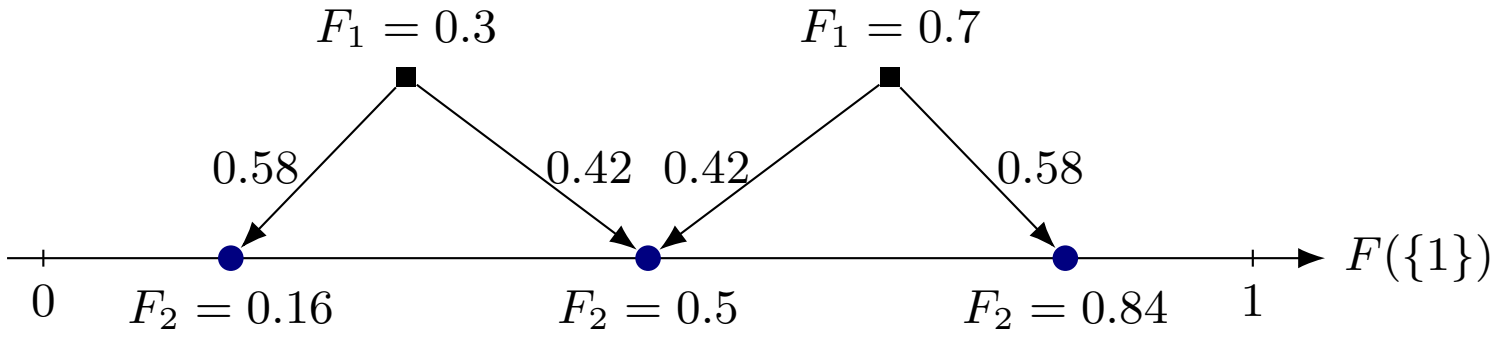

\begin{definition}[Martingale condition]\label{def:mart}
Two random forecasts $F_1,F_2$ of $W$ satisfy the \emph{martingale condition} if
\begin{equation}\label{eq:mart}
\E\big[\Gamma^Z_2(B)\mid F_1,Z\big]=\Gamma^Z_1(B)\quad\text{a.s., for every } B\in\cB_\cW .
\end{equation}
\end{definition}
The martingale condition says that, given what $F_1$ and the user know, the update moves the recalibrated forecast in a direction that cannot be anticipated (\cref{fig:bary}).
For auto-calibrated forecasts and constant $Z$ (or under \cref{ass:C2} for $(F_1,F_2)$), it reads $F_1=\E[F_2\mid F_1]$.
Without side information and for a finite outcome space, \eqref{eq:mart} is the condition under which \citet{brocker2009} calls $F_2$ \emph{sufficient} for $F_1$, extending the sufficiency of \citet{degroot1983,degroot1986} to forecasts that need not be calibrated. For auto-calibrated forecasts, it is the \emph{martingale dominance} of $F_2$ over $F_1$ in the economics of information \citep{brooks2024comparisons}.

We discuss in \cref{app:test_mart} how to test this condition in practice and the limitations of doing so.

By the tower property, \eqref{eq:mart} implies $\E[\Gamma^Z_2(B)\mid\Gamma^Z_1,Z]=\Gamma^Z_1(B)$ since $\Gamma^Z_1$ is a function of $(F_1,Z)$, then conditional Jensen's inequality gives $\E[\phi(\Gamma^Z_2)\mid\Gamma^Z_1,Z]\ge\phi(\Gamma^Z_1)$ for every convex~$\phi$, and taking conditional expectations given $Z$ shows that $F_2$ Blackwell-dominates $F_1$ conditionally on $Z$. %
We now show that \eqref{eq:mart} directly implies a better refinement for every proper score, even for an arbitrary outcome space $\cW$.

\begin{proposition}[Martingale condition implies refinement]\label{prop:mart_refines}
Let $\cW$ be arbitrary and $F_1,F_2$ satisfy the martingale condition. Then, $\E[H_{S_Z}(\Gamma^Z_2)]\le\E[H_{S_Z}(\Gamma^Z_1)]$ for every random proper score.

Additionally, if $\E[H_{S_Z}(\Gamma^Z_2)]<\infty$,
\[
\E\big[H_{S_Z}(\Gamma^Z_1)\big]-\E\big[H_{S_Z}(\Gamma^Z_2)\big]=\E\big[d_{S_Z}(\Gamma^Z_1,\Gamma^Z_2)\big].
\]
\end{proposition}

\begin{proof}
Fix a random proper score $(S_z)$. Conditional Fubini \citep[see, e.g.,][Theorem~6.4]{kallenberg2002} with \eqref{eq:mart} gives
\[
\E\big[\bS_Z(\Gamma^Z_1,\Gamma^Z_2)\mid F_1,Z\big]=\int_\cW S_Z(\Gamma^Z_1,w)\,\Gamma^Z_1(\dd w)=H_{S_Z}(\Gamma^Z_1)\quad\text{a.s.},
\]
so that $\E[\bS_Z(\Gamma^Z_1,\Gamma^Z_2)]=\E[H_{S_Z}(\Gamma^Z_1)]$. Properness of $S_Z$ at the realizations gives $\bS_Z(\Gamma^Z_1,\Gamma^Z_2)\ge H_{S_Z}(\Gamma^Z_2)$, and taking expectations yields the inequality. When $\E[H_{S_Z}(\Gamma^Z_2)]<\infty$, the gap $\bS_Z(\Gamma^Z_1,\Gamma^Z_2)-H_{S_Z}(\Gamma^Z_2)$ is $d_{S_Z}(\Gamma^Z_1,\Gamma^Z_2)$ by definition, and taking expectations yields the identity.
\end{proof}

The identity says that the refinement gain is the expected divergence between the two recalibrated forecasts. For constant $Z$ and a finite outcome space, this is the result of \citet{brocker2009}, who shows that sufficiency orders the resolution term of every proper score without calibration (for calibrated forecasts, it is \citet{degroot1983}).

Combined with \eqref{eq:risk_decomp}, \cref{prop:mart_refines} yields a first sufficient condition for a safe update. If $F_1,F_2$ satisfy the martingale condition and $F_2$ is calibrated given $Z$, then $\cR(F_2)=\E[H_{S_Z}(\Gamma^Z_2)]\le\E[H_{S_Z}(\Gamma^Z_1)]\le\cR(F_1)$ for every downstream problem with side information $Z$.
Note that the martingale condition is a condition on the recalibrated forecasts $\Gamma^Z_1,\Gamma^Z_2$. A martingale update $F_1=\E[F_2\mid F_1]$ for the announced forecasts $F_1,F_2$ would only lower the \emph{announced} entropy $\E[H_S(F_2)]$ for every proper score, but without calibration this says nothing about refinement.%

The martingale condition is strictly stronger than Blackwell dominance. 
It is easy to construct a pair of forecasts where Blackwell dominance holds but not the martingale condition. Indeed, consider two forecasters of equal quality who rely on different observations with independent errors: their recalibrated forecasts have the same law so each Blackwell-dominates the other, yet the martingale condition fails in both directions.

\subsection{Adding Information Condition and the one-line contract}\label{sec:oneline}

The martingale condition is stated on the recalibrated forecasts. 
A team that builds $F_2$ with $F_1$ at hand can require a stronger property, stated on the forecasts as they are announced: that $F_2$ carries all the information that $F_1$ has about $W$.
The proofs of \cref{prop:coupling} and of \cref{lem:single} are deferred to \cref{app:coupling} and \cref{app:proofs_contract}, respectively.

\begin{definition}[Adding Information Condition, AIC]\label{def:ai}
A random forecast $F_2$ \emph{adds information} to $F_1$ if $W\indep F_1\mid(F_2,Z)$, i.e.,
\begin{equation}\label{eq:ai}
\P(W\in B\mid F_1,F_2,Z)=\P(W\in B\mid F_2,Z)\quad\text{a.s., for every } B\in\cB_\cW .
\end{equation}
\end{definition}
Under \cref{ass:C2} for $(F_1,F_2)$, AIC is equivalent to $W\indep F_1\mid F_2$.%

With constant $Z$, AIC holds when $\sigma(F_1)\subset\sigma(F_2)$, and when $F_i=\Law(W\mid\cI_i)$ are the posteriors given nested information $\cI_1\subset\cI_2$, as in \cref{fig:bary}. For such ideal forecasts, the better-informed one has a smaller expected score for every proper score \citep{tsyplakov2011comment,holzmann2014role}, and refinement is ordered by nested information without any calibration \citep{pohle2020murphy}. In the economics of information, the condition is called \emph{sufficiency} of $F_2$ for $F_1$ \citep{brooks2024comparisons}, a stronger notion than the sufficiency of \citet{brocker2009} recalled in \cref{sec:relax}.

AIC relates to Blackwell dominance in the same way as the martingale condition. Blackwell dominance says that a coupling with a certain property exists, while AIC requires that the deployed forecasts themselves have this property.

\begin{proposition}
\label{prop:coupling}
Let $\cW$ be finite. $F_2$ Blackwell-dominates $F_1$ if and only if on some probability space $(\Omega'',\fF'',\P'')$ there are random vectors $N_1,N_2$ in $\Delta$ and a random variable $\tilde W$ in $\cW$ with
\begin{equation}\label{eq:ai_coupling}
(N_1,\tilde W)\eqd(\Gamma_1,W),\qquad (N_2,\tilde W)\eqd(\Gamma_2,W),\qquad \tilde W\indep N_1\mid N_2 .
\end{equation}
\end{proposition}

The first two requirements say that $N_i$ is a copy of the recalibrated forecast $\Gamma_i$. In particular, it is an auto-calibrated forecast of $\tilde W$, with the same expected score as $\Gamma_i$ for every scoring rule. The third says that $N_2$ adds information to $N_1$ (\cref{def:ai} with constant $Z$), i.e., once $N_2$ is known $N_1$ says nothing more about $\tilde W$. However, the joint law of $(N_1,N_2)$ need not be that of $(\Gamma_1,\Gamma_2)$.

\Cref{prop:coupling} is Blackwell's theorem \citep{blackwell1951,blackwell1953,sherman1951,stein1951}, restated for forecasts. In Blackwell's vocabulary, the outcome is the \emph{state} and a forecast is an \emph{experiment}, a signal about the state. His theorem says that one experiment is worth at least as much as another in every decision problem if and only if the second can be simulated from the first, by adding noise that does not depend on the state. Once the two signals are defined on a common probability space, ``simulated from $N_2$ with noise that does not depend on the state'' is the conditional independence $\tilde W\indep N_1\mid N_2$, and \citet{green1978two} show that such a common space can always be constructed. 
\Cref{prop:strassen} states the same theorem in terms of the posteriors: the more informative experiment is the one whose posterior is more spread out around their common mean \citep{blackwell1951}.
Our proof (\cref{app:coupling}) derives \cref{prop:coupling} from \cref{prop:strassen}.

\Cref{prop:coupling} describes the gap between the two notions.
Blackwell dominance says that $F_2$ \emph{could have been} built on top of $F_1$, while AIC says that $F_2$ \emph{was} built on top of $F_1$. 
Only AIC is a property of the joint law of $(F_1,F_2,W)$, which the forecasting team observes. It is therefore the requirement we use when the team builds $F_2$ with $F_1$ at hand.
The gap matters when two forecasts are built independently: one can serve every user better than the other without being built on top of it. The switch from GFS to ECMWF in \cref{fig:intro}(b) illustrates this.

For a finite outcome space and constant $Z$, AIC thus implies Blackwell dominance by \cref{prop:coupling}.
We now show that, for an arbitrary outcome space and with side information, AIC implies the martingale condition, so that $F_2$ is still more refined than $F_1$ for every proper score by \cref{prop:mart_refines}.

\begin{proposition}%
\label{prop:ai_mart}
Let $\cW$ be arbitrary. If $F_2$ adds information to $F_1$, then $F_1,F_2$ satisfy the martingale condition. Consequently, by \cref{prop:mart_refines}, $\E[H_{S_Z}(\Gamma^Z_2)]\le\E[H_{S_Z}(\Gamma^Z_1)]$ for every random proper score.
\end{proposition}

\begin{proof}
Fix $B$. By the definition of $\Gamma^Z_2$, AIC \eqref{eq:ai}, the tower property and the definition of $\Gamma^Z_1$,
\[
\E\big[\Gamma^Z_2(B) | F_1,Z\big] \! = \! \E\big[\P(W \! \in \! B | F_2,Z) | F_1,Z\big] \! = \! \E\big[\P(W \! \in \! B | F_1,F_2,Z) | F_1,Z\big] \! = \! \P(W \! \in \! B | F_1,Z) \! = \! \Gamma^Z_1(B). \qedhere
\]
\end{proof}

The converse of \cref{prop:ai_mart} fails. In fact, the update can satisfy the martingale condition and therefore be safe for every user, with $F_1$ still carrying some information about $W$ that $F_2$ lacks.
The three conditions are thus ordered: AIC is stronger than the martingale condition, which is stronger than Blackwell dominance. Each step gives up some generality for a condition that is easier to check. 

Calibration of $F_2$ given $Z$ and AIC combine into a single equality, which holds or fails without any assumption on the side information. 
Unlike the conditions of \cref{sec:blackwell,sec:relax} it involves no recalibrated forecast (neither $\Gamma^Z_i$ nor $\Gamma_i$), and under \cref{ass:C1} for $(F_1,F_2)$ it does not involve the side information either (\cref{cor:which_users}).
We write $\Gamma^Z_{12}:=\Law(W\mid F_1,F_2,Z)$ for the \emph{pooled recalibration}, which is the best forecast that can be computed from both forecasts and the side information. 
We also write $\Gamma_{12}:=\Law(W\mid F_1,F_2)$ for the pooled recalibration without side information. Under \cref{ass:C1} for $(F_1,F_2)$, $\Gamma_{12}=\Gamma^Z_{12}$.

\begin{lemma}
\label{lem:single}
For random forecasts $F_1,F_2$ and any side information $Z$, the following are equivalent:
\begin{enumerate}[label=(\roman*)]
\item\label{it:s_one} $F_2=\Gamma^Z_{12}$, i.e., $F_2=\Law(W\mid F_1,F_2,Z)$;
\item\label{it:s_two} $F_2$ is calibrated given $Z$ and $F_2$ adds information to $F_1$, i.e., $F_2=\Law(W\mid F_2,Z)$ and $W\indep F_1\mid(F_2,Z)$.
\end{enumerate}
Under \cref{ass:C1} for $(F_1,F_2)$, \ref{it:s_one} reads $F_2=\Gamma_{12}$.
\end{lemma}

\begin{theorem}[The do-no-harm contract]\label{thm:contract}
Let $F_1,F_2$ be random forecasts of $W$ such that
\begin{equation}\label{eq:contract}
F_2=\Law(W\mid F_1,F_2,Z).
\end{equation}
Then $\cR(F_2)\le\cR(F_1)$ for every downstream problem with side information $Z$. More precisely, $\cR(F_1)=\cR(F_2)+\E[d_{S_Z}(F_1,F_2)]$.%
\end{theorem}

\begin{proof}
By \cref{lem:risk_random}, $\cR(F_i)=\E[S_Z(F_i,W)]$ for $i=1,2$. Conditional Fubini with \eqref{eq:contract} gives $\E[S_Z(F_i,W)\mid F_1,F_2,Z]=\bS_Z(F_i,F_2)$ a.s. Hence, by properness of $S_Z$ at the realizations,
\[
\cR(F_1)=\E\big[\bS_Z(F_1,F_2)\big]\;\ge\;\E\big[\bS_Z(F_2,F_2)\big]=\E\big[H_{S_Z}(F_2)\big]=\cR(F_2),
\]
and the difference is $\E[d_{S_Z}(F_1,F_2)]$.
\end{proof}

The proof is the calibration-refinement argument of \cref{sec:calref}, applied conditionally on everything that the forecaster and the user know, $(F_1,F_2,Z)$.

The side information in \eqref{eq:contract} need not be exactly that of the user: the contract protects every user whose side information adds nothing about $W$ to what the contract conditions on.

\begin{corollary}
\label{cor:which_users}
Let \eqref{eq:contract} hold, and consider a user $u$ with side information $Z_u$. Assume that $Z_u$ is a measurable function of $(Z,U)$ for some random variable $U$ such that $W\indep U\mid(F_1,F_2,Z)$. 
Then $F_2=\Law(W\mid F_1,F_2,Z_u)$, and hence $\cR_u(F_2)\le\cR_u(F_1)$. 

In particular:
\begin{enumerate}[label=(\roman*)]
\item\label{it:wu_coarser} the contract protects every user whose side information is contained in $Z$, i.e., $\sigma(Z_u)\subset\sigma(Z)$ (equivalently $Z_u=\psi(Z)$ for a measurable $\psi$), including users without side information;
\item\label{it:wu_C2} the contract without side information, $F_2=\Law(W\mid F_1,F_2)$, protects every user whose side information is uninformative given the forecasts, i.e., \cref{ass:C1} holds for $(F_1,F_2)$ with $Z_u$.
\end{enumerate}
\end{corollary}

\begin{proof}
Fix $B\in\cB_\cW$. By the conditional independence and \eqref{eq:contract}, $\P(W\in B\mid F_1,F_2,Z,U)=\P(W\in B\mid F_1,F_2,Z)=F_2(B)$. Since $\sigma(F_1,F_2,Z_u)\subset\sigma(F_1,F_2,Z,U)$ and $F_2(B)$ is $\sigma(F_1,F_2,Z_u)$-measurable, the tower property gives $\P(W\in B\mid F_1,F_2,Z_u)=F_2(B)$. This is \eqref{eq:contract} with $Z_u$ in place of $Z$, and \cref{thm:contract} applies to the user. Item \ref{it:wu_coarser} is the case of a constant $U$, and the equivalence is the Doob--Dynkin lemma. Item \ref{it:wu_C2} is the case of a constant $Z$ and $U=Z_u$. 
\end{proof}

\paragraph{The side information in the contract.}
The assumptions on $Z$ now only decide what the contract conditions on:
\begin{itemize}[nosep,leftmargin=15pt]
\item Under \cref{ass:C1} for $(F_1,F_2)$ (in particular under \ref{ass:C2}), the contract involves only the forecasts and the outcome (\cref{cor:which_users}\ref{it:wu_C2}), so the forecasting team can check it on its own, without knowing anything about its users.
This is an advantage over the conditions of \cref{sec:blackwell,sec:relax}.
Under \cref{ass:C1} for $F_1$ and $F_2$ separately, these simplify as well, since $\Gamma^Z_i=\Gamma_i$, but $Z$ does not disappear entirely: Blackwell dominance is still required given $Z$, $\E[\phi(\Gamma_1)\mid Z]\le\E[\phi(\Gamma_2)\mid Z]$, and the martingale condition still conditions on it, $\E[\Gamma_2(B)\mid F_1,Z]=\Gamma_1(B)$.
The team must therefore observe $Z$ to check these conditions, unless \cref{ass:C2} holds.
\item Otherwise, the equality $F_2=\Law(W\mid F_1,F_2)$ no longer implies \eqref{eq:contract}, and \cref{thm:contract} covers the users holding $Z$ only if the contract is stated with their side information. A team that wants this guarantee for them must therefore observe $Z$, and for several families of users with side information $Z^{(1)},Z^{(2)},\dots$ the contract should hold for each of them, a form of multicalibration. It is enough that it holds for their concatenation $Z=(Z^{(1)},Z^{(2)},\dots)$, which protects each family by \cref{cor:which_users}\ref{it:wu_coarser}.
\end{itemize}

\paragraph{In practice.}
The contract requires the new forecast to be the conditional law of the outcome given both forecasts and the users' side information (unless \cref{ass:C1} holds for $(F_1,F_2)$).
The stacked forecast of \cref{fig:intro}(c) is built this way, since it is fitted to predict the outcome from the old forecast and the new model together.

\paragraph{Relation to cross-calibration.}
Without side information (and for a real-valued outcome), our contract says that $F_2$ is \emph{cross-ideal} with respect to $(F_1,F_2)$, equivalently cross-calibrated with respect to a set of forecasts that contains itself \citep{strahl2017cross}.
In the framework of \citet{tsyplakov2015guidelines}, it is the \emph{conditional auto-calibration} of $F_2$ given $\sigma(F_1,Z)$.
Tests of cross-calibration exist, but they are designed for real-valued outcomes \citep{strahl2017cross}.
The next section gives tests for an arbitrary outcome space, with any strictly proper score whose differences are bounded and any learner, whose level holds in finite samples.
\Cref{sec:related} gives a detailed comparison.

\section{Testing the contract}\label{sec:testing}

We now assume that the forecasting team has i.i.d.\ samples $(F_{1,j},F_{2,j},Z_j,W_j)_{1\le j\le n}$ of the two forecasts, the side information and the outcome, collected on data not used to build $F_1$ and $F_2$, and asks whether the update satisfies the contract. These data are the team's own records of forecasts and outcomes, so the procedures below require no information from the users beyond their side information $Z$. Under \cref{ass:C1} for $(F_1,F_2)$, the contract does not involve $Z$ (\cref{cor:which_users}), and the team can take $Z$ constant. Here $Z$ gathers all the side information against which the team wants to protect its users. When several families of users hold side information $(Z^{(1)},Z^{(2)},\dots)$, $Z_j$ is the concatenation of their values for the $j$-th sample, and the contract given $Z$ implies the contract given each $Z^{(k)}$ (\cref{cor:which_users}). Two questions can be asked of these data, and they lead to two level-$\alpha$ tests with opposite null hypotheses (\cref{tab:tests}).
\begin{itemize}[nosep,leftmargin=15pt]
\item \emph{Rejecting an update} (\cref{sec:test_reject}). The null hypothesis is that the contract holds. A rejection shows that the update does not satisfy \cref{thm:contract}, and the fitted learner gives an estimate of a corrected forecast that is safe for every user (\cref{sec:test_correct}).
\item \emph{Certifying an update} (\cref{sec:certify}). The null hypothesis is that the update is harmful, for some user in a given class. A rejection certifies that no user of the class loses more than an explicit slack.
\end{itemize}
Both rely on the variational characterizations of the contract given in \cref{sec:test_ai}, and both hold for an arbitrary outcome space. The rejection test asks for a score with bounded differences, and the certificates for bounded test functions.

\begin{table}[ht]
\centering\small
\caption{The two tests of \cref{sec:testing}. In both, the level holds in finite samples for any learner or class, which only affects the power; for the certificate, the class also determines which users are covered.}
\label{tab:tests}
\begin{tabular}{@{}p{0.18\linewidth}p{0.36\linewidth}p{0.38\linewidth}@{}}
\toprule
& Rejecting (\cref{sec:test_reject}) & Certifying (\cref{sec:certify}) \\
\midrule
Null hypothesis & the contract holds & some user $u\in\cU$ has $\cR_u(F_2)>\cR_u(F_1) + \varepsilon$ \\
Outcome space & arbitrary; bounded score differences & arbitrary; bounded test functions \\
Use of the sample & fit on one part, evaluate on the other & maximize and evaluate on the same sample \\
Learner & any learner & a class $\cG$ fixed in advance \\
Rejection shows & the contract fails & $\cR_u(F_2)\le\cR_u(F_1)+\varepsilon$ for every $u\in\cU$ \\
Output & a corrected forecast (\cref{prop:pooled}) & a certified slack $\hat\varepsilon$ \\
\bottomrule
\end{tabular}
\end{table}

We write $V:=(F_1,F_2,Z)$, a random variable living in $\cV:=\cP(\cW)\times\cP(\cW)\times\cZ$, and $v=(f_1,f_2,z)$ for its realizations. For a bounded measurable $h\colon\cV\times\cW\to\R$, the \emph{pairing} of $h$ with the residual is
\[
\ell_h(v,w):=h(v,w)-\int_\cW h(v,w')\,f_2(\dd w'),
\]
a bounded measurable function of $(v,w)$. $\ell$ is linear in $h$, does not vary if a function of $v$ alone is added to $h$, and satisfies $|\ell_h|\le2\sup|h|$.
When $\cW$ is finite we identify forecasts with vectors of $\Delta\subset\R^\cW$, write $\delta_W\in\Delta$ for the vector with entry $1$ at $W$, and $\langle\cdot,\cdot\rangle$ for the inner product of $\R^\cW$.
A map $h\colon\cV\to\R^\cW$ is identified with $(v,w)\mapsto h(v)_w$, so that $\ell_h(v,w)=\langle h(v),\delta_w-f_2\rangle$.

\subsection{Variational characterization of the contract}\label{sec:test_ai}

The contract is a statement about a single conditional law, $\Law(W\mid V)$. It therefore has two variational forms. First, every bounded test function of $(V,W)$ centered under $F_2$ has mean zero. Second, it is optimal, for any strictly proper score, against every competitor built from $V$.

\begin{proposition}\label{prop:test_ai}
Let $\cW$ be arbitrary and $Z$ be any side information. The following are equivalent:
\begin{enumerate}[label=(\roman*)]
\item\label{it:ta_contract} the contract holds, $F_2=\Gamma^Z_{12}=\Law(W\mid F_1,F_2,Z)$;
\item\label{it:ta_orth} $\E\big[\ell_h(V,W)\big]=0$ for every bounded measurable $h\colon\cV\times\cW\to\R$;
\item\label{it:ta_score} for one, equivalently every, strictly proper scoring rule $S$ with $\E[H_S(\Gamma^Z_{12})]<\infty$,
\[
\E\big[S(F_2,W)\big]=\inf_g\E\big[S(g(V),W)\big],
\]
the infimum being over measurable maps $g\colon\cV\to\cP(\cW)$.
\end{enumerate}
Moreover, for every proper scoring rule $S$ with $\E[H_S(\Gamma^Z_{12})]<\infty$, the infimum in \ref{it:ta_score} is attained at $g^\star(V)=\Gamma^Z_{12}$ and
\begin{equation}\label{eq:gap}
\E\big[S(F_2,W)\big]-\min_g\E\big[S(g(V),W)\big]=\E\big[d_S(F_2,\Gamma^Z_{12})\big].
\end{equation}
\end{proposition}

\begin{proof}
By the Doob--Dynkin lemma, $\Gamma^Z_{12}=g^\star(V)$ for a measurable $g^\star\colon\cV\to\cP(\cW)$, and $F_2$ is itself a measurable function of $V$.
\ref{it:ta_contract}$\Rightarrow$\ref{it:ta_orth}: conditional Fubini applied to $h+\|h\|_\infty$ gives $\E[h(V,W)\mid V]=\int_\cW h(V,w)\,\Gamma^Z_{12}(\dd w)$, which is $\int_\cW h(V,w)\,F_2(\dd w)$ under the contract.
\ref{it:ta_orth}$\Rightarrow$\ref{it:ta_contract}: with $h(v,w)=\one_A(v)\one_B(w)$, \ref{it:ta_orth} reads $\E[\one_A(V)(\one_B(W)-F_2(B))]=0$ for every $A$, which, $F_2(B)$ being $\sigma(V)$-measurable, is $\P(W\in B\mid V)=F_2(B)$.
For \eqref{eq:gap}, let $g$ be measurable. Conditional Fubini gives $\E[S(g(V),W)\mid V]=\bS(g(V),\Gamma^Z_{12})$, hence $\E\big[S(g(V),W)\big]=\E\big[d_S(g(V),\Gamma^Z_{12})\big]+\E\big[H_S(\Gamma^Z_{12})\big]\;\ge\;\E\big[H_S(\Gamma^Z_{12})\big]=\E\big[S(g^\star(V),W)\big]$,
and taking $g(V)=F_2$ gives \eqref{eq:gap}. Then \ref{it:ta_contract} makes the right-hand side of \eqref{eq:gap} vanish for every proper $S$, and conversely if it vanishes for one strictly proper $S$, then $d_S(F_2,\Gamma^Z_{12})=0$ a.s., hence $F_2=\Gamma^Z_{12}$ a.s.
\end{proof}

The equivalence \ref{it:ta_contract}$\Leftrightarrow$\ref{it:ta_orth} is the moment characterization of conditional auto-calibration of \citet{tsyplakov2015guidelines}, stated here for a general outcome space.
That the pooled recalibration $\Gamma^Z_{12}$ minimizes the expected score among all forecasts $g(V)$ is the optimality of conditional laws among measurable forecasts \citep{tsyplakov2011comment}, and \ref{it:ta_score} with the gap identity \eqref{eq:gap} is the variational formulation of the calibration-refinement decomposition of \citet{berta2025rethinking}, applied to the information $V=(F_1,F_2,Z)$ rather than to $F_2$ alone.%

\paragraph{Why not test the martingale condition?}
The martingale condition, together with the calibration of $F_2$, also has two variational forms, with test functions or competitors that are additive in $F_1$ and $F_2$ (\cref{app:test_mart}). This characterization is tied to the Brier score, since it rests on the projection onto the linear space of additive functions, and it offers no correction when the test rejects. Indeed, the fitted additive combination need not be a probability vector and, even when it is, it is in general not calibrated or in a martingale relation with $F_1$. For these reasons, we test the contract directly.

\subsection{Rejecting an update}\label{sec:test_reject}

The two variational forms of \cref{prop:test_ai} suggest simple testing procedures. 
Following \citet{berta2026vece}, split the sample into two independent parts, of sizes $n-n'$ and $n'$. On the first part, either fit with any learner a forecast $\hat g(V)$ of~$W$ (for instance by minimizing the empirical score of $S$), or a bounded test function $\hat h\colon\cV\times\cW\to\R$ (for instance by maximizing the empirical correlation $\frac1{n-n'}\sum_j\ell_h(V_j,W_j)$ over a class of functions bounded by one).
On the second part, compute
\[
\hat\Delta_S:=\frac1{n'}\sum_{j}\Big(S(F_{2,j},W_j)-S\big(\hat g(V_j),W_j\big)\Big)
\qquad\text{or}\qquad
\hat C_{\hat h}:=\frac1{n'}\sum_{j} \ell_{\hat h}(V_j, W_j).
\]
Conditionally on the first part, both statistics are averages of $n'$ i.i.d.\ summands. We compare them with the thresholds of the following lemma, given by Hoeffding's inequality and by the empirical Bernstein inequality of \citet{maurer2009empirical}.
We defer the proofs of this subsection to \cref{app:proofs_testing}.

\begin{lemma}%
\label{lem:concentration}
Let $R\ge0$, $\alpha\in(0,1)$ and $m\ge2$, and define
\[
t^{\mathrm H}_\alpha(m):=R\sqrt{\frac{\log(1/\alpha)}{2m}},
\qquad
t^{\mathrm B}_\alpha(m,s^2):=\sqrt{\frac{2s^2\log(2/\alpha)}{m}}+\frac{7R\log(2/\alpha)}{3(m-1)}.
\]
Let $X_1,\dots,X_m$ be i.i.d.\ with values in an interval of length $R$, with sample mean $\bar X:=\frac1m\sum_jX_j$ and sample variance $\hat\sigma^2(X):=\frac1{m-1}\sum_j(X_j-\bar X)^2=\frac1{m(m-1)}\sum_{i<j}(X_i-X_j)^2$. Let $t_\alpha$ be either $t^{\mathrm H}_\alpha(m)$ or $t^{\mathrm B}_\alpha(m,s^2)$ for a random variable $s^2\ge\hat\sigma^2(X)$. Then each of the inequalities $\E[X_1]\ge\bar X-t_\alpha$ and $\E[X_1]\le\bar X+t_\alpha$ holds with probability at least $1-\alpha$.
\end{lemma}

Hoeffding threshold only uses the range $R$ of the summands, which can be much larger than their standard deviation. For example, when $F_1$, $F_2$ and $\hat g$ are close to each other (which is the case for an incremental update), the summands are small on most of the sample. The empirical Bernstein threshold replaces $R/2$ by the sample standard deviation in the leading term, at the price of $\log(2/\alpha)$ instead of $\log(1/\alpha)$, and the range only enters at order $1/m$. In the experiments of \cref{sec:experiments}, it requires $4$ to $10$ times fewer samples than Hoeffding threshold for the rejection test, and $30$ to $50$ times fewer for the certificates of \cref{sec:certify}.

We write $\hat\sigma^2_S$ and $\hat\sigma^2_{\hat h}$ for the sample variances of the summands of $\hat\Delta_S$ and $\hat C_{\hat h}$ on the second part.

\begin{proposition}
\label{prop:level_test}
Let $\alpha\in(0,1)$, $n'\ge2$, and let $t_\alpha$ be either $t^{\mathrm H}_\alpha(n')$ or $t^{\mathrm B}_\alpha(n',\hat\sigma^2)$, where $\hat\sigma^2$ is either $\hat\sigma^2_S$ or $\hat\sigma^2_{\hat h}$. %
\begin{enumerate}[label=(\roman*)]
\item\label{it:lt_score} If $S(F_2,W)-S(\hat g(V),W)$ takes values in an interval of length $R$, then, with probability at least $1-\alpha$,
\[
\E\big[d_S(F_2,\Gamma^Z_{12})\big]\ge\hat\Delta_S-t_\alpha .
\]
In particular,
the test that rejects the contract $F_2=\Gamma^Z_{12}$ when $\hat\Delta_S>t_\alpha$ has level at most $\alpha$.
\item\label{it:lt_orth} If $\ell_{\hat{h}}(V,W)$ takes values in an interval of length $R$, the test that rejects the contract $F_2=\Gamma^Z_{12}$ when $\hat C_{\hat h}>t_\alpha$ has level at most $\alpha$.
\end{enumerate}
\end{proposition}

For \ref{it:lt_score}, we get for instance $R=2$ for the Brier score on a finite $\cW$. The logarithmic score works only when the forecasts give probability at least $c>0$ to every outcome, with $R=2\log(1/c)$.
For \ref{it:lt_orth}, $R=4\|\hat h\|_\infty$ works.

A rejection signifies that the contract is not satisfied, so the suggested update $F_2$ should not be deployed (\Cref{sec:test_correct} shows how to correct it). A non-rejection, on the other hand, does not certify that the update is safe.
The test is likely to reject only if the fitted $\hat g$ improves on $F_2$, i.e., approximates $\Gamma^Z_{12}$ better than $F_2$ does (by a margin of order $t_\alpha$). Its power therefore depends on the class of functions in which the learner searches. A small class could miss the violations of the contract, while a large class could overfit the first part of the sample and fail to beat $F_2$ on the second part.

If the learner is consistent for $\Gamma^Z_{12}$, the power against any fixed violation $t$ tends to one when $n,n-n'\to\infty$. However, for a fixed sample size, a value of $\hat\Delta_S$ close to zero may only mean that the learner is too weak to detect the violation.

The same holds for \ref{it:lt_orth}, where $\hat h$ only needs to find a direction in which $\Gamma^Z_{12}$ and $F_2$ differ (for finite $\cW$, the sign of $\Gamma^Z_{12}-F_2$), not $\Gamma^Z_{12}$ itself, which makes it easier to fit.
The price is that, unlike the score-based test, it does not produce a corrected forecast.

\subsection{Correcting a rejected update}\label{sec:test_correct}

The minimizer $g^\star$ in \eqref{eq:gap} is useful beyond the test. It is itself a forecast, and it satisfies the contract with respect to both $F_1$ and $F_2$.

\begin{proposition}[The pooled recalibration is a safe update]\label{prop:pooled}
Let $F_3:=\Gamma^Z_{12}=\Law(W\mid F_1,F_2,Z)$. Then
\[
F_3=\Law(W\mid F_1,F_3,Z)\qquad\text{and}\qquad F_3=\Law(W\mid F_2,F_3,Z).
\]
Consequently, $\cR(F_3)\le\min\{\cR(F_1),\cR(F_2)\}$ for every downstream problem whose side information is contained in $Z$, in the sense of \cref{cor:which_users}.
\end{proposition}

\begin{proof}
Let $i\in\{1,2\}$. Since $F_3$ is a function of $V$, $\sigma(F_i,F_3,Z)\subset\sigma(V)$, and $F_3$ is $\sigma(F_i,F_3,Z)$-measurable. By the tower property, $\P(W\in B\mid F_i,F_3,Z)=\E[F_3(B)\mid F_i,F_3,Z]=F_3(B)$. Since $F_3$ is a function of $(F_1,F_2,Z)$, the triple $(F_1,F_2,F_3)$ is jointly non-performative under \cref{ass:NP} for $(F_1,F_2)$, and \cref{thm:contract,cor:which_users} apply to the pairs $(F_1,F_3)$ and $(F_2,F_3)$.
\end{proof}

When the test of \cref{prop:level_test} rejects, the fitted $\hat g(F_1,F_2,Z)$ is still an estimate of a forecast that improves on both models for every user. This is the forecast $F_3$ of \cref{fig:intro}. It removes the harm caused by the switch to ICON, and it serves every user better than ECMWF does. We note three caveats.
\emph{(i)} A finite-sample $\hat g$ is neither exactly $\Gamma^Z_{12}$ nor exactly calibrated. It should be fitted on data not used to fit $F_2$, and recalibrated.
\emph{(ii)} Operationally, the old model must keep running as it is an input of the new forecast.
\emph{(iii)} Unless \cref{ass:C1} holds for $(F_1,F_2)$, the corrected forecast depends on the users' $Z$, which the forecaster must then observe. 

Since the contract is only sufficient, the test can reject even if the update satisfies the martingale condition or Blackwell dominance. But even if such a rejection occurs, the pooled forecast $F_3$ is still better for every user.

\paragraph{Choosing the learner.}
Any learner can be used to fit $\hat g$ (or $\hat h$). The level of \cref{prop:level_test} holds for any function fitted on the first part.
Overfitting therefore cannot invalidate the test, but it can cost power, as discussed above.
The learner should be regularized, and any tuning (e.g., by cross-validation) should be done within the first part of the sample, so that the second part stays independent of the fitted learner.

Ideally, we would have access to a small family that (nearly) contains $\Gamma^Z_{12}$, thus giving both power and a good corrected forecast.
For finite $\cW$, a convenient choice, and the one used in \cref{sec:experiments}, is the generalized logarithmic pool
\[
g_\theta(f_1,f_2)_w\propto\exp\big(a\log f_{1,w}+b\log f_{2,w}+c_w\big),\qquad\theta=(a,b,c)\in\R^{2+|\cW|},
\]
fitted by maximum likelihood. For binary outcomes it corresponds to the logistic stacking $g_\theta(f_1,f_2)=\sigma(a\,\mathrm{logit}\,f_1+b\,\mathrm{logit}\,f_2+c)$ with $3$ parameters $a,b,c$. When $F_1$ and $F_2$ are posteriors given signals that are conditionally independent given $W$, as for two models built independently, $\log\Gamma_{12}=\log F_1+\log F_2-\log\Law(W)$ up to a normalizing constant so the pool contains $\Gamma_{12}$ ($a=b=1$). This is not the situation of an update that adds information, but the pool contains~$\Gamma_{12}$ in that case too (under the contract $\Gamma_{12}=F_2$ so $a,c=0$ and $b=1$ works).

Since any fitted learner gives a lower bound, richer learners such as neural networks are also natural choices for the rejection test. However, they cannot be used directly to certify an update (see discussion at the end of \cref{sec:test_classes}).

\paragraph{From rejecting to certifying.}
Without assumptions on $\Gamma^Z_{12}$, the rejection test cannot conclude that an update is safe, as the violation could happen along a direction that the learner does not explore. 
Certifying an update therefore requires restricting the class of test functions, and accepting to only certify an approximate contract for the users whose problems are described by that class.

\subsection{Certifying an update for a class of users}\label{sec:certify}

We now show that a test over a \emph{restricted} class of functions controls the risk of every user whose problem is described by that class.
An upper bound on the calibration error restricted to this class gives an approximate contract, and such a bound can be obtained from samples.
In this subsection and the next, all that is required is that the test functions below be bounded (e.g., under compactness). 
We consider a family $\cU$ of users and a random variable $Z$ living in a Polish space $\cZ$ that contains the side information of all of them, i.e., for every $u\in\cU$, $Z_u=\psi_u(Z)$ for a measurable map $\psi_u\colon\cZ\to\cZ_u$ (e.g., $Z=(Z_u)_{u\in\cU}$ with $\psi_u$ the coordinate projection). 
We write $\cR_u$ for the risk of user $u$ and, with a slight abuse of notation, $S_{u,z}:=S_{u,\psi_u(z)}$, $z\in\cZ$, for her induced scores.
We assume that these scores take values in $[0,L_{\max}]$, as is the case when $L_u$ does.
The proofs of this subsection are in \cref{app:proofs_testing}.

\begin{definition}
\label{def:restricted}
The \emph{test function} $\varphi_u\colon\cV\times\cW\to[-L_{\max},L_{\max}]$ of user $u\in\cU$ is
\[
\varphi_u(v,w):=S_{u,z}(f_2,w)-S_{u,z}(f_1,w),\qquad v=(f_1,f_2,z),
\]
the difference of the losses she would incur by trusting $f_2$ rather than $f_1$. We write $\Phi_\cU:=\{\varphi_u:u\in\cU\}$. For a class $\cG$ of bounded measurable maps $h\colon\cV\times\cW\to\R$, the \emph{$\cG$-calibration error} of $F_2$ given $F_1$ is
\[
\CE_\cG(F_2\mid F_1):=\sup_{h\in\cG}\E\big[\ell_h(V,W)\big].
\]
\end{definition}

By \cref{prop:test_ai}\ref{it:ta_orth}, the contract holds if and only if $\E[\ell_h(V,W)]=0$ for every bounded measurable~$h$, and in that case $\CE_\cG(F_2\mid F_1)=0$ for every class $\cG$.

\begin{proposition}
\label{prop:restricted}
Let $\cG\supseteq\Phi_\cU$.
\begin{enumerate}[label=(\roman*)]
\item\label{it:r_id} For every $u\in\cU$,
\begin{equation}\label{eq:restricted-identity}
\cR_u(F_2)-\cR_u(F_1)=\E\big[\ell_{\varphi_u}(V,W)\big]-\E\big[d_{S_{u,Z}}(F_1,F_2)\big].
\end{equation}
\item\label{it:r_bound} Consequently, for every $u\in\cU$,
\[
\cR_u(F_2)\le\cR_u(F_1)+\CE_\cG(F_2\mid F_1)-\E\big[d_{S_{u,Z}}(F_1,F_2)\big]\le\cR_u(F_1)+\CE_\cG(F_2\mid F_1).
\]
In particular, if $\CE_\cG(F_2\mid F_1)\le\varepsilon$, then $\cR_u(F_2)\le\cR_u(F_1)+\varepsilon$ for every $u\in\cU$.
\item\label{it:r_C2} If moreover \cref{ass:C2} holds for $(F_1,F_2)$, then \ref{it:r_id} and \ref{it:r_bound} hold with $S_{u,Z}$ replaced by $\Sbar_u$, and $\cG$ may be taken to be a class of maps that do not depend on $z$.
\end{enumerate}
\end{proposition}

Note that \cref{prop:restricted} does not assume $F_2$ to be calibrated. In fact, the restricted calibration error measures both the calibration of $F_2$ and the absence of forgetting, along the directions that matter to the users in~$\cU$. 
If $\cG$ is the class of all bounded maps, $\CE_\cG(F_2\mid F_1)=0$ is exactly the contract (\cref{prop:test_ai}), and \ref{it:r_bound} gives back \cref{thm:contract} for users with bounded scores.

\paragraph{Finite-sample certification.}
\Cref{prop:restricted} bounds the risk of the users by the population quantity $\CE_\cG(F_2\mid F_1)$. We now show that its plug-in estimate gives an upper confidence bound, so that an update can be certified from data. Let $(V_j,W_j)_{1\le j\le n}$, with $V_j=(F_{1,j},F_{2,j},Z_j)$, be i.i.d.\ copies of $(V,W)$, collected on data not used to build $F_1$ and $F_2$, and define
\[
\widehat{\CE}_\cG:=\sup_{h\in\cG}\frac1n\sum_{j=1}^n\ell_h(V_j,W_j),
\]
which we assume measurable (e.g., for a countable class, or the classes discussed below). Computing it requires the integrals $\int_\cW h(V_j,w)\,F_{2,j}(\dd w)$, which are explicit for the classes below when the forecasts are given by event probabilities, by parametric families with closed-form moments, or by ensembles. For $n\ge2$, let
\[
\bar\sigma^2_\cG:=\frac1{n-1}\sup_{h\in\cG}\sum_{j=1}^n\ell_h(V_j,W_j)^2 ,
\]
which we also assume measurable.

\begin{proposition}
\label{prop:certify}
Let $\alpha\in(0,1)$ and $n\ge2$, assume that, for every $h\in\cG$, $\ell_h(V,W)$ takes values in an interval of length $R$ (e.g., $R=4\sup_{h\in\cG}\|h\|_\infty$), and let $t_\alpha$ be either $t^{\mathrm H}_\alpha(n)$ or $t^{\mathrm B}_\alpha(n,s^2)$ for a measurable $s^2\ge\bar\sigma^2_\cG$ (e.g., $s^2=\bar\sigma^2_\cG$).
\begin{enumerate}[label=(\roman*)]
\item\label{it:c_bound} With probability at least $1-\alpha$,
\[
\CE_\cG(F_2\mid F_1)\le\widehat{\CE}_\cG+t_\alpha .
\]
On this event, and under the assumption that $\cG\supseteq\Phi_\cU$, we have $\cR_u(F_2)\le\cR_u(F_1)+\widehat{\CE}_\cG+t_\alpha$ simultaneously for every $u\in\cU$.
\item\label{it:c_test} Let $\varepsilon\ge0$, and consider the null hypothesis that the update is harmful, $H_0^\varepsilon\colon\CE_\cG(F_2\mid F_1)>\varepsilon$. 
The test that rejects $H_0^\varepsilon$ when $\widehat{\CE}_\cG+t_\alpha \le \varepsilon$ has level at most $\alpha$, and, under the assumption that $\cG\supseteq\Phi_\cU$, its rejection certifies that $\cR_u(F_2)\le\cR_u(F_1)+\varepsilon$ for every $u\in\cU$.
\end{enumerate}
\end{proposition}

In \ref{it:c_test}, we start by assuming the update is harmful, and only conclude it is safe if the data clearly shows otherwise. Since \ref{it:c_bound} rests on a single event, the tests of \ref{it:c_test} with a given $t_\alpha$ are valid for all $\varepsilon$ simultaneously, so one can report $\hat\varepsilon:=\widehat{\CE}_\cG+t_\alpha$, the smallest certified $\varepsilon$, without any correction for multiple testing. 
Only an approximate contract can be certified, for example, if $0\in\cG$ then $\widehat{\CE}_\cG\ge0$ and $H_0^\varepsilon$ is never rejected for $\varepsilon<t_\alpha$, where $t_\alpha \ge 7R\log(2/\alpha)/(3(n-1))$ for the empirical Bernstein threshold. In \cref{fig:exp_real}, the dashed lines are such certificates for the three updates of \cref{fig:intro}.

\paragraph{Practical requirements.}
Three requirements ensure that the certificate is valid. (a) $\widehat{\CE}_\cG$ must be the exact supremum, or an upper bound on it, and likewise for $\bar\sigma^2_\cG$ in the empirical Bernstein bound. Thus, an optimizer that stops at a local maximum returns a smaller value, and the proof fails. (b) The sample must be independent of the data used to build $F_1$ and $F_2$, so that the summands are i.i.d. 
(c) The class must be chosen before seeing the samples.
If it is picked among several candidate classes, $\alpha$ must be divided by the number of candidates.
The class also determines the power. A richer class mostly affects the estimate itself rather than the threshold $t_\alpha$. Indeed, the empirical supremum overestimates $\CE_\cG$ on average, by at most $2\,\mathfrak R_n$, where $\mathfrak R_n$ is the Rademacher complexity of $\{\ell_h:h\in\cG\}$ \citep{bartlett2002rademacher}. In the extreme case where $\cG$ contains all bounded maps, $\widehat{\CE}_\cG$ only fits the noise of the samples, and the certificate is valid but useless. The class should therefore be as small as possible while still containing the test functions of the users to protect.

\subsection{Choosing the test class}\label{sec:test_classes}

\Cref{prop:certify} holds for any class $\cG$. This subsection gives classes that can be used in practice.
Three properties matter. First, $\widehat{\CE}_\cG$ must be computable exactly, or bounded from above (requirement (a)). Second, the class must be small enough for $\widehat{\CE}_\cG$ not to fit the noise of the sample. And third, it must describe the test functions $\varphi_u$ of the users to protect. The last property is the hardest to obtain, because test functions are not smooth in general. For a user with finitely many actions, $f\mapsto S_{u,z}(f,w)$ is piecewise constant on the convex cells of $\cP(\cW)$ where her Bayes action is constant, so $\varphi_u$ jumps when $F_1$ or $F_2$ crosses the boundary of a cell.

The class need not contain $\varphi_u$ itself. Only the pairing of $\varphi_u$ with the residual $\delta_W-F_2$ is relevant in the bound of \cref{prop:restricted}, and it is enough to ask for this pairing to be a multiple of a combination of elements of~$\cG$. The multiple, $\lambda_u$ below, then scales the certified slack of the user.
The proofs of this subsection are given in \cref{app:classes}.

\begin{corollary}[Certifying users through a class]\label{cor:cover}
Let $\cG$, $R$ and $t_\alpha$ be as in \cref{prop:certify}. We say that $\cG$ \emph{covers} a user $u\in\cU$ with constant $\lambda_u\ge0$ if there exist $h_1,\dots,h_J\in\cG$ and weights $\pi_1,\dots,\pi_J\ge0$ summing to one such that
\begin{equation}\label{eq:cover}
\ell_{\varphi_u}(v,w)=\lambda_u\sum_{k=1}^J\pi_k\,\ell_{h_k}(v,w)\qquad\text{for all }v\in\cV\text{ and }w\in\cW.
\end{equation}
Then, with probability at least $1-\alpha$, simultaneously for every user $u\in\cU$ covered by $\cG$,
\[
\cR_u(F_2)\le\cR_u(F_1)+\lambda_u\big(\widehat{\CE}_\cG+t_\alpha\big).
\]
If \cref{ass:C2} holds for $(F_1,F_2)$, the same holds when \eqref{eq:cover} holds with $\varphi_u$ replaced by $\bar\varphi_u(v,w):=\Sbar_u(f_2,w)-\Sbar_u(f_1,w)$ and with maps $h_k$ that do not depend on $z$.
\end{corollary}

The proof uses \cref{prop:restricted}\ref{it:r_id}, by which the harm of a covered user is at most $\lambda_u\CE_\cG(F_2\mid F_1)$, and \cref{prop:certify}\ref{it:c_bound} to bound $\CE_\cG(F_2\mid F_1)$ for all users at once.
For each class below, we give the users it covers, their constants $\lambda_u$, and how to compute $\widehat{\CE}_\cG$ and $\bar\sigma^2_\cG$ (or an upper bound on it). This is all that is needed to compute the certified slack $\hat\varepsilon=\widehat{\CE}_\cG+t_\alpha$.

\paragraph{Finite classes.}
If $\cG$ is finite, $\widehat{\CE}_\cG$ and $\bar\sigma^2_\cG$ are maxima over $|\cG|$ functions, and the maximal inequality for sub-Gaussian variables bounds the overestimation by $R\sqrt{\log|\cG|/(2n)}$.
When the users are known and finitely many, one can take $\cG=\Phi_\cU$, which is finite and covers every $u\in\cU$ with $\lambda_u=1$.
In that case, \cref{prop:certify} also bounds the risk differences $\cR_u(F_2)-\cR_u(F_1)$ directly, without going through the calibration error.

\paragraph{Thresholds.}
Many users only care about one event $E\subset\cW$, such as a cold spell or rain, and choose among finitely many actions. Such a user compares the forecast probability $f(E)$ with a few thresholds, and changes action when it crosses one of them. Her test function is then a combination of the jumps $\one\{f_1(E)>t\}-\one\{f_2(E)>t\}$, and a single class of thresholds is enough to cover all such users.

\begin{corollary}[Threshold class]\label{cor:thresholds}
Let $E\subset\cW$ be a Borel set with $\emptyset\ne E\ne\cW$, let $\one_E$ be its indicator function, and let $\cG_E:=\{h_t:t\in[0,1]\}$, with $h_t(v,w):=\big(\one\{f_1(E)>t\}-\one\{f_2(E)>t\}\big)\one_E(w)$. On the sample $(V_j,W_j)_{j\le n}$ of \cref{prop:certify}, with $V_j=(F_{1,j},F_{2,j},Z_j)$, write $P_{1,j}:=F_{1,j}(E)$ and $P_{2,j}:=F_{2,j}(E)$ for the probabilities of $E$ under the old and the new forecast.
\begin{enumerate}[label=(\roman*)]
\item\label{it:th_users} Let $u\in\cU$ be a user whose induced score does not depend on $z$ and is of the form
\[
S_u(f,w)=c_k\big(\one\{w\in E\}\big)\qquad\text{if }t_k<f(E)\le t_{k+1},\qquad k=0,\dots,m,
\]
for some thresholds $0\le t_1<\dots<t_m<1$, with $t_0:=-\infty$ and $t_{m+1}:=+\infty$, and some $c_0,\dots,c_m\colon\{0,1\}\to[0,L_{\max}]$. Then $\cG_E$ covers $u$ with constant
\[
\lambda_u:=\big(c_0(1)-c_0(0)\big)-\big(c_m(1)-c_m(0)\big)\in[0,2L_{\max}].
\]
\item\label{it:th_comp} For $h\in\cG_E$, $\ell_h(V,W)$ takes values in $[-1,1]$, so that $R=2$, and
\begin{gather*}
\widehat{\CE}_{\cG_E}=\max_t\hat D(t),\\
\bar\sigma^2_{\cG_E}=\frac1{n-1}\max_t\sum_{j=1}^n\one\big\{\min(P_{1,j},P_{2,j})\le t<\max(P_{1,j},P_{2,j})\big\}\big(\one\{W_j\in E\}-P_{2,j}\big)^2,
\end{gather*}
where $\hat D(t):=\frac1n\sum_{j=1}^n\big(\one\{P_{1,j}>t\}-\one\{P_{2,j}>t\}\big)\big(\one\{W_j\in E\}-P_{2,j}\big)$ and both maxima are over the finite set $\{0\}\cup\{P_{i,j}:i\in\{1,2\},\,j\le n\}$.
\end{enumerate}
\end{corollary}

Both maxima are obtained by sorting the $2n$ values $P_{1,j},P_{2,j}$, which takes $O(n\log n)$ operations.
On the sample, $\cG_E$ takes at most $2n+1$ distinct values, so Massart's lemma \citep{massart2000some} bounds the overestimation by $O(\sqrt{\log n/n})$.
Note that the forecasts only enter through the probabilities $F_{i,j}(E)$, so the threshold class can therefore be used directly with a continuous outcome, without binning (e.g., with the event $\{T<0\}$ for a continuous temperature).

The simplest users covered by \ref{it:th_users} are the cost--loss users, who have two actions.
They can either protect themselves at a cost $C$, or lose $L$ if $E$ occurs while they are not protected. They protect when $f(E)>C/L$, so $c_0(w)=Lw$, $c_1\equiv C$, and $\lambda_u=L$.
The peaker operator of \cref{sec:exp_setting} is exactly a cost--loss user with $E=\{T<0\}$, and so are the users of \cref{fig:intro}, with $E$ the event that it rains (\cref{sec:exp_real}). 
When the outcome is binary, we take $E=\{1\}$, and \ref{it:th_users} then covers every user with finitely many actions whose score does not depend on $z$.%
A single certificate therefore covers all these users at once, each with her own factor $\lambda_u$.

\paragraph{Linear classes.}
Suppose now that the test functions of the users are linear in some known features $\psi_1,\dots,\psi_d$ of $(v,w)$.
A norm ball of the corresponding linear class then covers these users, each with a constant equal to the norm of her coefficients, and its empirical supremum has a closed form.

\begin{corollary}[Linear classes]\label{cor:linear}
Let $\psi_1,\dots,\psi_d\colon\cV\times\cW\to\R$ be bounded and measurable, let $\|\cdot\|$ be a norm on $\R^d$ with dual norm $\|\cdot\|_*$, and let $\cG:=\{h_\theta:=\sum_{k=1}^d\theta_k\psi_k:\|\theta\|\le1\}$. Write $x(v,w):=(\ell_{\psi_k}(v,w))_{k\le d}$ and $x_j:=x(V_j,W_j)$, and assume that $\|x(v,w)\|_*\le R/2$ for all $(v,w)$.
\begin{enumerate}[label=(\roman*)]
\item\label{it:lin_users} Every user $u\in\cU$ such that $\ell_{\varphi_u}(v,w)=\langle\theta_u,x(v,w)\rangle$ for all $(v,w)$, for some $\theta_u\in\R^d$, is covered by $\cG$ with constant $\lambda_u=\|\theta_u\|$.
\item\label{it:lin_comp} $\widehat{\CE}_\cG=\big\|\frac1n\sum_jx_j\big\|_*$, and $\bar\sigma^2_\cG\le\rho^2\lambda_{\max}\big(\frac1{n-1}\sum_jx_jx_j^\top\big)$, where $\rho:=\sup_{\|\theta\|\le1}\|\theta\|_2$.
\end{enumerate}
\end{corollary}

As an example, take a finite $\cW$ and the features of the logarithmic pool of \cref{sec:test_correct}, that is, $(v,w)\mapsto\log f_1(w)$, $(v,w)\mapsto\log f_2(w)$ and the indicators of the outcomes.
They form a linear class, and \cref{cor:linear} applies to it once the probabilities are clipped away from $0$ (so that $R$ is finite).

An important application is a user who predicts a real target with the squared loss.
Her action only depends on the forecast through the conditional mean of her target, $\mu_z(w):=\int_\cY y\,K_u(\dd y\mid w,z)$.
Assume that this mean is linear in known features $\chi(w)\in\R^q$ of the outcome, i.e., $\mu_z=a_z^\top\chi+b_z$, and write $\bar\chi(f):=\int_\cW\chi\,\dd f$ for the mean of the features under a forecast $f$.
Then the pairing of her test function with the residual is bilinear in the change of the feature means, $\bar\chi(f_2)-\bar\chi(f_1)$, and in the feature residual, $\chi(w)-\bar\chi(f_2)$.
As a consequence, a linear class built on $\chi$ covers all such users, each with constant $\lambda_u=2\,\E[\|a_Z\|_2^2]$ (this requires that $a_z$ does not depend on $z$, or that \cref{ass:C2} holds for $(F_1,F_2)$).
The empirical supremum of this class is the operator norm of a $q\times q$ matrix, and we refer to \cref{prop:squared} in \cref{app:proof_squared} for the precise statement.
For a finite $\cW$, the indicator features $\chi(w)=\delta_w$ cover every such user.
For instance, the day of the week only shifts the mean $\mu_z$ of the load forecaster of \cref{sec:exp_setting} by a constant, and we get $\lambda_u=2\min_c\|\mu-c\one\|_2^2$ for her.
For a continuous range of temperatures, the two features $(\theta_h-w)_+$ and $(w-\theta_c)_+$ of \eqref{eq:exp_mech} are enough, with $\lambda_u=2(a_h^2+a_c^2)$.

\paragraph{Reproducing kernel Hilbert spaces.}
Kernels give non-parametric classes for which the empirical supremum is still explicit.
In this case, the norm of the class measures how smooth the covered test functions are.

\begin{corollary}
\label{cor:rkhs}
Let $\cH$ be a separable reproducing kernel Hilbert space of measurable functions on $\cV\times\cW$, with measurable kernel $k$, i.e., $k_x:=k(x,\cdot)\in\cH$ and $h(x)=\langle h,k_x\rangle_\cH$ for all $h\in\cH$ and $x\in\cV\times\cW$, and with $\kappa^2:=\sup_xk(x,x)<\infty$. Let $\cG$ be the unit ball of $\cH$. For $x=(v,w)$ and $x'=(v',w')$ in $\cV\times\cW$, with second forecasts $f_2$ and $f_2'$, define the \emph{residual kernel}
\[
k^r(x,x'):=\int_\cW\!\int_\cW k\big((v,s),(v',s')\big)\,(\delta_w-f_2)(\dd s)\,(\delta_{w'}-f_2')(\dd s'),
\]
and write $G_{ij}:=k^r\big((V_i,W_i),(V_j,W_j)\big)$.
\begin{enumerate}[label=(\roman*)]
\item\label{it:rk_users} Every user $u\in\cU$ for which some $h_u\in\cH$ is such that $h_u(v,w)-\varphi_u(v,w)$ does not depend on $w$ is covered by $\cG$ with constant $\lambda_u=\|h_u\|_\cH$.
\item\label{it:rk_comp} $R=4\kappa$, and
\[
\widehat{\CE}_\cG^2=\frac1{n^2}\sum_{i,j=1}^nG_{ij},
\qquad
\bar\sigma^2_\cG=\frac{\lambda_{\max}(G)}{n-1}\le\frac{\|G\|_F}{n-1}.
\]
\end{enumerate}
\end{corollary}

Additionally, when $\cW$ and $\cZ$ are compact, we also have that universal kernels cover every user whose test function is continuous, up to an arbitrarily small uniform error.

\begin{proposition}[Universal kernels]\label{prop:rkhs_univ}
In the setting of \cref{cor:rkhs}, assume moreover that $\cW$ and $\cZ$ are compact, that $k$ is continuous and that $\cH$ is dense in the space $C(\cV\times\cW)$ of continuous functions on the compact space $\cV\times\cW$, for the supremum norm. Then $\cG$ covers, up to an arbitrarily small uniform error, every user $u\in\cU$ whose test function $\varphi_u$ is continuous: for every $\eta>0$,
\[
\lambda_u(\eta):=\inf\Big\{\|h\|_\cH:h\in\cH,\ \sup_{(v,w)\in\cV\times\cW}|h(v,w)-\varphi_u(v,w)|\le\eta\Big\}<\infty,
\]
and, under the assumptions of \cref{cor:cover}, with probability at least $1-\alpha$, simultaneously for every such user,
\[
\cR_u(F_2)\le\cR_u(F_1)+\inf_{\eta>0}\Big(\lambda_u(\eta)\big(\widehat{\CE}_\cG+t_\alpha\big)+2\eta\Big).
\]
\end{proposition}

The empirical supremum $\widehat{\CE}_\cG$ can be computed exactly in $O(n^2)$ operations, once the integrals of $k$ against the forecasts that appear in $k^r$ are available.
These integrals are explicit in many cases, e.g., for a Gaussian kernel in $w$ with Gaussian or ensemble forecasts.
For a finite $\cW$, a kernel on $\cV\times\cW$ is the same as a matrix-valued kernel $k(v,v')\in\R^{\cW\times\cW}$ on $\cV$, and we get $G_{ij}=r_i^\top k(V_i,V_j)\,r_j$ with $r_j:=\delta_{W_j}-F_{2,j}$.

This class is closely related to kernel calibration errors.
When the kernel only depends on $(f_2,w)$, $\widehat{\CE}_\cG^2$ is the plug-in estimator of the squared kernel calibration error (SKCE).
The SKCE was introduced by \citet{widmann2019calibration} for a finite $\cW$ with matrix-valued kernels, and extended by \citet{widmann2021calibration} to general outcome spaces, with real-valued kernels on pairs of a forecast and an outcome as we use here.
The difference is that our kernel also depends on $f_1$ and $z$.
These works also propose unbiased estimators, designed for testing, which remove the diagonal terms $G_{ii}$.
However, these estimators are not the empirical supremum, so \cref{prop:certify} does not apply to them.

By \cref{prop:rkhs_univ}, a universal kernel covers every user with a continuous test function.
The price to pay is the constant $\lambda_u(\eta)$, which grows as the uniform error $\eta$ decreases.
This is where the compactness of $\cW$ is used (it makes $\cP(\cW)$, and hence $\cV\times\cW$, compact).
Universal kernels exist on every compact metric space, where universality is closely related to the strict properness of the associated kernel score \citep{steinwart2021strictly}.
However, users with finitely many actions have discontinuous test functions, so they are not covered in this way.

More generally, the choice of the kernel decides which users are covered.
Take for instance a finite $\cW$ and the Gaussian kernel $k(v,v')=\exp(-\|v-v'\|^2/(2\varsigma^2))I$ with bandwidth $\varsigma>0$, for which $\kappa=1$.
The corresponding class only contains smooth test functions.
It is therefore well suited to users with smooth decision rules (e.g., continuous actions with strictly convex losses), but not to users with finitely many actions.
As another example, still for a finite $\cW$, the linear kernel $k(v,v')=\langle f_2-f_1,f_2'-f_1'\rangle I$ gives back the class of \cref{prop:squared} with $\chi(w)=\delta_w$, with the Frobenius norm in place of the nuclear norm.

\paragraph{Neural networks.}
For a class of neural networks, $\widehat{\CE}_\cG$ has to be computed by gradient methods.
These methods only return a local optimum, which is a lower bound on $\widehat{\CE}_\cG$.
Requirement (a) of \cref{sec:certify} therefore fails, and \cref{prop:certify} does not apply.
In addition, such a rich class is likely to inflate the estimate, by the Rademacher bound of \cref{sec:certify}.
Neural networks can still be useful in an indirect way.
One can use them to learn features $\psi_k$ on a separate part of the data, and then certify the linear class built on these fixed features with \cref{cor:linear}.

\paragraph{From users to classes: an open problem.}
All the classes above are chosen from what we know about the users.
We use thresholds for users with finitely many actions and a binary outcome, a linear class for squared-loss users, and a smooth kernel for users with smooth decision rules.
In general, we do not know how the regularity of a user's problem (i.e., of her loss $L$ and of her mechanism $K$) translates into the regularity of her test function $\varphi_u$, and hence into a class in which the norm $\|\varphi_u\|$ is explicit and small.
For instance, the pinball loss with a Gaussian mechanism $K$ gives a smooth test function, but we do not know of any RKHS in which its norm is explicit (\cref{sec:exp_setting}).
Relating the regularity of $(L,K)$ to the choice of $\cG$ (and in particular to the choice of the kernel), so that a certificate can be designed for a given family of users, is an interesting direction for future research.

\section{Experiments}\label{sec:experiments}

We now illustrate the tests of \cref{sec:testing} on two problems.
The first one is semi-synthetic (\cref{sec:exp_setting,sec:exp_reject,sec:exp_certify}).
A team forecasts the daily temperature, and its forecasts are used by actors of the electricity system, where consumption depends on the temperature through heating and cooling.
Since we generate the data ourselves, we know the pooled recalibration $\Gamma_{12}$ and the risk of every user, so we can compare the conclusions of the tests with the truth.
The second problem uses real forecasts of the probability of rain from three weather models, taken as they are issued (\cref{sec:exp_real}).
This is the example of \cref{fig:intro}, where the users are all those who must decide whether to protect against rain.
We do not aim at comparing forecasting systems.
Our goal is to show on concrete problems what the contract and its tests detect, what they certify, and where they are conservative.
Every test is run with the two thresholds of \cref{lem:concentration} (Hoeffding and empirical Bernstein).
We refer to \cref{app:exp} for the implementation details and for the numerical values behind the figures.

\subsection{Semi-synthetic setting}\label{sec:exp_setting}

The outcome $W$ is the daily mean temperature, which we discretize into $16$ bins of width $2^\circ$C: $(-\infty,-2)$, $[-2,0)$, $\dots$, $[24,26)$, $[26,\infty)$.
We write $t_w$ for the center of bin $w$.
The outcome space is therefore finite.

\paragraph{The downstream users.}
In France, electricity consumption depends on the temperature, mostly through heating and to a lesser extent through air conditioning.
We model this dependence with the mechanism
\begin{equation}\label{eq:exp_mech}
Y=b_Z+a_h(\theta_h-t_W)_++a_c(t_W-\theta_c)_++\varepsilon,\qquad\varepsilon\sim\mathcal N(0,\sigma^2),
\end{equation}
where $Y$ is the national daily mean consumption (in GW) and $Z$ indicates whether the day is a weekday or falls on a weekend.
We fitted this model on the French consumption of 2015--2024 \citep{rte2025odre}.
Consumption increases by $a_h=2.26$\,GW for every degree below $\theta_h=15.5^\circ$C and by $a_c=0.43$\,GW for every degree above $\theta_c=20.5^\circ$C, and the residual noise is $\sigma=3.2$\,GW.
The day of the week does not depend on the weather or on the forecasts, so \cref{ass:C2} holds for $(F_1,F_2)$.
Moreover, it only shifts the consumption by a constant, which cancels from the induced scores.
The contract to check is therefore $F_2=\Gamma_{12}=\Law(W\mid F_1,F_2)$ (\cref{lem:single}).

We consider three users.
\begin{itemize}[nosep,leftmargin=15pt]
    \item The \emph{load forecaster} publishes each day a forecast of tomorrow's consumption and is evaluated with the squared error.
    Her best action is therefore the expected consumption under the temperature forecast.
    \item The \emph{peaker operator} decides one day ahead whether to keep an expensive peaking plant available, which costs $C=1$.
    If a cold spell occurs ($T<0^\circ$C) while the plant is not available, she has to buy emergency power at a cost $L=5$.
    She is thus a cost--loss user, who keeps the plant available when the forecast probability of a cold spell exceeds $C/L=0.2$.
    \item The \emph{reserve sizer} sets a capacity margin that consumption should exceed on only $5\%$ of the days.
    She is evaluated with the pinball loss at level $0.95$, so her action is the $95\%$ quantile of the consumption predicted from the forecast.
\end{itemize}

These three users are not covered in the same way by the classes of \cref{sec:test_classes}.
The peaker operator has two actions and only looks at the probability of a cold spell, so she is covered by the threshold class with $\lambda_u=L$.
The load forecaster is a squared-loss user, so she is covered by the linear class.
The reserve sizer has a smooth test function, so the Gaussian kernel class of \cref{fig:exp_certify} covers her up to an arbitrarily small uniform error (\cref{prop:rkhs_univ}).
However, we do not know of any class that contains her test function with an explicit norm, so none of our certificates gives a numerical bound on her harm.
We use her to see how the tests behave for a user without such a bound.

For each user, we report the change of risk relative to the old forecast, as a fraction of the avoidable risk of the old forecast (its excess over the perfect forecast $\delta_W$), that is, $(\cR_u(F)-\cR_u(F_1))/(\cR_u(F_1)-\cR_u(\delta_W))$.
A value of $-100\%$ means that all the avoidable loss has been removed, and a positive value means that the user is harmed.

\paragraph{Semi-synthetic forecasts.}
Each day is a winter day or a summer day with probability $\frac12$, and the temperature $T$ is drawn from $\mathcal N(5,4^2)$ in winter and from $\mathcal N(18,3^2)$ in summer.
The forecasters know the season and observe noisy versions $X_k=T+e_k$ of the temperature, which play the role of the outputs of numerical weather models.
We consider an old model $X_1$ (with an error of standard deviation $2^\circ$C), a better model $X_2$ ($1.3^\circ$C), and a model $X_3$ tuned for summer ($3.2^\circ$C in winter and $0.7^\circ$C in summer).
Every forecast except the update of S3 is the exact posterior of the bins given the season and some of these signals. The update of S3 is $F_1$ perturbed by an independent noise (\cref{tab:scenarios}), so that $\Gamma_{12}=F_1$. In all four scenarios, we can therefore compute $\Gamma_{12}$ and the risks exactly.
The old forecast uses $X_1$, and we consider the four updates of \cref{tab:scenarios}.
They cover the different cases of \cref{sec:contract}, namely an update that satisfies the contract (S0), a better model built independently (S1), an update that forgets information (S2), and an update that adds none (S3).

\begin{table}[ht]
\centering\small
\caption{The four semi-synthetic updates, where $Q$ is the season and $F_1=\Law(W\mid Q,X_1)$. In S1, within each season, $X_1$ is distributed as $X_2$ plus an independent noise, so $F_2$ Blackwell-dominates $F_1$ and no user is harmed, although the contract fails. In S3, $F_2$ is the discretized $\mathcal N(m_1+\xi,(0.6\,s_1)^2)$, where $m_1,s_1$ are the mean and standard deviation of the Gaussian behind $F_1$ and $\xi\sim\mathcal N(0,(0.8\,s_1)^2)$ is an independent noise, i.e., a forecast that is more confident than $F_1$ but uses no new data, for which $\Gamma_{12}=F_1$. The gap $\E[d_S(F_2,\Gamma_{12})]$ is for the Brier score.}
\label{tab:scenarios}
\begin{tabular}{@{}lllccc@{}}
\toprule
& update & $F_2$ & contract & Brier vs $F_1$ & $\E[d_S(F_2,\Gamma_{12})]$\\
\midrule
S0 & built on top & $\Law(W\mid Q,X_1,X_2)$ & holds & $-24\%$ & $0$\\
S1 & better, independent & $\Law(W\mid Q,X_2)$ & fails & $-16\%$ & $0.027$\\
S2 & forgetting & $\Law(W\mid Q,X_3)$ & fails & $-16\%$ & $0.035$\\
S3 & uninformative & sharpened and shifted $F_1$ & fails & $+24\%$ & $0.082$\\
\bottomrule
\end{tabular}
\end{table}

\paragraph{Tests.}
For the rejection test and for the correction, the learner $\hat g$ is the logarithmic pool of \cref{sec:test_correct}, which has $18$ parameters here and is fitted by maximum likelihood.
Since the signals are Gaussian, this pool nearly contains $\Gamma_{12}$ in all four scenarios.
The test uses the Brier score ($R=2$) at level $\alpha=0.05$.
The sample is split into two halves, one to fit~$\hat g$ and one to run the test.

\subsection{Rejecting and correcting an update}\label{sec:exp_reject}

\begin{figure}[ht]
\centering
\includegraphics[width=0.85\linewidth]{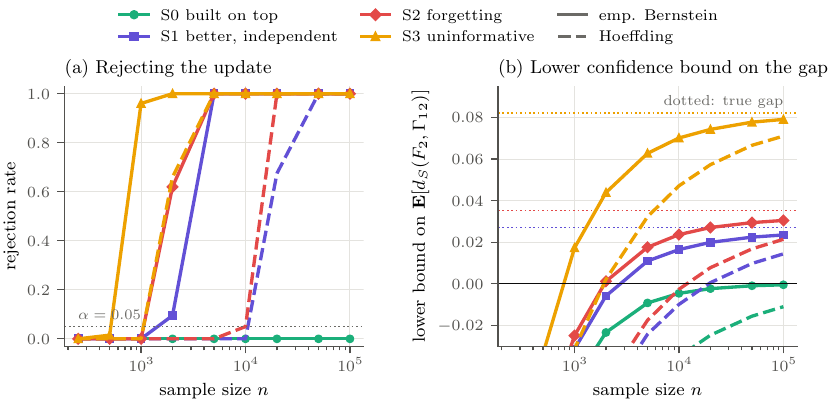}
\caption{Rejection test of \cref{prop:level_test} with the Hoeffding threshold (dashed) and the empirical Bernstein threshold of \cref{lem:concentration} (solid), over $200$ repetitions. (a) Rejection rate as a function of the total sample size $n$ (half to fit $\hat g$, half to test). (b) Average lower confidence bound $\hat\Delta_S-t$ on the gap $\E[d_S(F_2,\Gamma_{12})]$; dotted lines are the true gaps.}
\label{fig:exp_reject}
\end{figure}

\Cref{fig:exp_reject}(a) shows the level and the power of the test.
When the contract holds (S0), the test never rejects, whatever the sample size and the threshold.
Indeed, the pool fitted on one half of the sample is slightly worse than $F_2$ on the other half.
In the three scenarios where the contract fails, the power goes to one, and the empirical Bernstein threshold reaches it with $4$ to $10$ times fewer samples than the Hoeffding threshold.
As expected, larger violations are detected earlier.
The uninformative update is rejected from about a thousand samples, whereas the independent update, which has the smallest violation, needs a few thousand.
\Cref{fig:exp_reject}(b) shows that $\hat\Delta_S-t$ is a valid lower bound on the gap, and that it approaches the gap from below as $n$ grows.

\begin{figure}[ht]
\centering
\includegraphics[width=0.68\linewidth]{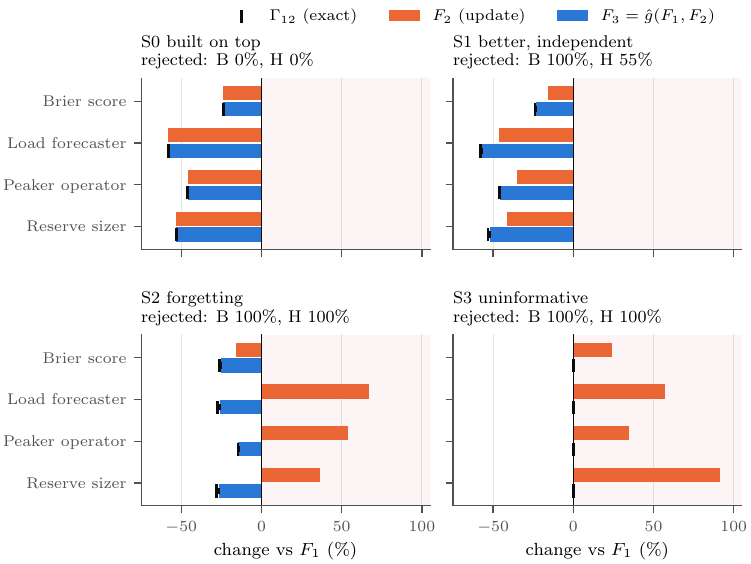}
\caption{Change of the Brier score and of the users' risk relative to $F_1$, for the update $F_2$ and for the corrected forecast $F_3=\hat g(F_1,F_2)$, fitted on $10{,}000$ samples. Bars for $F_3$ are averages over $20$ fits; their range is narrower than the bar. The black ticks mark the exact pooled recalibration $\Gamma_{12}$. Negative is better; the shaded half-plane is harm. The test is run on $20{,}000$ samples, and the titles give its rejection rate over the $20$ repetitions with the Bernstein (B) and Hoeffding (H) thresholds.}
\label{fig:exp_harm}
\end{figure}

\Cref{fig:exp_harm} shows how each update changes the risk of each user, for a sample of size $20{,}000$ (about two years of daily forecasts for $30$ locations).

The forgetting update S2 is exactly the situation that the contract is designed for.
The summer-tuned model improves the Brier score by $16\%$, but it harms all three users, whose risk increases by a third to two thirds of their avoidable loss.
The reason is that this model is better on average but worse in winter, which is when consumption depends the most on the temperature.
The test rejects this update in every repetition, and the corrected forecast $F_3$, which pools the old and the new model, is better than $F_1$ for every user.
The uninformative update S3 also harms every user, and it is also rejected.
In this case $\Gamma_{12}=F_1$, so the fitted pool learns to ignore $F_2$ and $F_3$ is essentially $F_1$.
Finally, the update built on top of $F_1$ (S0) removes about half of the avoidable loss of every user.
It is never rejected, and refitting $\hat g$ changes nothing.

The independent update S1 shows that the contract is conservative.
This update harms nobody, since $F_2$ Blackwell-dominates $F_1$, and it even helps every user substantially.
Yet the contract fails, because $F_2$ forgets what $X_1$ knows about $W$, and the test rejects the update.
However, this rejection has little cost as the corrected forecast $F_3$ pools the two models and helps every user even more, almost as much as $\Gamma_{12}$ does.
More generally, in all four scenarios and for every fit, $F_3$ is within two percentage points of $\Gamma_{12}$ for every user.
This is consistent with \cref{prop:pooled}, by which $\Gamma_{12}$ is never worse than $F_1$ or $F_2$ for any user.
In particular, $F_3$ is better than both forecasts when each model knows something that the other does not (S1 and S2).

\subsection{Certifying an update}\label{sec:exp_certify}

\begin{figure}[ht]
\centering
\includegraphics[width=0.8\linewidth]{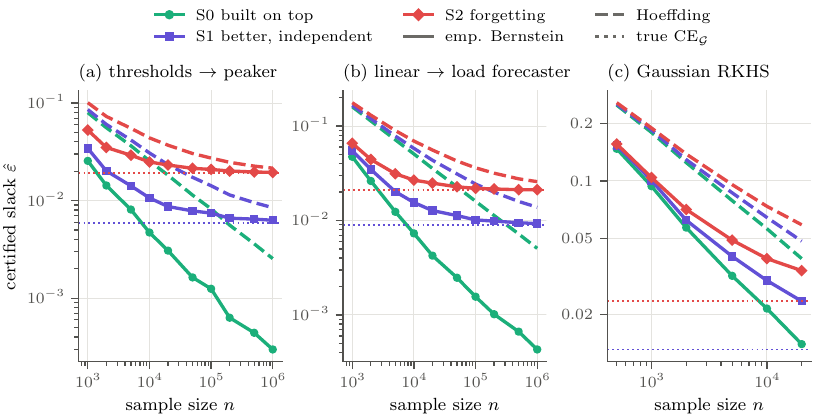}
\caption{Certified slack $\hat\varepsilon$ of \cref{prop:certify} ($\alpha=0.05$, median over $5$ repetitions) for the three classes of \cref{sec:test_classes}, with the Hoeffding bound (dashed) and the empirical Bernstein bound of \cref{prop:certify} (solid). Dotted lines: the true $\CE_\cG(F_2\mid F_1)$, which is $0$ under S0. The RKHS is the Gaussian kernel on $(f_1,f_2)\in\R^{32}$, with the bandwidth set by the median heuristic on a separate sample.}
\label{fig:exp_certify}
\end{figure}

Recall that a certificate requires a class of test functions chosen before seeing the data.
\Cref{fig:exp_certify} reports the certified slack $\hat\varepsilon$ for three of the classes of \cref{sec:test_classes}.
The threshold class on the event $\{T<0\}$ covers every user who makes a yes-or-no decision against a cold spell, such as the peaker operator, and each of these users loses at most $\lambda_u\hat\varepsilon$.
The linear class covers every squared-loss user, such as the load forecaster, each with her own factor.
The Gaussian RKHS covers users with smooth test functions, but the slack is then expressed in units of a norm that is not always explicit.

When the contract holds (S0), the certified slack goes to zero at the rate $n^{-1/2}$. The empirical Bernstein bound is much tighter than the Hoeffding bound, because the summands are small on most days, when $F_1$ and $F_2$ agree. 
With $10^4$ samples, it certifies that no two-action user facing a cold spell loses more than $0.005\lambda_u$, which is less than what the peaker operator actually gains from the update.
The Hoeffding bound needs $30$ to $50$ times more samples to certify the same slack.
When the update is harmful (S2), $\hat\varepsilon$ stays above the true calibration error at every sample size, as it should with probability at least $1-\alpha$.
For the independent update (S1), $\hat\varepsilon$ converges to a positive calibration error although no user is harmed.
In other words, a restricted certificate inherits the conservativeness of the contract.
We also checked the coverage over $300$ repetitions, and the certified slack is above the true calibration error in every repetition, for both bounds, both fast classes (threshold and linear) and all three scenarios.
Finally, the RKHS certificate decreases more slowly, as expected for a class of functions of $32$ variables, and its $O(n^2)$ cost limits it to a few tens of thousands of samples.

\subsection{Real forecasts: probability of rain}\label{sec:exp_real}

\begin{figure}[ht]
\centering
\includegraphics[width=\linewidth]{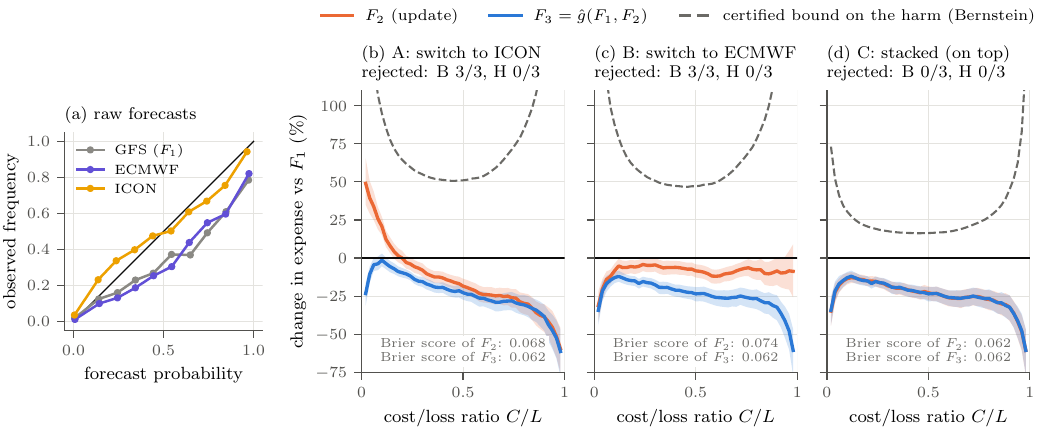}
\caption{Probability-of-precipitation forecasts for $30$ French cities ($26{,}340$ city-days). (a) Reliability diagram of the raw ensemble forecasts. (b--d) The three updates of \cref{fig:intro}. The horizontal axis is the cost/loss ratio $C/L$ of the user. The curves give the change of her expense relative to $F_1$ (raw GFS), as a fraction of her avoidable expense, for $F_2$ and its correction $F_3=\hat g(F_1,F_2)$. A positive value is a harm. The intervals are $95\%$ block-bootstrap intervals (resampling weeks) and every day is evaluated once, by cross-fitting. The dashed line is the Bernstein certificate of the threshold class, which bounds the harm of every user. The titles give the number of rotations, out of three, in which the test rejects with the Bernstein (B) and Hoeffding (H) thresholds. The bottom right gives the Brier scores ($0.080$ for $F_1$).}
\label{fig:exp_real}
\end{figure}

\paragraph{Data and users.}
For the real data, we choose a binary outcome, so that the forecasts can be used exactly as they are issued, without any post-processing.
The outcome is whether it rains at noon in each of $30$ French cities, from May 2024 to October 2026.
More precisely, we say that it rains when the ERA5 reanalysis \citep{hersbach2020era5} reports more than $0.1$\,mm of precipitation in the hour ending at noon.
This gives about $26{,}000$ city-days, $14\%$ of which are rainy.
The forecasts are the probabilities of precipitation issued by the ensembles of three weather models (GFS, ECMWF and ICON), which we obtained from Open-Meteo \citep{zippenfenig2023openmeteo}.

Many decisions depend on whether it will rain.
For example, an event organizer decides whether to rent a tent, a commuter whether to take the train instead of her bike, and a farmer whether to postpone a treatment of her fields.
Each of these users can protect herself at a cost $C$, or risk a loss $L$ if it rains while she is not protected, and she protects when the forecast probability of rain exceeds her cost/loss ratio $C/L$.
We take this ratio to be $0.1$ for the event organizer, $0.3$ for the commuter and $0.6$ for the farmer.
The users have no side information.
Since the outcome is binary, these \emph{cost--loss} users are all the users with two actions, and a single certificate of the threshold class covers all of them with $\lambda_u=L$ (\cref{sec:test_classes}).
We report the change of expense for every ratio $C/L$, as a fraction of the avoidable expense of the old forecast.

The deployed forecast $F_1$ is the raw GFS probability, and we consider three candidate updates.
Candidate (A) is a switch to the raw ICON probability, which has the best Brier score of the three models.
(B) is a switch to the raw ECMWF probability.
(C) is built on top of $F_1$, as a logistic stacking of GFS and ECMWF.
The learner $\hat g$ is the logistic stacking of $(F_1,F_2)$ described in \cref{sec:test_correct}, which has $3$ parameters, and the test uses the Brier score ($R=2$).
We split the days into three folds according to their week.
One fold is used to fit the stacking of candidate C, one to fit $\hat g$, and one to run the test.
We then rotate the folds, so that the test is run three times and every day is evaluated once.

\paragraph{Results.}
The three candidates illustrate three different situations (\cref{fig:exp_real}).

The switch to ICON (A) improves the headline score (its Brier score is $15\%$ lower than that of GFS), yet it harms some users.
Indeed, ICON gives lower probabilities of rain than GFS (\cref{fig:exp_real}(a)).
The users with a low cost/loss ratio, who protect the most often, therefore protect less often with ICON and get caught by the rain (every user with $C/L<0.2$ is harmed).
For instance, the expense of the event organizer increases by a fifth of her avoidable expense, while the commuter and the farmer gain.
The empirical Bernstein test rejects this update in every rotation, whereas the Hoeffding threshold is too large to detect the violation at this sample size.
The corrected forecast recalibrates ICON and pools it with GFS, it is better than $F_1$ for every user, although only slightly for the lowest ratios.

The switch to ECMWF (B) is harmless, as it helps every user on average.
It is nevertheless rejected in every rotation by the empirical Bernstein test for two reasons.
First, its raw probabilities are not calibrated (\cref{fig:exp_real}(a)).
Second, ECMWF does not carry all the information of GFS, so the update forgets some of it.
Here again, the Hoeffding threshold is too large to detect the violation.
As for the independent update of the semi-synthetic experiment (S1), this rejection is not a problem.
The corrected forecast pools the two models, multiplies the gains of the three users introduced above by $1.5$ to $4.5$, and is as good as the stacked forecast C.

The stacked forecast (C) is never rejected, and refitting $\hat g$ changes nothing.
Its certificate states that no cost--loss user loses more than $0.008\,L$ to $0.012\,L$ with the update, depending on the rotation.
For the users with $0.2\le C/L\le0.7$, this represents a fifth to a quarter of their avoidable expense (dashed line in \cref{fig:exp_real}(d)).
The certificate is therefore informative, but it does not reflect the actual gains.
Indeed, it bounds the harm of the worst user of the class, with a slack that only decreases as $n^{-1/2}$.
For candidate A, the certified slack stays above the actual harm of every user, as guaranteed by \cref{prop:certify} with probability at least $1-\alpha$.
Finally, we repeated the tests with a richer learner (additive splines of the two logits instead of the logistic stacking), and it gives the same decisions in all nine tests.

\paragraph{Caveats.}
We note three caveats.
First, our tests assume independent samples, whereas city-days are dependent, both across cities on a given day and across consecutive days.
Splitting the folds by week limits the dependence between the sample used to fit $\hat g$ and the sample used to test, and the confidence intervals resample whole weeks.
Second, the archive builds each series of forecasts from the most recent runs, so the lead times are short (a few hours).
Third, ERA5 is a reanalysis with a resolution of about $30$\,km, and not a network of rain gauges.
Part of the miscalibration in \cref{fig:exp_real}(a) may therefore come from the definition of the outcome rather than from the models.

\section{Related work}\label{sec:related}
Our question sits at the intersection of various literatures---model updates in deployed machine learning systems, the comparison of probabilistic forecasts in statistics, the comparison of experiments in decision theory, information design in economics, and probabilistic calibration. Several of the threads in our approach have appeared in various forms in these literatures.

\paragraph{Model updates in deployed systems.}
\citet{sculley2015hidden} identify \emph{undeclared consumers} as a source of technical debt: a model's outputs are silently used as inputs by other systems, and an update of the model, even an improvement, may harm them. They single out the case where an upstream signal ``was previously miscalibrated'' and is silently corrected. Commercial prediction services and large language models are indeed updated without notice to their users \citep{chen2024chatgpt}.
The machine learning literature formalizes the harm of an update as \emph{backward incompatibility} on a fixed task. Examples of formal measures of such incompatibility are: the probability that the new model is correct where the old one was \citep{bansal2019updates,srivastava2020empirical}; the negative flip rate \citep{yan2021positive,echterhoff2024muscle}; and the prediction churn between the two models \citep{milanifard2016launch,jiang2022churn}. These quantities are reduced by distillation from the old model, by ensembling, or by combining the predictions of successive models \citep{trauble2021backward}. Updates of clinical models can also be approved by sequential non-inferiority testing on a single performance metric \citep{feng2021approval}.
All these works consider one known task, mostly hard predictions, and per-sample agreement, and their guarantees are empirical. We consider probabilistic forecasts, all downstream decision problems (including unknown losses, mechanisms and side information), and expected risk. The two kinds of requirement are not comparable. 
The contract allows individual decisions to change, which is necessary to reflect a gain of information.
Conversely, a zero negative flip rate on the arg-max does not protect a user who thresholds the forecast elsewhere, or who holds side information.
Our pooled recalibration (\cref{prop:pooled}) gives a decision-theoretic justification to the practice of combining the old and new models.

\paragraph{Comparing forecasts for every proper score.}
The decomposition of the expected score into calibration and refinement terms goes back to \citet{murphy1973} and \citet{degroot1983}, and holds for every proper score \citep{brocker2009,kull2015novel,pohle2020murphy,gneiting2023}. Auto-calibration was introduced by \citet{tsyplakov2011comment,tsyplakov2013} and \citet{gneiting2013combining}.
Whether a forecast is better than another for every proper (or consistent) scoring function has been studied in several settings.

\emph{Ideal forecasts.} If both forecasts are conditional laws of the outcome given nested information sets, the better-informed one dominates. More generally, the conditional law given an information set beats every forecast measurable with respect to that set \citep{holzmann2014role,tsyplakov2011comment,tsyplakov2015guidelines}. Refinement is also ordered for nested information without any calibration \citep{pohle2020murphy}.

\emph{Auto-calibrated forecasts.} Dominance is equivalent to the convex order of the forecasts. This is shown for binary outcomes by \citet{degroot1983} and \citet{dimitriadis2024triptych}, and for the mean functional of a real outcome by \citet{kruger2021generic}.

\emph{Uncalibrated forecasts.} For binary events and one-dimensional functionals, dominance is characterized through mixtures of elementary scores, i.e., two-action decision problems \citep{schervish1989,ehm2016quantiles}, with a closed form separating dispersion and calibration \citep{kruger2021generic}. \citet{feng2025predictor} quantify the largest gain of one binary predictor over another across decision problems. For full distributional forecasts, \citet{kruger2021generic} describe the question as an open challenge.

Our \cref{sec:blackwell} describes a conditional, random-score version of the calibrated case. Our martingale condition appears in \citet{brocker2009}, who shows that it orders refinement for every proper score without calibration, for finite outcome spaces. \citet{tasche2021calibrating} observes, for binary outcomes, that it is strictly stronger than dominance in all two-action problems, and connects the two through Strassen's theorem.
\Cref{prop:mart_refines,prop:ai_mart} extend these results to general outcome spaces and to side information, and add a third level, AIC.
Dominance over a whole class of scores is usually tested by many one-sided tests over a grid of elementary scores \citep{ehm2016quantiles,ziegel2020robust}. Our contract is instead a single equality between conditional laws, which we test with one fitted learner.

\paragraph{Calibration given another forecast.}
For a real-valued outcome and no side information, our contract recovers the notion of \emph{cross-calibration} of \citet{strahl2017cross}.
They build on the cross-calibration tests of \citet{feinberg2008testing} and show that a forecast is cross-calibrated with respect to a set of forecasts that includes itself if and only if it is \emph{cross-ideal}, i.e., equal to the conditional law of the outcome given all of them. The same condition has two other names in the literature:
the \emph{conditional auto-calibration} of $F_2$ given $\sigma(F_1)$ in the framework of \citet{tsyplakov2015guidelines}, who also presents it as a probabilistic form of forecast encompassing;
the statement that $F_2$ is the coherent combination of the two forecasts \citep{dawid1995coherent,gneiting2013combining}, or their ``revealed aggregator'' in the terminology of \citet{satopaa2016modeling}.
Our contract is stated for a general outcome space and conditions on the side information of the users.
Formally, this is conditional auto-calibration given $\sigma(F_1,Z)$.
In our setting, the relevant information set is that of the \emph{users}, not of the forecasters or of the examiner.

The optimality of conditional laws among measurable forecasts \citep{tsyplakov2011comment,holzmann2014role} applied to the information set $\sigma(F_1,F_2,Z)$ shows that a cross-calibrated update has a smaller expected score than the old forecast, for every proper score.
Through the induced scores of \cref{sec:induced}, \cref{thm:contract} turns this consequence into a guarantee for every downstream user.
\Cref{sec:relax,sec:oneline} place it at the top of a hierarchy of sufficient conditions for Blackwell dominance.

Conversely, existing work on cross-calibration provides tests of our contract. \citet{tsyplakov2015guidelines} characterizes conditional auto-calibration by moment conditions that recover our orthogonality characterization (\cref{prop:test_ai}).
\citet{strahl2017cross} introduce tests based on the probability integral transform, that also cover serially dependent forecasts, but they require a real-valued outcome.
The procedures of \cref{sec:testing} complement these earlier works.
They work with any outcome space, any strictly proper score whose differences are bounded and any learner, and they have finite-sample level under independent sampling.

\paragraph{Forecast encompassing and combination.}
In econometrics, the contract is the strongest form of \emph{forecast encompassing} \citep{chong1986econometric,harvey1998tests}, combined with Mincer--Zarnowitz-type calibration \citep{mincer1969evaluation}. Encompassing is defined as a zero optimal weight on the rival forecast in a linear or logit combination, under one fixed loss. This includes probability forecasts under the quadratic and logarithmic scores \citep{clements2010encompassing} and density forecasts \citep{coroneo2024survey}. Each such condition is one direction of our orthogonality test (\cref{prop:test_ai}). None of them tests the calibration of the encompassing forecast, and none controls all losses simultaneously. Comparative tests of predictive ability likewise fix the loss \citep{diebold1995comparing,giacomini2006tests}. \citet{giacomini2006tests} use test functions of past information, but multiply the loss differential of a single loss, whereas we multiply the calibration residual $\delta_W-F_2$.
On the constructive side, linear pools of calibrated forecasts are miscalibrated \citep{ranjan2010combining,gneiting2013combining}. This is why the safe correction of a rejected update is the nonlinear recalibration $\Law(W\mid F_1,F_2,Z)$ rather than an average, in the spirit of stacked generalization with a flexible meta-learner \citep{wolpert1992stacked,yao2018stacking}.

\paragraph{Comparison of experiments and information orders.}
Among calibrated forecasts, our exact criterion is the comparison of experiments of \citet{blackwell1951,blackwell1953}, \citet{sherman1951} and \citet{stein1951}. The forecasts play the role of posteriors, and Blackwell dominance is the convex order of their laws \citep{strassen1965}. Its approximate version is Le Cam's deficiency \citep{lecam1964,torgersen1991}, and its conditional version is studied by \citet{leskela2017}. That decision problems induce proper scores, and that their Bayes risks are the corresponding entropies, is classical \citep{grunwald2004game,dawid2007geometry,brehmer2020properization}; \cref{prop:induced} adds the mechanism and the side information.

In the economics of information, a \emph{signal} is any random variable observed jointly with the state, such as a forecast, and two signals can be compared through their joint law, not only through their separate distributions. This suits our setting, where the old and the new forecast are observed together.
In this literature, our AIC condition is called \emph{sufficiency}: a signal is sufficient for another if observing both is worth no more, in any decision problem, than observing the first alone \citep{brooks2024comparisons}. Any Blackwell-ordered pair can be realized as a refinement on a common probability space \citep{green1978two}, and \citet{brooks2022information} draw the distinction between a signal that ``could have been'' and one that ``was'' built on another.
Sufficiency does not protect users who hold side information. \citet{brooks2024comparisons} show that a signal remains better than another when combined with \emph{any} side information if and only if it ``reveals or refines'' it: each of its values either reveals the state or determines the value of the other signal.
Our setting differs in three respects: the users \emph{trust} the announced, possibly miscalibrated, forecast instead of updating on it as Bayesians; their losses depend on their own side information, which is not arbitrary; and the condition we propose is meant to be checked on data.

\paragraph{Calibration for downstream decisions.}
Several notions of calibration are tailored to decision makers who best-respond to a forecast: \emph{decision calibration}, with respect to a family of losses \citep{zhao2021calibrating};
\emph{U-calibration}, which controls the regret of every agent against the best constant forecast \citep{kleinberg2023ucalibration};
the \emph{calibration decision loss}, which is the largest calibration term of \eqref{eq:decomp} over bounded proper scores \citep{hu2024predict};
online forecasts with no swap regret for all downstream agents \citep{roth2024forecasting,noarov2025high}.

Multicalibration \citep{hebertjohnson2018multicalibration} and outcome indistinguishability \citep{dwork2021outcome,dwork2022beyond} require a predictor to be indistinguishable from Nature for a class of tests. A multicalibrated predictor is an \emph{omnipredictor}: post-processed for any loss, it competes with every hypothesis of a class \citep{gopalan2022omnipredictors,gopalan2023loss}.
In this framework, the contract is multicalibration of $F_2$ with respect to all functions of $(F_1,Z)$, and $\CE_\cG$ in \cref{sec:certify} is a weighted multicalibration error. \Cref{prop:restricted} is the loss outcome-indistinguishability argument of \citet{gopalan2023loss}, in which the competitor of each user is her own decision under the old forecast.
Because the user test functions are differences of a function of $(F_1,Z)$ and a function of $(F_2,Z)$, the restricted certificate only requires calibrated multiaccuracy with respect to functions of $(F_1,Z)$ \citep{gopalan2023loss}. This is the testable counterpart of the martingale condition.
Comparisons of two predictors exist in this literature too:
calibeating and multi-calibeating construct online a forecast that beats given forecasters by conditioning on their joint values \citep{foster2023calibeating,lee2022online}, i.e., an online version of our pooled recalibration;
reconciliation procedures modify two disagreeing models until they agree \citep{roth2023reconciling}.
\citet{du2025reconciling} show that reconciliation can increase the loss of some decision maker even though both Brier scores decrease. Their algorithm bounds the increase for a known finite family of losses.
\citet{garg2019tracking} study \emph{refinements} of calibrated binary predictors, similar to our martingale condition, and show that a refinement improves every threshold selection rule.
We are not aware of work that treats the replacement of a deployed probabilistic forecast as an \emph{update}: that is, as a property of the joint law of the old forecast, the new forecast and the outcome, to be tested before deployment, for general outcome spaces and users holding side information.
Finally, our assumption that forecasts are non-performative excludes the feedback loops of performative prediction \citep{perdomo2020performative}; \citet{kim2023making} extend omniprediction to that setting.

\section{Conclusion}\label{sec:conclusion}

In this paper, we asked when a module of a machine learning pipeline can be updated without harming those who consume its outputs, and how the team in charge of the module can check this on its own. We answered this question in the setting of a module that issues probabilistic forecasts to downstream users that it neither sees nor controls. 
Modeling each user as an agent who trusts the forecast and takes her Bayes action, every downstream problem induces a proper scoring rule, and the question becomes one of forecast comparison for a score the forecaster does not know. 
Among calibrated forecasts, the exact answer is Blackwell dominance, but it is hard to check. 
Using the fact that the new forecast is built with access to the old one, we derived the do-no-harm contract, $F_2=\Law(W\mid F_1,F_2,Z)$. 
This single equality guarantees that no user is worse off, whatever the calibration of the old forecast.
Moreover, the side information can be dropped from it when it says nothing about the outcome beyond the two forecasts.

Since the contract is a statement about a single conditional law, it can be tested with any strictly proper score, using only the data of the forecasting team.
A violation is detected by fitting a learner on one part of the data and evaluating it on the other part.
The fitted learner estimates a safe update, which pools the two forecasts.
Finally, an approximate contract can be certified from samples for restricted classes of users, with an explicit slack.
Our experiments illustrate these three tools.
Updates that improve the headline score while harming users are rejected, safe updates are certified for explicit classes of users, and the pooled forecast improves on both models.

We identify three limitations.
First, the contract can be checked from data, but it is conservative.
It is a sufficient condition and not a necessary one, so a better model built independently of the old one may be rejected although it harms nobody.
Such a rejection is not a dead end, since the pooled forecast is then an even better update.
However, it has an operational cost, because the old model must keep running as an input of the new forecast.
Second, the guarantee relies on a model of the users.
We assume that they trust the forecast, that they know the mechanism linking the outcome and their side information to their target, and that they act optimally.
Users who post-process the forecast, or who learn from its past performance, are not covered.
Third, the statistical guarantees need further assumptions.
The tests assume independent samples, and the certificates also require bounded test functions in a class chosen in advance.
Under these assumptions a certificate is valid, but its slack only decreases as $n^{-1/2}$.
Certifying a small slack therefore takes a large sample, even if the empirical Bernstein bound needs a much smaller one than the Hoeffding bound.

Several directions remain open.
The first one, discussed in \cref{sec:test_classes}, is to relate the regularity of the losses and mechanisms of the users to the class of test functions.
The second one is to extend the tests to dependent data, such as forecasts issued every day for many locations, for instance with martingale arguments.
The third one is to understand how the contract behaves along a sequence of updates, and in particular whether the guarantee can be maintained over successive model versions without keeping every past model in operation.

Beyond these, the contract is a first step towards modular updates in machine learning pipelines. It covers a single module, whose consumers use its output directly and read it as a probability. In a pipeline, the consumers of a forecast are themselves models, which are updated in turn, sometimes in reaction to the forecasts they receive, and whose outputs are consumed further downstream. Whether guarantees of this kind compose along such a chain, and what should play the roles of calibration and of AIC for modules whose outputs are not probabilistic forecasts, are questions that we leave for future work.

\section*{Acknowledgements}
Authors acknowledge funding from the European Union (ERC-2022-SYG-OCEAN-101071601). Views and opinions expressed are however those of the author(s) only and do not necessarily reflect those of the European Union or the European Research Council Executive Agency. Neither the European Union nor the granting authority can be held responsible for them.
This publication is part of the Chair ``Markets and Learning'', supported by Air Liquide, BNP PARIBAS ASSET MANAGEMENT Europe, EDF, Orange and SNCF, sponsors of the Inria Foundation.
This work has also received support from the French government, managed by the National Research Agency, under the France 2030 program with the reference ``PR[AI]RIE-PSAI'' (ANR-23-IACL-0008).
AD received funding from the Fondation de l'École Polytechnique through its Servir la science campaign. AD is supported by the France 2030 program under reference ANR-25-PEIA-0001 (THEOREM project). AD is supported by Hi! Paris and the Agence Nationale de la Recherche (ANR-11-LABX-0047). 

\section*{AI Use Statement}

In this work, we used generative AI tools to help with proving mathematical results, writing code for running experiments, finding relevant related work, and drafting some sections of the paper.
The core contributions of the paper only come from human ideas.
Specifically, we worked with Claude Opus 5 and 5.5 to code the experiments, to assist in writing proofs, and to verify our proofs and claims.
We have reviewed all AI-assisted work.
LLM-generated code was verified and tested for correctness. All proofs were checked line by line.
We take responsibility for the final content of this work, including text, claims, or artifacts produced with the aid of generative AI.

\ifarxivtemplate
    \bibliographystyle{plainnat}
\else
    \bibliographystyle{ACM-Reference-Format}
\fi

\bibliography{ref}

\appendix

\section{Proofs for \texorpdfstring{\cref{sec:induced}}{the induced scoring rules} and \texorpdfstring{\cref{sec:contract}}{the contract}}\label{app:proofs}

In this appendix, we give the proofs that were omitted from \cref{sec:induced,sec:contract}.
The proofs of \cref{thm:blackwell,cor:contract,prop:coupling} are given separately in \cref{app:blackwell}.

\subsection{Proofs for \texorpdfstring{\cref{sec:induced}}{the induced scoring rules}}\label{app:proofs_induced}

\begin{proof}[Proof of \cref{prop:induced}]
\ref{it:ind_i} Fix $z$ and $\tilde f$. We first show that, for every measurable $\phi\colon\cY\to[0,\infty]$,
\begin{equation}\label{eq:mixture}
\int_\cW\!\int_\cY\phi(y)\,K(\dd y\mid w,z)\,\tilde f(\dd w)=\int_\cY\phi(y)\int_\cW K(\dd y\mid w,z)\,\tilde f(\dd w).
\end{equation}
For $\phi=\one_B$, this is the definition of the induced predictive distribution.
The identity then extends to nonnegative simple $\phi$ by linearity, and to every measurable $\phi\ge0$ by monotone convergence.
Applying \eqref{eq:mixture} to $\phi=L(g(f,z),\cdot)$ gives \eqref{eq:Sz_mumu}.

\ref{it:ind_ii} By \cref{ass:A}, the minimum in \eqref{eq:g} is attained at $g(\tilde f,z)$. Together with \eqref{eq:Sz_mumu}, this gives
\[
\bS_z(f,\tilde f)=\int_\cY L\big(g(f,z),y\big)\int_\cW K(\dd y\mid w,z)\,\tilde f(\dd w)\;\ge\;\min_{a\in\cA}\int_\cY L(a,y)\int_\cW K(\dd y\mid w,z)\,\tilde f(\dd w)=\bS_z(\tilde f,\tilde f).
\]
This shows that $S_z$ is proper.

\ref{it:ind_iii} The integrand $(w,z)\mapsto S_z(f,w)$ is nonnegative and jointly measurable.
Tonelli's theorem applied to $\tilde f\otimes\nu$ therefore gives $\bSbar(f,\tilde f)=\int_\cZ \bS_z(f,\tilde f)\,\nu(\dd z)\ge\int_\cZ \bS_z(\tilde f,\tilde f)\,\nu(\dd z)=\bSbar(\tilde f,\tilde f)$, where the inequality follows from \ref{it:ind_ii}.
\end{proof}

\begin{proof}[Proof of \cref{lem:risk_random}]
The map $((f,z),y)\mapsto L(g(f,z),y)$ is nonnegative and measurable by \cref{ass:A}, and the pair $(F,Z)$ is $\sigma(F,W,Z)$-measurable.
Moreover, \cref{ass:NP} and \eqref{eq:mechanism} give $\Law(Y\mid F,W,Z)=K(\cdot\mid W,Z)$.
We can therefore apply conditional Fubini, which gives $\E[L(g(F,Z),Y)\mid F,W,Z]=\int_\cY L(g(F,Z),y)\,K(\dd y\mid W,Z)=S_Z(F,W)$ a.s.
Taking expectations yields \eqref{eq:risk_score}.

Assume now that \cref{ass:C2} holds for $F$, that is, $Z\indep(W,F)$.
Then $\Law(Z\mid F,W)=\nu$.
Applying conditional Fubini again, we get $\E[S_Z(F,W)\mid F,W]=\int_\cZ S_z(F,W)\,\nu(\dd z)=\Sbar(F,W)$ a.s., and we conclude by taking expectations.
\end{proof}

We end this subsection with a remark on the setting of \cref{sec:downstream}.

\begin{remark}[Common target for all users]\label{rem:common_target}
The setting of \cref{sec:downstream} can be reformulated so that all users share the same target and the same mechanism, and only differ by their losses.
Indeed, consider users with the same side information $Z$, and assume that their targets are functions of a common one, i.e., $Y_u=\pi_u(Y)$ where $Y$ takes values in $\cY$ and $\pi_u\colon\cY\to\cY_u$ is measurable (e.g., $Y=(Y_u)_{u\in\cU}$ for countably many users).
Let $K$ be the mechanism of $Y$, as in \eqref{eq:mechanism}, and let $\tilde L_u(a,y):=L_u(a,\pi_u(y))$, so that $\tilde L_u(a,Y)=L_u(a,Y_u)$.
By a change of variables, the user $(Y,Z,K,\tilde L_u)$ has the same Bayes actions, the same induced scores and the same risk as the user $(Y_u,Z,K_u,L_u)$.%
\end{remark}

\subsection{Proofs of \texorpdfstring{\cref{prop:risk_decomp,lem:single}}{the risk decomposition and of a lemma}}\label{app:proofs_contract}

\begin{proof}[Proof of \cref{prop:risk_decomp}]
By \cref{lem:risk_random}, we have $\cR(F)=\E[S_Z(F,W)]$.
By definition, $\Gamma^Z_F$ is a version of $\Law(W\mid F,Z)$.
Conditional Fubini therefore gives
\[
\E\big[S_Z(F,W)\mid F,Z\big]=\int_\cW S_Z(F,w)\,\Gamma^Z_F(\dd w)=\bS_Z(F,\Gamma^Z_F)=d_{S_Z}(F,\Gamma^Z_F)+H_{S_Z}(\Gamma^Z_F)\quad\text{a.s.},
\]
where $d_{S_Z}(F,\Gamma^Z_F)\ge0$ because $S_{Z(\omega)}$ is proper for every $\omega$ (\cref{prop:induced}\ref{it:ind_ii}).
Taking expectations yields \eqref{eq:risk_decomp}.
\end{proof}

\begin{proof}[Proof of \cref{lem:single}]
Fix $B\in\cB_\cW$.
We first show that \ref{it:s_two} implies \ref{it:s_one}.
By AIC, and then by the calibration of $F_2$ given $Z$, we have $\P(W\in B\mid F_1,F_2,Z)=\P(W\in B\mid F_2,Z)=F_2(B)$.

We now show that \ref{it:s_one} implies \ref{it:s_two}.
Since $F_2(B)$ is $\sigma(F_2,Z)$-measurable, the tower property gives $\P(W\in B\mid F_2,Z)=\E[F_2(B)\mid F_2,Z]=F_2(B)$, so $F_2$ is calibrated given $Z$.
It follows that $\P(W\in B\mid F_1,F_2,Z)=F_2(B)=\P(W\in B\mid F_2,Z)$, which is \eqref{eq:ai}.

Finally, under \cref{ass:C1} for $(F_1,F_2)$, we have $\P(W\in B\mid F_1,F_2,Z)=\P(W\in B\mid F_1,F_2)$ for every $B$, so \ref{it:s_one} reads $F_2=\Law(W\mid F_1,F_2)$.
\end{proof}

\section{On the necessity of calibration}\label{app:NecessityCalibration}

The contract treats calibration and refinement as two separate objectives, and \cref{thm:blackwell} gives a necessary and sufficient condition for the refinement part.
In this appendix, we discuss two related questions which are open, to the best of our knowledge.
For simplicity, we assume \cref{ass:C2}, so that each user is described by a single proper score.

\emph{Better total score for every proper score.} The first question is to characterize when
\begin{equation}\label{eq:total_order}
\E\big[S(F_2,W)\big]\le\E\big[S(F_1,W)\big]\qquad\text{for every proper scoring rule }S,
\end{equation}
that is, when $\cR(F_2)\le\cR(F_1)$ for every downstream problem, without asking $F_2$ to be calibrated.
The contract is a sufficient condition, but it is not necessary because the two terms of \eqref{eq:risk_decomp} interact.
Indeed, an update may worsen the calibration error and still satisfy \eqref{eq:total_order} if, for every $S$, the refinement gain compensates for the calibration loss.
For the binary case, \eqref{eq:total_order} holds if and only if $\E[(W-t)\one\{F_1>t\}]\le\E[(W-t)\one\{F_2>t\}]$ for every threshold $t$ (and likewise with $\ge t$).
In other words, it holds if and only if $F_2$ serves every two-action user at least as well as $F_1$.
This follows from the representation of binary proper scores as mixtures of threshold scores \citep{schervish1989,gneiting2007strictly}.
Note that each of these inequalities only involves the joint law of $(F_i,W)$, so that it can be estimated without estimating the recalibrated forecasts.
For binary outcomes and under \cref{ass:C2}, the exact do-no-harm criterion can therefore be checked directly from data, up to a tolerance for the thresholds at which the two forecasts lead to the same decisions.
For a general outcome space, the question is open to the best of our knowledge.
Its answer cannot only involve the laws of $\Gamma_1,\Gamma_2$, since the calibration term of \eqref{eq:risk_decomp} depends on the joint law of $(F_i,\Gamma_i)$.

\emph{Better calibration for every proper score.} The second question is to characterize when $\E[d_S(F_2,\Gamma_2)]\le\E[d_S(F_1,\Gamma_1)]$ for every proper $S$.
The contract avoids this question by asking $F_2$ to be auto-calibrated.
We now show that, in general, it can be reduced to the first question.
This is the reason given in \cref{sec:calref} for requiring calibration directly.
By \eqref{eq:decomp} applied to $\Gamma_F$, the calibration error is a difference of total scores, $\E[d_S(F,\Gamma_F)]=\E[S(F,W)]-\E[S(\Gamma_F,W)]$.
The inequality above therefore reads $\E[S(F_2,W)]+\E[S(\Gamma_1,W)]\le\E[S(F_1,W)]+\E[S(\Gamma_2,W)]$.
Let $\xi\sim\Ber(\frac12)$ be independent of everything else.
We define $F_{2,1}$ as $F_2$ on $\{\xi=1\}$ and $\Gamma_1$ on $\{\xi=0\}$, and $F_{1,2}$ as $F_1$ on $\{\xi=1\}$ and $\Gamma_2$ on $\{\xi=0\}$.
Both are legitimate random forecasts, and they are non-performative and satisfy \cref{ass:C2} whenever $F_1,F_2$ do.
Since $\E[S(F,W)]$ is linear in $\Law(F,W)$, we have $\E[S(F_{2,1},W)]=\frac12(\E[S(F_2,W)]+\E[S(\Gamma_1,W)])$, and similarly for $F_{1,2}$.
As a consequence, $F_2$ is better calibrated than $F_1$ for every proper score if and only if the pair $(F_{1,2},F_{2,1})$ satisfies \eqref{eq:total_order}.
Comparing calibration errors for every proper score can thus be reduced to comparing total scores.%

\section{Complements on Blackwell dominance}\label{app:blackwell}

In this appendix, $\cW$ is finite and forecasts are vectors of the simplex $\Delta\subset\R^\cW$.
The proofs of \cref{thm:blackwell,cor:contract} rely on the Savage representation and on the conditional version of Strassen's theorem \citep{leskela2017}. The proof of \cref{prop:coupling} relies on Strassen's theorem (\cref{prop:strassen}).

\subsection{Proof of \texorpdfstring{\cref{thm:blackwell}}{Proposition}}\label{app:proof_blackwell}

\emph{\ref{it:bw_all}$\Rightarrow$\ref{it:bw_cx}.} Let $\phi\colon\R^\cW\to\R$ be convex, hence continuous \citep[Theorem~10.1]{rockafellar1970}. Let $\rho_k$ be a smooth probability density supported in the ball of radius $1/k$. The convolution $\phi_k:=\phi*\rho_k$ is convex and continuously differentiable, and $\phi_k\to\phi$ uniformly on $\Delta$, since $\phi$ is uniformly continuous on a compact neighborhood of $\Delta$. For a constant $C_k$ large enough, the map
\[
S_k(f,w):=C_k-\phi_k(f)-\big\langle\nabla\phi_k(f),\delta_w-f\big\rangle,\qquad f\in\Delta,\ w\in\cW,
\]
is a bounded measurable scoring rule with values in $[0,\infty)$, because $\phi_k$ and $\nabla\phi_k$ are continuous on the compact set $\Delta$. By the gradient inequality, $\bS_k(f,\tilde f)=C_k-\phi_k(f)-\langle\nabla\phi_k(f),\tilde f-f\rangle\ge C_k-\phi_k(\tilde f)=\bS_k(\tilde f,\tilde f)$. Therefore, $S_k$ is proper and its entropy is $H_{S_k}=C_k-\phi_k$, as in the Savage representation of proper scores \citep{savage1971elicitation,gneiting2007strictly}.

Let now $A\in\cB_\cZ$. The family $S_z:=\one_A(z)\,S_k$, $z\in\cZ$, is a bounded random proper score with entropy $\one_A(z)(C_k-\phi_k)$. Applying \ref{it:bw_all} to this family gives $\E[\one_A(Z)(\phi_k(\Gamma^Z_2)-\phi_k(\Gamma^Z_1))]\ge0$. Letting $k\to\infty$ and using the uniform convergence on $\Delta$, we obtain
\[
\E\big[\one_A(Z)\,\big(\phi(\Gamma^Z_2)-\phi(\Gamma^Z_1)\big)\big]\ge0\qquad\text{for every }A\in\cB_\cZ .
\]
Let $D:=\E[\phi(\Gamma^Z_2)-\phi(\Gamma^Z_1)\mid Z]$. Since $D$ is $\sigma(Z)$-measurable, the event $\{D<0\}$ is of the form $\{Z\in A\}$ for some $A\in\cB_\cZ$. For this choice of $A$, the previous inequality gives $\E[D\,\one\{D<0\}]\ge0$, hence $D\ge0$ a.s., which is \ref{it:bw_cx}. Note that this argument only uses \ref{it:bw_all} for bounded random proper scores.

\emph{\ref{it:bw_cx}$\Rightarrow$\ref{it:bw_all}.} $\Gamma^Z_1$ and $\Gamma^Z_2$ are bounded random vectors of $\R^\cW$, and \ref{it:bw_cx} is their convex order conditionally on $Z$. By the conditional version of Strassen's theorem \citep[Theorem~1.4(i)]{leskela2017}, there exist, on some probability space, random vectors $M_1,M_2$ in $\R^\cW$ and a random variable $\tilde Z$ in $\cZ$ such that
\[
(M_1,\tilde Z)\eqd(\Gamma^Z_1,Z),\qquad(M_2,\tilde Z)\eqd(\Gamma^Z_2,Z),\qquad\E\big[M_2\mid M_1,\tilde Z\big]=M_1\ \text{a.s.}
\]
Since $M_i\eqd\Gamma^Z_i$, we can assume that $M_1$ and $M_2$ take values in $\Delta$.
Fix a random proper score $(S_z)_{z\in\cZ}$. We can repeat the proof of \cref{prop:mart_refines} with this triple. Indeed, conditional Fubini gives $\E[\bS_{\tilde Z}(M_1,M_2)\mid M_1,\tilde Z]=H_{S_{\tilde Z}}(M_1)$ a.s., and properness gives $\bS_{\tilde Z}(M_1,M_2)\ge H_{S_{\tilde Z}}(M_2)$. Taking expectations, we obtain $\E[H_{S_{\tilde Z}}(M_2)]\le\E[H_{S_{\tilde Z}}(M_1)]$. Finally, since $(z,f)\mapsto H_{S_z}(f)$ is nonnegative and measurable and $(M_i,\tilde Z)\eqd(\Gamma^Z_i,Z)$, we have $\E[H_{S_{\tilde Z}}(M_i)]=\E[H_{S_Z}(\Gamma^Z_i)]$ for $i=1,2$, which gives \ref{it:bw_all}.

\emph{Independent side information.} Assume that \cref{ass:C2} holds for $F_1$ and for $F_2$. Then $\Gamma^Z_i=\Gamma_i$ (\cref{rem:GammaZ}) and $Z\indep\Gamma_i$ for $i=1,2$, so $\E[\phi(\Gamma_i)\mid Z]=\E[\phi(\Gamma_i)]$ and \ref{it:bw_cx} is Blackwell dominance. Moreover, every proper score is a random proper score. Conversely, for a random proper score $(S_z)$, Tonelli's theorem gives $\E[H_{S_Z}(\Gamma_i)]=\E[H_{\Sbar}(\Gamma_i)]$ for the score $\Sbar:=\int_\cZ S_z\,\nu(\dd z)$, which is proper as an average of proper scores (as in \cref{prop:induced}\ref{it:ind_iii}). Hence, \ref{it:bw_all} is refinement for every proper score. \qed

\subsection{Proof of \texorpdfstring{\cref{cor:contract}}{Corollary}}\label{app:proof_cor_contract}

We start with the direct implication.
Since $F_2=\Gamma^Z_2$ a.s., \eqref{eq:risk_decomp} and \cref{thm:blackwell} give $\cR(F_2)=\E[H_{S_Z}(\Gamma^Z_2)]\le\E[H_{S_Z}(\Gamma^Z_1)]\le\cR(F_1)$, where the last inequality holds because the calibration term of $F_1$ is nonnegative.

For the converse, the key observation is that every bounded random proper score $(S_z)$ is induced by a downstream problem, namely the one in which the user forecasts $W$ itself and is scored by $S_Z$.
Formally, we take $\cY:=\cW\times\cZ$, $Y:=(W,Z)$, $K(\cdot\mid w,z):=\delta_{(w,z)}$, $\cA:=\Delta$, $L(a,(w,z)):=S_z(a,w)$ and $g(f,z):=f$, which is a Bayes action by properness of $S_z$.
For this problem, \cref{ass:A} holds and every forecast is non-performative, since $Y$ is a function of $(W,Z)$.
Assume now that both forecasts are calibrated given $Z$, and that $\cR(F_2)\le\cR(F_1)$ for every downstream problem with side information $Z$.
Then \eqref{eq:risk_decomp} gives $\cR(F_i)=\E[H_{S_Z}(\Gamma^Z_i)]$, so \ref{it:bw_all} of \cref{thm:blackwell} holds for all bounded random proper scores.
This is all that the proof of \ref{it:bw_all}$\Rightarrow$\ref{it:bw_cx} uses, which concludes the proof. \qed

\subsection{Proof of \texorpdfstring{\cref{prop:coupling}}{Proposition}}\label{app:coupling}

By \cref{prop:strassen}, it suffices to show that a triple satisfying \eqref{eq:ai_coupling} exists if and only if a pair satisfying \cref{prop:strassen}\ref{it:c_mart} exists.
We use the following fact. Since $\Gamma_i$ is auto-calibrated, we have $\P(W=w\mid\Gamma_i)=\Gamma_i(w)$. Therefore, a pair $(N,\tilde W)$ has the law of $(\Gamma_i,W)$ if and only if $N\eqd\Gamma_i$ and $\P(\tilde W=w\mid N)=N(w)$ a.s.\ for every $w\in\cW$.

Let $(N_1,N_2,\tilde W)$ satisfy \eqref{eq:ai_coupling}. Then $N_i\eqd\Gamma_i$ and $\P(\tilde W=w\mid N_i)=N_i(w)$ for $i=1,2$. Since $\tilde W\indep N_1\mid N_2$, we have $\P(\tilde W=w\mid N_1,N_2)=\P(\tilde W=w\mid N_2)=N_2(w)$, and the tower property gives $\E[N_2(w)\mid N_1]=\P(\tilde W=w\mid N_1)=N_1(w)$ for every $w$. Therefore, $(M_1,M_2):=(N_1,N_2)$ satisfies \cref{prop:strassen}\ref{it:c_mart}.

Conversely, let $(M_1,M_2)$ satisfy \cref{prop:strassen}\ref{it:c_mart}. On an extension of the probability space, let $\tilde W$ be drawn from $M_2$ given $(M_1,M_2)$, i.e., $\P(\tilde W=w\mid M_1,M_2)=M_2(w)$ for every $w$. This conditional law only depends on $M_2$, so $\tilde W\indep M_1\mid M_2$ and $\P(\tilde W=w\mid M_2)=M_2(w)$. The tower property and the martingale property then give $\P(\tilde W=w\mid M_1)=\E[M_2(w)\mid M_1]=M_1(w)$. Therefore, $(N_1,N_2):=(M_1,M_2)$ and $\tilde W$ satisfy \eqref{eq:ai_coupling}, which concludes the proof. \qed

\begin{remark}[Extension to Polish outcome spaces]\label{rem:polish}
\Cref{thm:blackwell,prop:strassen,prop:coupling} were stated for a finite $\cW$, where the convex order is that of random vectors and Strassen's theorem applies.
In contrast, the martingale condition, AIC and the contract are sufficient for every Polish $\cW$ (\cref{prop:ai_mart,prop:mart_refines,thm:contract}).
For a general $\cW$, the convex order would have to be defined on $\cP(\cW)$ with the topology of weak convergence.
A natural choice of test functions is $f\mapsto\max_{k\le r}\int_\cW b_k\,\dd f$ with $b_1,\dots,b_r$ bounded continuous.
Up to sign and an additive constant, these are the entropies of the scores induced by finite decision problems (\cref{prop:induced}).
A substitute for Strassen's theorem in this setting would be the theorem of \citet{cartier1964} on compact convex sets, applied on $\cP(\bar\cW)$ for a metrizable compactification $\bar\cW$ of $\cW$.
We have not carried out this extension.
\end{remark}

\section{Testing via the martingale condition}\label{app:test_mart}

In this appendix, we give the analogue of \cref{prop:test_ai} for the martingale condition.
We also explain the two limitations that lead us to test the contract instead (\cref{sec:test_ai}).
We use the notation of \cref{sec:testing}.

\begin{proposition}[Testing the martingale condition]\label{prop:test_mart}
Let $\cW$ be finite and $Z$ be constant. The following are equivalent:
\begin{enumerate}[label=(\roman*)]
\item\label{it:tm_cal} $F_2$ is auto-calibrated and $F_1,F_2$ satisfy the martingale condition $\E[\Gamma_2\mid F_1]=\Gamma_1$;
\item\label{it:tm_orth} $\E\big[\langle h_1(F_1)+h_2(F_2),\,\delta_W-F_2\rangle\big]=0$ for all bounded measurable $h_1,h_2\colon\Delta\to\R^\cW$;
\item\label{it:tm_brier} $F_2$ has the best Brier score among all \emph{additive} combinations of the two forecasts:
\[
\tfrac12\E\big[\|\delta_W-F_2\|^2\big]=\inf_{g_1,g_2}\tfrac12\E\big[\|\delta_W-g_1(F_1)-g_2(F_2)\|^2\big],
\]
the infimum being over measurable $g_1,g_2\colon\Delta\to\R^\cW$ with $\E\|g_i(F_i)\|^2<\infty$.
\end{enumerate}
\end{proposition}

\begin{proof}
\ref{it:tm_cal}$\Leftrightarrow$\ref{it:tm_orth}. By linearity, \ref{it:tm_orth} holds if and only if it holds with $h_1=0$ and with $h_2=0$.
It is therefore equivalent to $\E[\delta_W-F_2\mid F_2]=0$ and $\E[\delta_W-F_2\mid F_1]=0$.
Recall that $\E[\delta_W\mid F_i]=\Gamma_i$ (the vector of conditional probabilities).
The first equality is thus $F_2=\Gamma_2$, i.e., the auto-calibration of $F_2$.
The second equality is $\E[F_2\mid F_1]=\Gamma_1$, which is the martingale condition once we know that $F_2=\Gamma_2$.

\ref{it:tm_orth}$\Leftrightarrow$\ref{it:tm_brier}. Let $H$ be the closure in $L^2(\Omega;\R^\cW)$ of $\{g_1(F_1)+g_2(F_2)\}$, which is a closed subspace that contains $F_2$.
By the projection theorem, $F_2$ minimizes $h\mapsto\E\|\delta_W-h\|^2$ over $H$ (or equivalently over its dense subset) if and only if $\delta_W-F_2$ is orthogonal to $H$, i.e., to every $g_1(F_1)+g_2(F_2)$.
Since bounded functions are dense in $L^2(F_i)$, this is exactly \ref{it:tm_orth}.
\end{proof}

With side information, the same statement holds with $h_i(F_i,Z)$ and $g_i(F_i,Z)$ in place of $h_i(F_i)$ and $g_i(F_i)$.
It then characterizes the calibration of $F_2$ given $Z$ together with $\E[F_2\mid F_1,Z]=\Law(W\mid F_1,Z)$.
\Cref{prop:test_mart} suggests two ways of testing the martingale condition.
One can either maximize the correlation $\E[\langle h_1(F_1)+h_2(F_2),\delta_W-F_2\rangle]$ over a class of bounded test functions, or fit an additive Brier regression of $\delta_W$ on $(F_1,F_2)$ and compare its risk with that of $F_2$.
In both cases, the calibration of $F_2$ is tested at the same time, through $h_2$ or $g_2$.

However, this procedure has two limitations.
First, it is tied to the Brier score.
The projection argument works because the additive class is a linear space.
For another strictly proper score, being optimal among additive combinations does not characterize the martingale condition.
Second, the procedure offers no correction when the test rejects.
Indeed, the minimizer $g_1^\star(F_1)+g_2^\star(F_2)$ is the $L^2$ projection of $\delta_W$ onto $H$.
Its coordinates sum to one, but they need not be nonnegative.
Even when they are, the minimizer is in general neither calibrated nor in a martingale relation with $F_1$.
The update is then rejected without a correction.
For these two reasons, we test the contract \eqref{eq:contract} directly.

\section{Proofs for \texorpdfstring{\cref{sec:test_reject,sec:certify}}{the rejection test and the certificates}}\label{app:proofs_testing}

This appendix gives the proofs omitted from \cref{sec:test_reject,sec:certify}, with the notation of \cref{sec:testing}.

\begin{proof}[Proof of \cref{lem:concentration}]
For $t=t^{\mathrm H}_\alpha(m)$, the result is Hoeffding's inequality \citep{hoeffding1963}.
We now consider the empirical Bernstein threshold.
Since $t^{\mathrm B}_\alpha(m,\cdot)$ is nondecreasing, it suffices to take $s^2=\hat\sigma^2(X)$.
If $R=0$, there is nothing to prove.
Otherwise, let $a$ be such that $X_j\in[a,a+R]$.
Then the variables $Y_j:=(X_j-a)/R$ are i.i.d.\ in $[0,1]$, with $\E[Y_1]=(\E[X_1]-a)/R$, $\bar Y=(\bar X-a)/R$ and $\hat\sigma^2(Y)=\hat\sigma^2(X)/R^2$.
We apply \citet[Theorem~4]{maurer2009empirical}, whose sample variance is $\hat\sigma^2$.
With probability at least $1-\alpha$, it gives $\E[Y_1]\le\bar Y+\sqrt{2\hat\sigma^2(Y)\log(2/\alpha)/m}+7\log(2/\alpha)/(3(m-1))$.
Multiplying by $R$, we obtain $\E[X_1]\le\bar X+t^{\mathrm B}_\alpha(m,\hat\sigma^2(X))$.
The other inequality follows by applying the same argument to the variables $-X_j$, which take values in an interval of the same length and have the same sample variance.
\end{proof}

\begin{proof}[Proof of \cref{prop:level_test}]
We work conditionally on the first part of the sample.
Then $\hat g$ and $\hat h$ are fixed maps, and the summands of $\hat\Delta_S$ and of $\hat C_{\hat h}$ are i.i.d.\ and take values in an interval of length $R$.
We can therefore apply \cref{lem:concentration} with $m=n'$, conditionally on the first part.
It shows that each of $\hat\Delta_S$ and $\hat C_{\hat h}$ exceeds its conditional mean by more than $t$ with probability at most $\alpha$.
This holds conditionally on the first part, and hence also unconditionally.
It remains to control these conditional means.

\ref{it:lt_score} As in the proof of \eqref{eq:gap}, conditional Fubini with $\sigma(V)$ shows that the conditional mean of $\hat\Delta_S$ is
\[
\E\big[\bS(F_2,\Gamma^Z_{12})-\bS(\hat g(V),\Gamma^Z_{12})\,\big|\,\text{first part}\big]
=\E\big[d_S(F_2,\Gamma^Z_{12})\big]-\E\big[d_S(\hat g(V),\Gamma^Z_{12})\,\big|\,\text{first part}\big]\le\E\big[d_S(F_2,\Gamma^Z_{12})\big],
\]
where the inequality holds because divergences are nonnegative.
This gives the confidence bound.
Under the contract, we have $\E[d_S(F_2,\Gamma^Z_{12})]=0$, so $\P(\hat\Delta_S>t)\le\alpha$.

\ref{it:lt_orth} Under the contract, \cref{prop:test_ai}\ref{it:ta_orth} applied to the bounded map $\hat h$ shows that the conditional mean of $\hat C_{\hat h}$ is $0$.
Therefore, $\P(\hat C_{\hat h}>t)\le\alpha$.
\end{proof}

\begin{proof}[Proof of \cref{prop:restricted}]
\ref{it:r_id} By \cref{lem:risk_random}, we have $\cR_u(F_i)=\E[S_{u,Z}(F_i,W)]$, where all quantities are bounded.
Hence, $\cR_u(F_2)-\cR_u(F_1)=\E[\varphi_u(V,W)]$.
Moreover, by definition of $\varphi_u$ and of the divergence,
\[
\E\Big[\int_\cW\varphi_u(V,w)\,F_2(\dd w)\Big]=\E\big[\bS_{u,Z}(F_2,F_2)-\bS_{u,Z}(F_1,F_2)\big]=-\E\big[d_{S_{u,Z}}(F_1,F_2)\big].
\]
Subtracting the two identities gives \eqref{eq:restricted-identity}.

\ref{it:r_bound} Since $\varphi_u\in\cG$, the first term of \eqref{eq:restricted-identity} is at most $\CE_\cG(F_2\mid F_1)$.
The divergence term is nonnegative by properness of $S_{u,Z}$, which gives the two inequalities.

\ref{it:r_C2} Assume that $Z\indep(W,F_1,F_2)$.
Integrating out $Z$ with Tonelli's theorem and \cref{prop:induced}\ref{it:ind_iii}, we get $\E[\ell_{\varphi_u}(V,W)]=\E[\ell_{\bar\varphi_u}(V,W)]$ with $\bar\varphi_u(v,w):=\Sbar_u(f_2,w)-\Sbar_u(f_1,w)$, and $\E[d_{S_{u,Z}}(F_1,F_2)]=\E[d_{\Sbar_u}(F_1,F_2)]$.
The proof of \ref{it:r_bound} then only requires that $\bar\varphi_u\in\cG$.
\end{proof}

\begin{proof}[Proof of \cref{prop:certify}]
\ref{it:c_bound} Fix $\eta>0$ and $h_\eta\in\cG$ such that $\E[\ell_{h_\eta}(V,W)]\ge\CE_\cG-\eta$.
The key point is that the map $h_\eta$ only depends on the law of $(V,W)$, and not on the sample.
Therefore, the variables $X_j:=\ell_{h_\eta}(V_j,W_j)$, $1\le j\le n$, are i.i.d., take values in an interval of length $R$, and have mean $\E[\ell_{h_\eta}(V,W)]$.
Moreover, since $\sum_j(X_j-\bar X)^2\le\sum_jX_j^2$ and $h_\eta\in\cG$, their sample variance satisfies $\hat\sigma^2(X)\le\bar\sigma^2_\cG\le s^2$ for every sample.
\Cref{lem:concentration} with $m=n$ thus gives, with probability at least $1-\alpha$,
\[
\CE_\cG-\eta\le\E[\ell_{h_\eta}(V,W)]\le\bar X+t\le\widehat{\CE}_\cG+t,
\]
where the last inequality holds for every sample, since $h_\eta\in\cG$.
Hence, $\P(\CE_\cG>\widehat{\CE}_\cG+t+\eta)\le\alpha$ for every $\eta>0$.
As $\eta\downarrow0$, these events increase to $\{\CE_\cG>\widehat{\CE}_\cG+t\}$, whose probability is therefore at most $\alpha$.
Finally, the bound on the risks follows from \cref{prop:restricted}\ref{it:r_bound}, since this event does not depend on $u$.

\ref{it:c_test} Under $H_0^\varepsilon$, a rejection implies $\widehat{\CE}_\cG+t\le\varepsilon<\CE_\cG(F_2\mid F_1)$, which has probability at most $\alpha$ by \ref{it:c_bound}.
This proves that the level is at most $\alpha$.
For the last claim, assume that some $u\in\cU$ satisfies $\cR_u(F_2)>\cR_u(F_1)+\varepsilon$.
Then \cref{prop:restricted}\ref{it:r_bound} gives $\CE_\cG(F_2\mid F_1)\ge\cR_u(F_2)-\cR_u(F_1)>\varepsilon$, i.e., $H_0^\varepsilon$ holds.
A rejection of $H_0^\varepsilon$ therefore certifies that there is no such user.
\end{proof}

\section{Proofs for the test classes}\label{app:classes}

In this appendix, we prove the results of \cref{sec:test_classes}.
We use the notation of \cref{sec:certify}.
In particular, $V=(F_1,F_2,Z)$, and $(V_j,W_j)_{j\le n}$ is the certification sample, with $V_j=(F_{1,j},F_{2,j},Z_j)$.
For a bounded measurable $h\colon\cV\times\cW\to\R$, recall that $\ell_h$ is the \emph{pairing} of $h$ with the residual.
With this notation, $\CE_\cG(F_2\mid F_1)$ is the supremum over $h\in\cG$ of the expected pairing, $\widehat{\CE}_\cG$ is the supremum of its empirical mean, and $(n-1)\bar\sigma^2_\cG$ is the supremum of the sum of its squares on the sample.

We will repeatedly use the following elementary fact.
For every bounded measurable $c\colon\cV\to\R$, $v\in\cV$ and $w\in\cW$,
\begin{equation}\label{eq:one_orth}
\ell_{h+c}(v,w)=\ell_h(v,w)+c(v)-c(v)\textstyle\int_\cW f_2(\dd w')=\ell_h(v,w).
\end{equation}
In other words, adding to $h$ a quantity that does not depend on the outcome does not change its pairing with the residual (for finite $\cW$, this is $\langle\one,\delta_w-f_2\rangle=0$).
This is why the classes only need to describe the test functions $\varphi_u$ up to such terms.

\subsection{Proof of \texorpdfstring{\cref{cor:cover}}{Corollary}}\label{app:proof_cover}

Let $u\in\cU$ be a user covered by $\cG$, with constant $\lambda_u$, maps $h_1,\dots,h_J\in\cG$ and weights $\pi_1,\dots,\pi_J$.
We first note that the identity \eqref{eq:restricted-identity} of \cref{prop:restricted}\ref{it:r_id} does not use the assumption $\cG\supseteq\Phi_\cU$.
Moreover, $d_{S_{u,Z}}(F_1,F_2)\ge0$ because $S_{u,z}$ is proper for every $z$ (\cref{prop:induced}).
Since all the pairings are bounded, we can evaluate \eqref{eq:cover} at $(V,W)$ and take expectations, which gives
\[
\cR_u(F_2)-\cR_u(F_1)\le\E\big[\ell_{\varphi_u}(V,W)\big]=\lambda_u\sum_{k=1}^J\pi_k\,\E\big[\ell_{h_k}(V,W)\big]\le\lambda_u\,\CE_\cG(F_2\mid F_1),
\]
where the last inequality uses that the weights $\pi_k$ are nonnegative and sum to one.
Consider now the event $\{\CE_\cG(F_2\mid F_1)\le\widehat{\CE}_\cG+t\}$ of \cref{prop:certify}\ref{it:c_bound}, which has probability at least $1-\alpha$ and does not depend on $u$.
On this event, the right-hand side is at most $\lambda_u(\widehat{\CE}_\cG+t)$, simultaneously for every covered user.
Finally, if $Z\indep(W,F_1,F_2)$, \cref{prop:restricted}\ref{it:r_C2} gives the same identity with $\varphi_u$ replaced by $\bar\varphi_u$ and $S_{u,Z}$ by the proper score $\Sbar_u$, and the same argument applies. \qed

\subsection{Proof of \texorpdfstring{\cref{cor:thresholds}}{Corollary}}\label{app:proof_thresholds}

Throughout, $\one_E(w)=\one\{w\in E\}$, and we call \emph{cell} $k$ the set of forecasts $f$ with $t_k<f(E)\le t_{k+1}$.

We first decompose the test function of the user. If $h(v,w)=b_v(\one_E(w))$ with $b_v\colon\{0,1\}\to\R$, then $\int_\cW h(v,w')\,f_2(\dd w')=f_2(E)\,b_v(1)+(1-f_2(E))\,b_v(0)$, hence
\begin{equation}\label{eq:pair_binary}
\ell_h(v,w)=\big(b_v(1)-b_v(0)\big)\big(\one_E(w)-f_2(E)\big).
\end{equation}
In particular,
\begin{equation}\label{eq:pair_ht}
\ell_{h_t}(v,w)=\big(\one\{f_1(E)>t\}-\one\{f_2(E)>t\}\big)\big(\one_E(w)-f_2(E)\big).
\end{equation}
For $i=1,\dots,m$, let $\lambda_i:=(c_{i-1}-c_i)(1)-(c_{i-1}-c_i)(0)$. A forecast $f$ of cell $k$ satisfies $f(E)>t_i$ if and only if $i\le k$, so $S_u(f,w)=c_0(\one_E(w))+\sum_{i=1}^m\one\{f(E)>t_i\}(c_i-c_{i-1})(\one_E(w))$. Since $S_u$ does not depend on $z$, the test function $\varphi_u(v,w)=S_u(f_2,w)-S_u(f_1,w)$ is of the form above, with $b_v(1)-b_v(0)=\sum_{i=1}^m\lambda_i(\one\{f_1(E)>t_i\}-\one\{f_2(E)>t_i\})$. By \eqref{eq:pair_binary} and \eqref{eq:pair_ht}, for all $(v,w)$,
\begin{equation}\label{eq:th_decomp}
\ell_{\varphi_u}(v,w)=\sum_{i=1}^m\lambda_i\,\ell_{h_{t_i}}(v,w),
\end{equation}
and $h_{t_i}\in\cG_E$ since $t_i\in[0,1)$.

We now show that the weights $\lambda_i$ are nonnegative. Pick $w_1\in E$ and $w_0\notin E$, and let $f_p:=p\,\delta_{w_1}+(1-p)\,\delta_{w_0}$, so that $f_p(E)=p$. Under $f_p$, a forecast of cell $k$ has expected score $\bar c_k(p):=(1-p)\,c_k(0)+p\,c_k(1)$. Every cell contains a forecast, so properness of $S_u$ (\cref{prop:induced}) gives $\bar c_{k(p)}(p)=\min_k\bar c_k(p)$, where $k(p)$ is the cell of $f_p$. The affine map $\bar c_{i-1}-\bar c_i$, whose slope is $\lambda_i$, is therefore nonpositive at $p=t_i$ (cell $i-1$) and nonnegative on $(t_i,\min(t_{i+1},1)]$ (cell $i$). Hence, $\lambda_i\ge0$. By telescoping, $\sum_i\lambda_i=\lambda_u$, so $\lambda_u\ge0$, and $\lambda_u=(c_0(1)-c_m(1))+(c_m(0)-c_0(0))\le2L_{\max}$ because the $c_k$ take values in $[0,L_{\max}]$. If $\lambda_u>0$, \eqref{eq:th_decomp} is \eqref{eq:cover} with $J=m$, $h_i=h_{t_i}$ and $\pi_i:=\lambda_i/\lambda_u$. If $\lambda_u=0$, all the $\lambda_i$ vanish, and so does $\ell_{\varphi_u}$. This proves \ref{it:th_users}.

It remains to prove \ref{it:th_comp}. By \eqref{eq:pair_ht}, $\ell_{h_t}$ is the product of a number in $\{-1,0,1\}$ and of $\one_E(w)-f_2(E)\in[-1,1]$, so it takes values in $[-1,1]$ and $R=2$. At the $j$-th sample point, it equals $(\one\{P_{1,j}>t\}-\one\{P_{2,j}>t\})(\one\{W_j\in E\}-P_{2,j})$. Its empirical mean is $\hat D(t)$ and, since $(\one\{a>t\}-\one\{b>t\})^2=\one\{\min(a,b)\le t<\max(a,b)\}$, the sum of its squares is the sum in \ref{it:th_comp}. As functions of $t\in[0,1]$, both are right-continuous and only change value at the points $P_{i,j}$. The two suprema over $t\in[0,1]$ are therefore maxima over the finite set $\{0\}\cup\{P_{i,j}:i\in\{1,2\},\,j\le n\}$, which concludes the proof. \qed

\subsection{Unit-ball classes}\label{app:ball}

The linear classes and the kernel classes are both unit balls on which the pairing is linear.
The following lemma allows to treat them together.

\begin{lemma}[Unit-ball classes]\label{lem:ball}
Let $(\Theta,\|\cdot\|)$ be a real normed space, write $\langle\theta,y\rangle:=y(\theta)$ for $\theta\in\Theta$ and $y$ in its dual $\Theta^*$, and $\|y\|_*:=\sup_{\|\theta\|\le1}\langle\theta,y\rangle$. Let $\theta\mapsto h_\theta$ be a linear map from $\Theta$ to the bounded measurable maps on $\cV\times\cW$, and $\cG:=\{h_\theta:\|\theta\|\le1\}$. Assume that there is $\xi\colon\cV\times\cW\to\Theta^*$ such that $\ell_{h_\theta}(x)=\langle\theta,\xi(x)\rangle$ and $\|\xi(x)\|_*\le R/2$ for all $\theta\in\Theta$ and $x\in\cV\times\cW$, and write $\xi_j:=\xi(V_j,W_j)$.
\begin{enumerate}[label=(\roman*)]
\item\label{it:ball_range} For every $h\in\cG$, $\ell_h$ takes values in $[-R/2,R/2]$, an interval of length $R$.
\item\label{it:ball_users} Every user $u\in\cU$ such that $\ell_{\varphi_u}(x)=\langle\theta_u,\xi(x)\rangle$ for all $x$, for some $\theta_u\in\Theta$, is covered by $\cG$ with constant $\lambda_u=\|\theta_u\|$.
\item\label{it:ball_comp} $\widehat{\CE}_\cG=\big\|\frac1n\sum_j\xi_j\big\|_*$ and $(n-1)\,\bar\sigma^2_\cG=\sup_{\|\theta\|\le1}\sum_j\langle\theta,\xi_j\rangle^2$.
\end{enumerate}
\end{lemma}

\begin{proof}
\ref{it:ball_range} For $\|\theta\|\le1$, we have $|\langle\theta,\xi(x)\rangle|\le\|\theta\|\,\|\xi(x)\|_*\le R/2$.

\ref{it:ball_users} If $\theta_u\ne0$, then $h_{\theta_u/\|\theta_u\|}\in\cG$ and $\ell_{\varphi_u}=\|\theta_u\|\,\ell_{h_{\theta_u/\|\theta_u\|}}$ by linearity, which is \eqref{eq:cover} with $J=1$.
If $\theta_u=0$, then $\ell_{\varphi_u}$ vanishes and there is nothing to prove.

\ref{it:ball_comp} By linearity, the empirical mean of $\ell_{h_\theta}$ is $\langle\theta,\frac1n\sum_j\xi_j\rangle$, and its supremum over $\|\theta\|\le1$ is the dual norm.
The second identity is the definition of $\bar\sigma^2_\cG$.
\end{proof}

\subsection{Proof of \texorpdfstring{\cref{cor:linear}}{Corollary}}\label{app:proof_linear}

By linearity of $h\mapsto\ell_h$, we have $\ell_{h_\theta}(v,w)=\sum_k\theta_k\ell_{\psi_k}(v,w)=\langle\theta,x(v,w)\rangle$, and the maps $h_\theta$ are bounded since the $\psi_k$ are.
We can therefore apply \cref{lem:ball} with $\Theta=\R^d$ and $\xi=x$, which gives \ref{it:lin_users} and the expression of $\widehat{\CE}_\cG$.
It remains to bound the variance proxy.
Let $M:=\sum_jx_jx_j^\top$ and $\|\theta\|\le1$.
Then $\sum_j\langle\theta,x_j\rangle^2=\theta^\top M\theta\le\lambda_{\max}(M)\|\theta\|_2^2\le\rho^2\lambda_{\max}(M)$, where $\rho$ is finite since all norms on $\R^d$ are equivalent. \qed

\subsection{Squared-loss users}\label{app:proof_squared}

\begin{proposition}[Squared-loss users]\label{prop:squared}
Let $\chi\colon\cW\to\R^q$ be bounded and measurable, write $\bar\chi(f):=\int_\cW\chi\,\dd f$ and $D:=\sup_{w,w'}\|\chi(w)-\chi(w')\|_2$, and let $\cG$ be the linear class of \cref{cor:linear} with the features $(\bar\chi(f_2)-\bar\chi(f_1))_k\,\chi_l(w)$, $k,l\le q$, i.e., $\cG=\{h_\Theta:\|\Theta\|_{\mathrm{nuc}}\le1\}$ with $h_\Theta(v,w)=(\bar\chi(f_2)-\bar\chi(f_1))^\top\Theta\,\chi(w)$ for $\Theta\in\R^{q\times q}$.
\begin{enumerate}[label=(\roman*)]
\item\label{it:sq_comp} $R=2D^2$, $\widehat{\CE}_\cG=\|\hat C\|_{\mathrm{op}}$, where $\hat C:=\frac1n\sum_jA_j$ with $A_j:=(\bar\chi(F_{2,j})-\bar\chi(F_{1,j}))(\chi(W_j)-\bar\chi(F_{2,j}))^\top$, and $\bar\sigma^2_\cG\le\lambda_{\max}\big(\frac1{n-1}\sum_j\mathrm{vec}(A_j)\mathrm{vec}(A_j)^\top\big)$.
\item\label{it:sq_users} Let $u\in\cU$ have actions $\cA=\R$ and loss $L_u(a,y)=(a-y)^2$, write $\mu_z(w):=\int_\cY y\,K_u(\dd y\mid w,z)$, and assume that $\mu_z=a_z^\top\chi+b_z$ for all $z$, with $a_z\in\R^q$ and $b_z\in\R$, and either that $a_z=a$ does not depend on $z$, or that \cref{ass:C2} holds for $(F_1,F_2)$ and $z\mapsto a_z$ is bounded and measurable. Then $\cG$ covers $u$, in the sense of \cref{cor:cover}, with constant $\lambda_u=2\,\E\big[\|a_Z\|_2^2\big]$.
\end{enumerate}
\end{proposition}

\begin{proof}
\emph{\ref{it:sq_comp}} We identify $\R^{q\times q}$ with $\R^{q^2}$, so that the Euclidean inner product is the Frobenius one. Since $\int_\cW\chi\,\dd f_2=\bar\chi(f_2)$, the feature residual is the rank-one matrix $x(v,w)=(\bar\chi(f_2)-\bar\chi(f_1))(\chi(w)-\bar\chi(f_2))^\top$, so $x_j=A_j$. The dual of the nuclear norm is the operator norm, and $\|x(v,w)\|_{\mathrm{op}}=\|\bar\chi(f_2)-\bar\chi(f_1)\|_2\,\|\chi(w)-\bar\chi(f_2)\|_2\le D^2$, because the means $\bar\chi(f)$ lie in the closed convex hull of $\chi(\cW)$, whose diameter is $D$. Hence, $R=2D^2$. Finally, $\|\Theta\|_F\le\|\Theta\|_{\mathrm{nuc}}$, so $\rho\le1$, and \cref{cor:linear}\ref{it:lin_comp} gives the rest.

\emph{\ref{it:sq_users}} We first compute the pairing of the test function. The induced scores are bounded (\cref{sec:certify}), so $K_u(\cdot\mid w,z)$ has a finite second moment, and $\mu_z(w)$ and $v_z(w):=\int_\cY(y-\mu_z(w))^2K_u(\dd y\mid w,z)$ are finite. The Bayes action is the mean of the predictive distribution $\int_\cW K_u(\cdot\mid w,z)\,f(\dd w)$, i.e., $g(f,z)=a_z^\top\bar\chi(f)+b_z$, and the bias--variance decomposition gives $S_{u,z}(f,w)=(a_z^\top(\bar\chi(f)-\chi(w)))^2+v_z(w)$. Expanding the squares, $v_z(w)$ cancels and
\[
\varphi_u(v,w)=\big((a_z^\top\bar\chi(f_2))^2-(a_z^\top\bar\chi(f_1))^2\big)-2\,a_z^\top(\bar\chi(f_2)-\bar\chi(f_1))\,a_z^\top\chi(w).
\]
The first term does not depend on $w$, so it does not contribute to the pairing by \eqref{eq:one_orth}. Using $b^\top aa^\top d=\langle aa^\top,bd^\top\rangle_F$ for the second term, we obtain, for all $(v,w)$,
\begin{equation}\label{eq:sq_pair}
\ell_{\varphi_u}(v,w)=\big\langle\Theta_z,x(v,w)\big\rangle_F,\qquad\Theta_z:=-2\,a_za_z^\top.
\end{equation}

We now prove the covering. Let $\Theta_u:=\int_\cZ\Theta_z\,\nu(\dd z)=-2\,\E[a_Za_Z^\top]$. If $a_z=a$ does not depend on $z$, then $\Theta_z=\Theta_u$ for every $z$, and \eqref{eq:sq_pair} reads $\ell_{\varphi_u}=\langle\Theta_u,x\rangle_F$. If \cref{ass:C2} holds for $(F_1,F_2)$, by the last statement of \cref{cor:cover} it suffices to check \eqref{eq:cover} for $\bar\varphi_u(v,w)=\int_\cZ\varphi_u((f_1,f_2,z),w)\,\nu(\dd z)$. Since the integrands are bounded and $x(v,w)$ does not depend on $z$, Fubini's theorem and \eqref{eq:sq_pair} give $\ell_{\bar\varphi_u}(v,w)=\int_\cZ\langle\Theta_z,x(v,w)\rangle_F\,\nu(\dd z)=\langle\Theta_u,x(v,w)\rangle_F$. In both cases, \cref{cor:linear}\ref{it:lin_users} gives the covering with $\lambda_u=\|\Theta_u\|_{\mathrm{nuc}}$. Finally, $\Theta_u$ is negative semidefinite as an average of negative semidefinite matrices, so $\|\Theta_u\|_{\mathrm{nuc}}=-\operatorname{tr}\Theta_u=2\,\E[\|a_Z\|_2^2]$.
\end{proof}

\subsection{Proof of \texorpdfstring{\cref{cor:rkhs}}{Corollary}}\label{app:proof_rkhs}

We first represent the pairing as an inner product in $\cH$.
By the reproducing property, $\|k_x\|_\cH^2=k(x,x)\le\kappa^2$.
The Cauchy--Schwarz inequality then gives $|h(x)|=|\langle h,k_x\rangle_\cH|\le\kappa\|h\|_\cH$ for $h\in\cH$.
In particular, the elements of $\cG$ are bounded.
Fix $v\in\cV$ and $f\in\cP(\cW)$.
The map $h\mapsto\int_\cW h(v,s)\,f(\dd s)$ is a linear functional on $\cH$ of norm at most $\kappa$.
By the Riesz representation theorem, there exists $m_{v,f}\in\cH$ with $\|m_{v,f}\|_\cH\le\kappa$ such that $\langle h,m_{v,f}\rangle_\cH=\int_\cW h(v,s)\,f(\dd s)$ for every $h\in\cH$.
For $x=(v,w)$, with second forecast $f_2$, we define $\xi(x):=k_x-m_{v,f_2}$.
Then $\|\xi(x)\|_\cH\le2\kappa$ and, for every $h\in\cH$,
\begin{equation}\label{eq:rk_pair}
\langle h,\xi(x)\rangle_\cH=h(v,w)-\int_\cW h(v,s)\,f_2(\dd s)=\ell_h(v,w).
\end{equation}

Applying \eqref{eq:rk_pair} to $h=k_y$ gives $\xi(x')(y)=k(x',y)-\int_\cW k((v',s'),y)\,f_2'(\dd s')$ for $x'=(v',w')$.
Applying it again to $h=\xi(x')$, and using Fubini's theorem (which is allowed since $k$ is bounded), we get $\langle\xi(x'),\xi(x)\rangle_\cH=\ell_{\xi(x')}(v,w)=k^r(x,x')$.

By \eqref{eq:rk_pair}, \cref{lem:ball} applies with $\Theta=\cH$, $h_\theta=\theta$, the dual of $\cH$ identified with $\cH$ through the Riesz representation theorem, and $R=4\kappa$.

For \ref{it:rk_users}, $h_u-\varphi_u$ does not depend on $w$, so $\ell_{\varphi_u}=\ell_{h_u}=\langle h_u,\xi\rangle_\cH$ by \eqref{eq:one_orth}.
\Cref{lem:ball}\ref{it:ball_users} then gives $\lambda_u=\|h_u\|_\cH$.

For \ref{it:rk_comp}, write $\xi_j:=\xi(V_j,W_j)$, so that $\langle\xi_i,\xi_j\rangle_\cH=G_{ij}$.
By \cref{lem:ball}\ref{it:ball_comp}, we have $\widehat{\CE}_\cG^2=\|\frac1n\sum_j\xi_j\|_\cH^2=\frac1{n^2}\sum_{i,j}G_{ij}$.
The same lemma gives $(n-1)\bar\sigma^2_\cG=\sup_{\|h\|_\cH\le1}\|Th\|_2^2=\|T\|_{\mathrm{op}}^2$, where $Th:=(\langle h,\xi_j\rangle_\cH)_{j\le n}$.
The adjoint of $T$ is $T^*a=\sum_ja_j\xi_j$, so $TT^*=G$, which is a positive semidefinite Gram matrix.
We conclude that $\|T\|_{\mathrm{op}}^2=\|TT^*\|_{\mathrm{op}}=\lambda_{\max}(G)\le\|G\|_F$. \qed

\subsection{Proof of \texorpdfstring{\cref{prop:rkhs_univ}}{Proposition}}\label{app:proof_rkhs_univ}

Since $\cW$ is a compact metric space, so is $\cP(\cW)$ for the topology of weak convergence (Prokhorov's theorem).
As $\cZ$ is also compact, the space $\cV\times\cW$ is compact as well.
Let $u\in\cU$ be a user with a continuous test function, and let $\eta>0$.
By density, there exists $h\in\cH$ with $\sup|h-\varphi_u|\le\eta$, and in particular $\lambda_u(\eta)<\infty$.
Recall that $|\ell_c-\ell_h|\le2\sup|c-h|$ for bounded measurable $c,h$, and that $h/\|h\|_\cH\in\cG$ if $h\ne0$.
The first inequality of the proof of \cref{cor:cover} therefore gives
\[
\cR_u(F_2)-\cR_u(F_1)\le\E\big[\ell_{\varphi_u}(V,W)\big]\le\E\big[\ell_h(V,W)\big]+2\eta\le\|h\|_\cH\,\CE_\cG(F_2\mid F_1)+2\eta.
\]
On the event of \cref{prop:certify}\ref{it:c_bound}, which does not depend on $u$, we have $\CE_\cG(F_2\mid F_1)\le\widehat{\CE}_\cG+t$.
Taking the infimum over such $h$, and then over $\eta>0$, gives the bound simultaneously for all such users. \qed

\section{Details of the experiments}\label{app:exp}

The code (Python, \texttt{numpy}, \texttt{scipy}, \texttt{scikit-learn}) and the cached data are available at \coderepo.
The \texttt{README} of the repository maps every script to the figure it produces.

\paragraph{Downstream mechanism.}
The national consumption $Y$ is the daily mean (in GW) of the half-hourly French consumption published by RTE \citep{rte2025odre}.
The temperature is the average of the ERA5 daily mean temperature \citep{hersbach2020era5} over the $30$ cities listed below, weighted by the population of their metropolitan areas.
We fit \eqref{eq:exp_mech} by least squares on the years 2015--2024, after removing August and the Christmas holidays.
The model has one intercept per year, which absorbs the trend and the drop in consumption of 2022--2023, and one weekend effect.
The thresholds $\theta_h,\theta_c$ are selected on a grid with a step of $0.5^\circ$C.
The baseline $b_Z$ (at the 2024 level, $44.2$\,GW on weekdays and $37.9$\,GW on weekends) plays no role in the induced scores.
Finally, the residual standard deviation $\sigma=3.2$\,GW accounts for the variation of the temperature within a bin and for the effects that the model ignores.

\paragraph{Induced scores.}
Let $\mu(w):=a_h(\theta_h-t_w)_++a_c(t_w-\theta_c)_+$.
The three users have the following induced scores.
\begin{itemize}[nosep,leftmargin=15pt]
\item Load forecaster: $S(f,w)=(\langle f,\mu\rangle-\mu(w))^2+\sigma^2$.
\item Peaker operator: $S(f,w)=C$ if $L\,f(\{T<0\})>C$, and $S(f,w)=L\,\one\{t_w<0\}$ otherwise.
\item Reserve sizer: $S(f,w)=(a-\mu(w))(\Phi(u_w)-\tau)+\sigma\phi(u_w)$, with $u_w=(a-\mu(w))/\sigma$, where $a=a(f)$ solves $\sum_wf(w)\Phi((a-\mu(w))/\sigma)=\tau$ and is computed by bisection.
\end{itemize}
In the semi-synthetic experiments, we compute the risks as $\E[\langle S(F,\cdot),\Gamma_{\rm all}\rangle]$, averaged over $5\cdot10^5$ samples, where $\Gamma_{\rm all}=\Law(W\mid Q,X_1,X_2,X_3)$ is the conditional law of $W$ given all the signals.
This removes the noise coming from $W$.
On real data, the risks are empirical averages of $S(F,W)$.
As a sanity check, we verified numerically the identity $\cR(F_1)-\cR(F_2)=\E[d_{S}(F_1,F_2)]$ of \cref{thm:contract} under S0, for the three users.

\paragraph{Generator.}
Let $\mathcal N(\mu_Q,s_Q^2)$ be the law of the temperature in season $Q$, and $\sigma_{k,Q}$ the standard deviation of the error of the $k$-th signal.
Given the season $Q$, the posterior of the temperature given a set of signals is Gaussian, with precision $s_Q^{-2}+\sum_k\sigma_{k,Q}^{-2}$ and mean $(\mu_Q s_Q^{-2}+\sum_kX_k\sigma_{k,Q}^{-2})$ divided by this precision.
The forecasts are the bin probabilities of this posterior.
Every forecast reveals the season (through its standard deviation) and its own linear statistic of the signals.
Hence, $\Gamma_{12}=\Law(W\mid Q,X_1,X_2)$ in S0 and S1, $\Law(W\mid Q,X_1,X_3)$ in S2, and $F_1$ in S3.
The gaps reported in \cref{tab:scenarios} are averages over $10^6$ samples.

\paragraph{Tests.}
We fit the pool $\hat g$ by L-BFGS on the log-loss, with $\log f$ clipped at $\log 10^{-6}$ and a ridge penalty $10^{-4}\|c\|^2$.
The thresholds are $t^{\mathrm H}_\alpha(n')$ and $t^{\mathrm B}_\alpha(n',\hat\sigma^2_S)$ from \cref{lem:concentration}, with $R=2$, $\alpha=0.05$ and $n'=n/2$.
In \cref{fig:exp_harm}, $F_3$ is the pool fitted on the first half of the $20{,}000$ samples used for the test.

\paragraph{Certificates.}
\emph{Threshold class.} We compute $\sup_t\hat D(t)$ and $\bar\sigma^2_\cG$ exactly by sorting the $2n$ values $p_{1,j},p_{2,j}$ of the forecast probabilities of $\{T<0\}$ ($R=2$).
Let $E=\{T<0\}$ and $y_j:=\one\{W_j\in E\}-p_{2,j}$.
We give the weight $+y_j$ to the point $p_{1,j}$ and the weight $-y_j$ to the point $p_{2,j}$.
Then $n\hat D(t)$ is the total weight of the points larger than $t$, and we obtain it at all candidate thresholds with a single cumulative sum over the sorted points.
To compute $(n-1)\bar\sigma^2_{\cG_E}$, we sweep the sorted endpoints of the intervals $[\min(p_{1,j},p_{2,j}),\max(p_{1,j},p_{2,j}))$, adding $y_j^2$ at the left endpoint and removing it at the right endpoint (with removals first in case of ties).

\emph{Linear class.} We have $\widehat\CE=\|\hat C\|_{\rm op}$, and $\bar\sigma^2_\cG$ is bounded by the largest eigenvalue of a $256\times256$ matrix ($R=4$).

\emph{RKHS.} The kernel is $k(v,v')=\exp(-\|v-v'\|^2/(2\varsigma^2))I_{16}$ with $v=(f_1,f_2)$.
The bandwidth $\varsigma$ is the median distance on a separate sample of size $2000$ ($\varsigma\approx1.2$).
We compute $\widehat\CE$ and $\|G\|_F$ exactly, in blocks ($R=4$).

The true values of $\CE_\cG$ are computed on $10^6$ samples, with the exact residual $\Gamma_{12}-F_2$ in place of $\delta_W-F_2$ (for the RKHS, we use a U-statistic on $2\cdot10^4$ samples).
For the load forecaster, we find $2\min_c\|\mu-c\one\|_2^2\approx6.5\cdot10^3$\,GW$^2$.

\paragraph{Real data.}
The forecasts are the hourly \texttt{precipitation\_probability} of the Open-Meteo Historical Forecast API \citep{zippenfenig2023openmeteo} for the \texttt{gfs\_seamless}, \texttt{ecmwf\_ifs025} and \texttt{icon\_seamless} models.
This quantity is the fraction of ensemble members with more than $0.1$\,mm in the hour, and we take it for the hour ending at $12$:$00$ (Europe/Paris).
The outcome is whether the ERA5 hourly precipitation at the same coordinates and for the same hour exceeds $0.1$\,mm.
We remove the city-days with a missing value.
The cities are Paris, Lyon, Marseille, Toulouse, Lille, Bordeaux, Nice, Nantes, Strasbourg, Montpellier, Rennes, Grenoble, Rouen, Toulon, Tours, Nancy, Clermont-Ferrand, Orléans, Caen, Dijon, Angers, Metz, Reims, Brest, Le Mans, Limoges, Perpignan, Besançon, Pau and Amiens.
The stacking of candidate C and the pool $\hat g$ are logistic regressions on $(\mathrm{logit}\,p_1,\mathrm{logit}\,p_2)$, with probabilities clipped to $[0.005,0.995]$ and a negligible penalty ($C=10^4$).
The spline variant uses cubic B-splines with $6$ knots ($C=10$).
In units of $L$, the expense of a user with $t=C/L$ is $t$ if $f>t$ and $\one\{\text{rain}\}$ otherwise, and the perfect forecast has expense $t\,\one\{\text{rain}\}$.
The certificate is the one of the threshold class with $R=2$ and $\alpha=0.05$, computed exactly by sorting the values of $p_1$ and $p_2$.
In \cref{fig:exp_real}, $\hat\varepsilon$ is averaged over the three rotations.

\paragraph{Numerical results.}
We report in \cref{tab:num_synth,tab:num_rain} the numerical values behind \cref{fig:exp_reject,fig:exp_harm,fig:exp_certify,fig:exp_real}.

\begin{table}[ht]
\centering\small\setlength{\tabcolsep}{4pt}
\caption{Semi-synthetic experiments. Smallest sample size, on the grid of \cref{fig:exp_reject}, at which the test rejects in at least $95\%$ of the repetitions; change of the Brier score and of the users' risk at $n=20{,}000$ ($F_3$: average over $20$ fits); median certified slack of the threshold class at $n=10^4$ (true $\CE_\cG$: $0$, $0.006$, $0.019$ under S0, S1, S2). At $n=20{,}000$, S1 is rejected in all repetitions with Bernstein and in $55\%$ with Hoeffding; S2 and S3 in all repetitions with both. The linear class at $n=10^4$ gives $0.007$ (Bernstein) and $0.051$ (Hoeffding) under S0.}
\label{tab:num_synth}
\begin{tabular}{@{}lcccccccc@{}}
\toprule
& \multicolumn{2}{c}{$n$ for power $\ge95\%$} & \multicolumn{4}{c}{risk change, $F_2$ / $F_3$ (\%)} & \multicolumn{2}{c}{$\hat\varepsilon$, thresholds, $n=10^4$}\\
\cmidrule(lr){2-3}\cmidrule(lr){4-7}\cmidrule(l){8-9}
& Bernstein & Hoeffding & Brier & load & peaker & reserve & Bernstein & Hoeffding\\
\midrule
S0 & never & never & $-24$ / $-24$ & $-58$ / $-58$ & $-46$ / $-46$ & $-53$ / $-53$ & $0.005$ & $0.026$\\
S1 & $5000$ & $50{,}000$ & $-16$ / $-23$ & $-46$ / $-57$ & $-35$ / $-46$ & $-41$ / $-52$ & $0.011$ & $0.031$\\
S2 & $5000$ & $20{,}000$ & $-16$ / $-25$ & $+67$ / $-26$ & $+54$ / $-15$ & $+36$ / $-27$ & $0.025$ & $0.044$\\
S3 & $1000$ & $5000$ & $+24$ / $0$ & $+57$ / $0$ & $+34$ / $0$ & $+91$ / $0$ & -- & --\\
\bottomrule
\end{tabular}
\end{table}

\begin{table}[ht]
\centering\small\setlength{\tabcolsep}{4pt}
\caption{Real rain forecasts ($F_1$: raw GFS, Brier score $0.080$; A: ICON, B: ECMWF, C: stacked). Ranges are over the three rotations of the folds. For $C/L=0.3$, the expense changes are $-8$ / $-15\%$ (A), $-4$ / $-18\%$ (B) and $-18$ / $-18\%$ (C).}
\label{tab:num_rain}
\begin{tabular}{@{}lcccccccc@{}}
\toprule
& Brier & \multicolumn{3}{c}{rejection test} & \multicolumn{2}{c}{$\hat\varepsilon$ (units of $L$)} & \multicolumn{2}{c}{expense change, $F_2$ / $F_3$ (\%)}\\
\cmidrule(lr){3-5}\cmidrule(lr){6-7}\cmidrule(l){8-9}
& $F_2$ / $F_3$ & $\hat\Delta_S$ & $t^{\rm B}$ & $t^{\rm H}$ & Bernstein & Hoeffding & $C/L=0.1$ & $C/L=0.6$\\
\midrule
A & $0.068$ / $0.062$ & $[0.005,0.007]$ & $0.004$ & $0.026$ & $[0.027,0.031]$ & $[0.046,0.050]$ & $+21$ / $-1$ & $-24$ / $-26$\\
B & $0.074$ / $0.062$ & $[0.010,0.013]$ & $0.005$ & $0.026$ & $[0.024,0.028]$ & $[0.044,0.047]$ & $-8$ / $-13$ & $-12$ / $-26$\\
C & $0.062$ / $0.062$ & $[-0.0002,0.0003]$ & $0.002$ & $0.026$ & $[0.008,0.012]$ & $[0.029,0.031]$ & $-14$ / $-13$ & $-26$ / $-26$\\
\bottomrule
\end{tabular}
\end{table}

\end{document}

%% file: _abstract.tex
Machine learning systems are increasingly assembled into pipelines, particularly in agentic systems, where the outputs of one model are consumed by other models and by decision makers. Each module in such a pipeline is updated on its own schedule, often silently, and an update that improves a module by its own metric can degrade the systems that depend on it.
We study this general problem in an idealized setting involving a module that issues probabilistic forecasts that are used by downstream decision makers that the forecaster neither sees nor controls. We ask when the forecaster can update its model without harming any of these users, and how it can check this on its own data. We model each user as an agent who knows how the forecast quantity and her own side information generate her target, trusts the forecast, and takes the optimal action it induces. Every such downstream problem induces a proper scoring rule on the forecast, so that the user's expected loss splits into a calibration and a refinement term for a score the forecaster does not know. Asking the new forecast to be calibrated controls the first term. For the second, the exact requirement is Blackwell dominance, which is hard to check from data. Because the new forecast is built by a team that has access to the old one, we can ask for a stronger requirement that can be checked on data.
We derive a \emph{do-no-harm contract}: a single equality stating that the new forecast is the conditional law of the outcome given both forecasts and the side information. It guarantees that no user is worse off, and the side information can be dropped when it adds nothing about the forecast quantity beyond the two forecasts. Violations of the contract can be detected with any strictly proper score, and an approximate version can be certified from samples for restricted classes of users. In addition, when a violation is detected, the testing procedure estimates a valid update by aggregating the old and the new forecasts.
We illustrate the contract and its tests on semi-synthetic temperature forecasts used for electricity planning and on real probability-of-rain forecasts from three weather models. In both experiments, the test rejects updates that improve the Brier score but harm some users, and the aggregated forecast that it returns improves on both models. We also certify safe updates for explicit classes of users.